\pdfoutput=1
\PassOptionsToPackage{pagebackref,breaklinks}{hyperref}
\documentclass[10pt,logo,twocolumn,copyright,nonumbering]{template/nvidiatechreport}

\usepackage{microtype}
\usepackage{mathtools}
\usepackage[numbers,sort&compress]{natbib}
\usepackage{xspace}
\usepackage[font=footnotesize,skip=3pt,subrefformat=parens]{subcaption}
\renewcommand{\paragraph}[1]{\par\noindent\textbf{#1.}}

\everydisplay\expandafter{\the\everydisplay
  \abovedisplayskip=\glueexpr\abovedisplayskip*4/5\relax
  \belowdisplayskip=\glueexpr\belowdisplayskip*4/5\relax
  \abovedisplayshortskip=\glueexpr\abovedisplayshortskip*4/5\relax
  \belowdisplayshortskip=\glueexpr\belowdisplayshortskip*4/5\relax
}

\makeatletter
\DeclareRobustCommand\onedot{\futurelet\@let@token\@onedot}
\def\@onedot{\ifx\@let@token.\else.\null\fi\xspace}
\def\eg{\emph{e.g}\onedot} 
\def\ie{\emph{i.e}\onedot}

\def\etal{\emph{et al}\onedot}
\makeatother

\usepackage{soul}
\setuldepth{foobar}

\usepackage{csquotes}

\AtEndPreamble{
    \usepackage[capitalize]{cleveref}
    \crefname{section}{Sec.}{Secs.}
    \Crefname{section}{Section}{Sections}
    \Crefname{table}{Table}{Tables}
    \crefname{table}{Tab.}{Tabs.}
}

\usepackage{algorithm}
\usepackage{algpseudocode}
\usepackage{colortbl}
\usepackage{pifont}
\definecolor{bestcolor}{HTML}{82BF9D}
\colorlet{secondcolor}{bestcolor!50}
\colorlet{thirdcolor}{bestcolor!22}
\definecolor{tabA}{HTML}{DCE9F7}
\definecolor{tabB}{HTML}{FBEFD5}
\definecolor{tabC}{HTML}{EADFF3}
\newcommand{\best}[1]{\cellcolor{bestcolor}#1}
\newcommand{\second}[1]{\cellcolor{secondcolor}#1}
\newcommand{\third}[1]{\cellcolor{thirdcolor}#1}
\newcommand{\cmark}{\ding{51}}
\newcommand{\xmark}{\ding{55}}
\colorlet{dimmed}{black!65}

\newcolumntype{C}{>{\color{dimmed}}c}
\newcolumntype{R}{>{\color{dimmed}}r}
\newcommand{\benchgapwidth}{\dimexpr 2\tabcolsep + 0.8em\relax}
\newcommand{\benchgap}{\hspace{\benchgapwidth}}
\newcommand{\method}{Causal PDD\xspace}
\newcommand{\ours}{\method\ (ours)\xspace}
\newcommand{\oursMemory}{\method{} + Memory (ours)\xspace}
\newcommand{\oursSFT}{Causal SFT (ours)\xspace}
\newcommand{\wan}{Wan2.1\xspace}
\newcommand{\wanSmall}{Wan2.1-T2V-1.3B\xspace}
\newcommand{\wanLarge}{Wan2.1-T2V-14B\xspace}
\newcommand{\wanIV}{Wan2.1-I2V-14B\xspace}
\newcommand{\wanVace}{Wan2.1-VACE-14B\xspace}
\newcommand{\hthree}{MiniMax-H3\xspace}

\newcommand{\xgenJing}{XGEN-Jing\xspace}
\newcommand{\worldPlayTwo}{WorldPlay2\xspace}
\newcommand{\helixWorld}{HelixWorld\xspace}
\newcommand{\lingBot}{LingBot-World v2 Fast\xspace}
\newcommand{\hyWorld}{HY-World 1.5\xspace}
\newcommand{\lyra}{Lyra 2.0\xspace}
\newcommand{\sanaWM}{SANA-WM\xspace}
\newcommand{\dreamX}{DreamX-World\xspace}
\newcommand{\matrixGame}{Matrix-Game 3.5\xspace}

\newcommand{\hunyuanVideo}{HunyuanVideo 1.5\xspace}
\newcommand{\ltx}{LTX-2.3\xspace}
\newcommand{\sanaVideo}{SANA-Video\xspace}
\newcommand{\wanTwo}{Wan2.2\xspace}
\newcommand{\wanTwoTIV}{Wan2.2-TI2V\xspace}

\newcommand{\causVid}{CausVid\xspace}
\newcommand{\causVidLarge}{CausVid-14B (LightX2V)\xspace}
\newcommand{\selfForcing}{Self Forcing\xspace}
\newcommand{\causalForcing}{Causal Forcing\xspace}
\newcommand{\rollingForcing}{Rolling Forcing\xspace}
\newcommand{\raven}{RAVEN\xspace}
\newcommand{\longLive}{LongLive\xspace}
\newcommand{\longLiveTwo}{LongLive-2.0\xspace}

\newcommand{\krea}{Krea Realtime 14B\xspace}
\newcommand{\causalWanFV}{CausalWan2.2-A14B (FastVideo)\xspace}
\newcommand{\anyFlow}{AnyFlow\xspace}

\newcommand{\scopeVace}{Scope-VACE\xspace}
\newcommand{\cosmosSim}{Cosmos3-Nano-Sim-Transfer\xspace}
\newcommand{\cosmosNano}{Cosmos3-Nano\xspace}
\newcommand{\solarRenderer}{SolarRenderer\xspace}
\newcommand{\solarWMHthree}{SolarWM MiniMax-H3-33B\xspace}
\newcommand{\solarWMWanFive}{SolarWM Wan2.2-5B\xspace}
\newcommand{\joyAIEcho}{JoyAI-Echo-1.5\xspace}
\newcommand{\zing}{Zing-0.5\xspace}
\newcommand{\aBotWorld}{ABot-World\xspace}

\newcommand{\milliVid}{MilliVid\xspace}
\newcommand{\framePack}{FramePack\xspace}
\newcommand{\memLearner}{MemLearner\xspace}
\newcommand{\mosaiChunk}{MosaiChunk\xspace}
\newcommand{\packForcing}{PackForcing\xspace}
\newcommand{\vsa}{VSA\xspace}
\newcommand{\vbench}{VBench\xspace}
\newcommand{\vbenchLong}{VBench-Long\xspace}
\newcommand{\wbench}{WBench\xspace}
\newcommand{\worldMemBench}{WorldMemBench\xspace}

\newcommand{\vaceBench}{VACE-Bench\xspace}
\newcommand{\vaceBenchXL}{VACE-Bench-XL\xspace}

\newcommand{\paiBenchC}{PAI-Bench-C\xspace}
\input{dataset_macros.tex}
\newcommand{\dm}{DM\xspace}
\newcommand{\dmlong}{marginal distribution matching\xspace}

\newcommand{\E}{\mathbb{E}}
\newcommand{\KL}{D_{\mathrm{KL}}}
\newcommand{\sg}{\operatorname{sg}}
\newcommand{\N}{\mathcal{N}}

\newcommand{\X}{\mathbf{x}}
\newcommand{\Xgt}{\hat{\X}}
\newcommand{\Xtil}{\tilde{\X}}
\newcommand{\Xbar}{\bar{\X}}
\newcommand{\uth}{\mathbf{u}^\theta}
\newcommand{\vel}{\mathbf{v}}
\newcommand{\eps}{\boldsymbol{\epsilon}}
\newcommand{\xinoise}{\boldsymbol{\xi}}
\newcommand{\Dfake}{\mathbf{D}^\phi_t}
\newcommand{\Dteach}{\mathbf{D}_t}
\newcommand{\Dif}{\boldsymbol{\Delta}^\phi_t}
\newcommand{\xtar}{\mathbf{x}^\ast}
\newcommand{\zero}{\mathbf{0}}
\newcommand{\Id}{\mathbf{I}}

\newcommand{\cH}{\mathcal{H}}
\newcommand{\cJ}{\mathcal{J}}
\newcommand{\cL}{\mathcal{L}}

\title{Causal Parallel Decoding Distillation\\for Few-Step Autoregressive Video Generation}

\author[1,*]{Chao~Liu}
\author[2,*]{Ying~Shen}
\author[1,*]{Shaowei~Liu}
\author[1,*]{Julius~Berner}
\author[3,*]{Amirmojtaba~Sabour}
\author[4]{Liyuan~Zhu}
\author[1]{Alex~Trevithick}
\author[1]{Rafa\l{}~Karp}
\author[1]{Enting~Liu}
\author[1]{Shalini~De~Mello}
\author[2]{Ismini~Lourentzou}
\author[1]{Arash~Vahdat}

\affil[1]{NVIDIA}
\affil[2]{University of Illinois at Urbana-Champaign}
\affil[3]{University of Toronto}
\affil[4]{Stanford University\par\vspace{2pt}\textsuperscript{*}Co-first authors}

\begin{abstract}
\textbf{Abstract:} Autoregressive, few-step video diffusion models enable low-latency streaming by generating frames chunk by chunk, conditioned on a key--value (KV) cache of previous frames.
Such causal generation, however, can suffer from visual drift and large context requirements over long time horizons. While existing methods try to mitigate error accumulation by matching the distribution of a pretrained teacher on self-rollouts, they rely on additional distillation stages and trade sample diversity for quality. To tackle these, we introduce Causal Parallel Decoding Distillation (Causal PDD), a single-stage distillation framework that achieves superior quality and diversity by matching the chunk-wise trajectory of a causal teacher and the window-wise distribution of a bidirectional teacher.
To bound the attention cost over long horizons while preserving distant details, we introduce a learnable KV compressor and selector that compress older frames and retrieve relevant history.
Across text-to-video, camera-controlled image-to-video with viewpoint revisits, and depth-conditioned video-to-video generation, our method achieves state-of-the-art performance and long-horizon consistency in real time. 
\\[0.5em]
\textbf{Project Page:} \href{https://research.nvidia.com/labs/genair/causal-pdd}{https://research.nvidia.com/labs/genair/causal-pdd}
\vspace{-0.75em}
\end{abstract}

\begin{document}
\addtocontents{toc}{\protect\setcounter{tocdepth}{-10}}
\twocolumn[{%
  \renewcommand\twocolumn[1][]{#1}%
  \maketitle
  \begin{center}
    \captionsetup{type=figure}%
    \includegraphics[width=\textwidth]{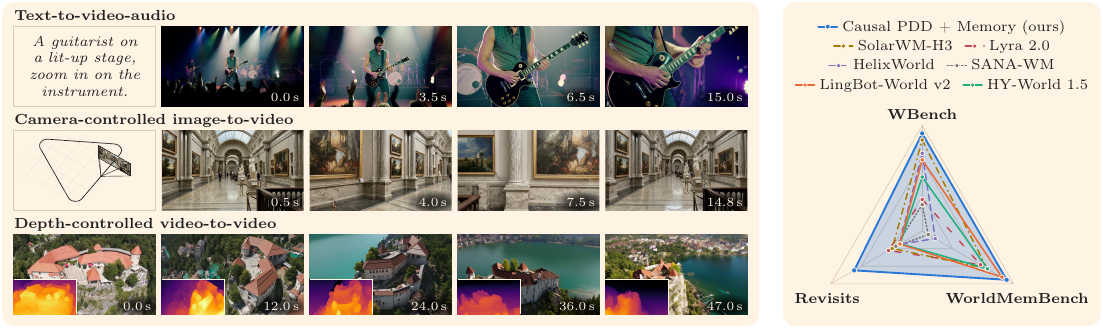}
    \captionof{figure}{\textbf{Long videos generated by few-step causal students.}
      Left: text-to-video-audio (\hthree~\cite{minimax2026h3}), camera-controlled image-to-video (\wanIV~\cite{wan2025}) with a revisit (0.5\,s vs.\@ 14.8\,s), and depth-controlled video-to-video (\wanVace~\cite{jiang2025vace}; depth at bottom left).
      Right: our memory-augmented \wanIV\ student and six baselines~\cite{gao2026lingbotworldv2,hyworld2025,ke2026helixworld,zhu2026sanawm,huang2026solarwm,shen2026lyra2}, comparing average scores on \wbench~\cite{ying2026wbench} (navigation), \worldMemBench~\cite{zhou2026worldmembenchcomprehensivebenchmarkmemory}, and 15\,s \isekaiReal\ (Revisits). Axes are independently rescaled for visibility.
      }
    \label{fig:teaser}
    \vspace{10pt}
  \end{center}%
}]
\thispagestyle{firststyle}

\section{Introduction}
\label{sec:intro}

Recent video diffusion and flow models can synthesize short video clips with high visual fidelity, strong prompt adherence, and coherent motion~\cite{wan2025,wu2025hunyuanvideo15,hacohen2026ltx2,nvidia2026cosmos3,minimax2026h3}. Most pretrained models rely on bidirectional attention to denoise an entire fixed-length sequence of frames jointly. While many distillation methods have turned these models into fast, few-step generators~\cite{lin2025apt,zheng2025rcm,fan2025phaseddmd,nie2026tmd,gu2026anyflow,shaul2026pdd,wang2026pdmd,cai2026mmm}, their bidirectional attention fundamentally hinders long, interactive video generation, which requires adapting the generation to changing input conditions in real time. In particular, the quadratic scaling of attention cost with sequence length limits video duration, the need to denoise the entire clip prevents streaming generation, and bidirectional attention makes it difficult to incorporate previously generated frames as context.\looseness-1

Autoregressive (AR) video diffusion models~\cite{sandai2025magi1,yin2025causvid,huang2025selfforcing} overcome these limitations by generating videos sequentially, chunk by chunk, conditioning each new chunk on previously generated chunks.
This causal formulation decouples the next-frame latency from the total video duration and enables streaming rollouts that adapt to online conditioning, such as prompts, camera trajectories, or source video streams. AR video diffusion models have enabled many applications beyond offline clip creation, such as interactive world models~\cite{robbyant2026lingbotworld,sun2026worldplay,zhang2026worldplay2,wang2026matrixgame3}, virtual environments and game simulation~\cite{zhu2025astra,inspatio2026world,nvidia2026cosmossim}, and streaming video-to-video synthesis~\cite{feng2025streamdiffusionv2,fosdick2026streamingvace,fang2026solarrenderer}.

\begin{figure*}[t]
  \centering
  \includegraphics[width=0.99\textwidth,trim=0 3bp 0 0]{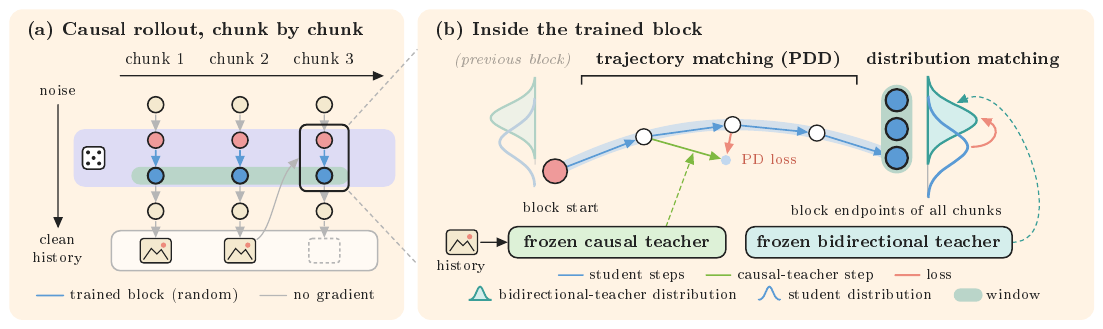}
  \caption{\textbf{\method.} (a) The student generates a video chunk by chunk; each chunk runs $N / L = 4$ block steps from noise to a clean chunk, which is detached and committed to the KV-cache history of the following chunks.
    Each iteration trains one randomly selected block in all chunks; the other blocks run fused without gradients.
    (b) In the selected block, the chunk-wise trajectory loss regresses the student's velocities onto those of a frozen causal teacher at the same intra-block states and history, and the window-wise \dmlong\ scores the block endpoints of all chunks jointly with a frozen bidirectional teacher.
    \Cref{sec:app:streaming} details streaming training.
    }
  \label{fig:method}
\end{figure*}

Despite these advantages, practical AR video generation faces three challenges: generation quality, sampling speed, and long-range consistency.
First, in terms of \emph{generation quality}, AR rollouts suffer from error accumulation~\cite{yin2025causvid,zhang2025framepack,huang2025selfforcing,cui2025selfforcingpp,liu2025rollingforcing}. This is because, during inference, each chunk is conditioned on the generator's own imperfect past outputs, whereas during training, the model is often conditioned on clean ground-truth history through block-causal attention and a key--value (KV) cache (i.e., teacher forcing) in causal supervised fine-tuning (SFT). This leads to a train--inference mismatch known as exposure bias~\cite{huang2025selfforcing,po2025bagger,wang2026cleanforcing}, causing colors to oversaturate, textures to blur, and motion dynamics to degrade. While several methods mitigate exposure bias by training on noisy or imperfect histories~\cite{chen2024diffusionforcing,li2025svi,guo2025resamplingforcing,yuan2026helios}, they do not fully capture errors accumulated during autoregressive inference. Training directly on self-generated rollouts could potentially address this mismatch, but is prohibitively expensive for many-step diffusion models.\looseness-1

Second, in terms of \emph{sampling speed} and related to the previous
discussion, AR diffusion models still require tens of iterative denoising steps
for each chunk of
frames~\cite{chen2024diffusionforcing,sandai2025magi1,chen2025skyreels}, which
hinders interactive deployment. Existing AR distillation recipes therefore train
a student that matches the distribution of a teacher using only a few steps per
chunk~\cite{yin2024dmd,yin2024dmd2,yin2025causvid}. Few-step generation enables self-rollouts of the student during training to further reduce exposure
bias~\cite{huang2025selfforcing,lin2025apt2,zhu2026causalforcing,cui2025selfforcingpp,yang2025longlive,liu2025rollingforcing,zheng2026causalrcm,zhang2026worldplay2};
However, these recipes typically require an additional stage that initializes
the student by matching the ordinary differential equation (ODE) trajectories of
the (causal) teacher model. Moreover, while achieving good visual quality, the
alternating training and the mode-seeking nature of distribution matching losses
often lead to unstable optimization and a lack of diversity.

Third, in terms of \emph{long-range consistency}, new chunks must remain
consistent with content from the distant past---for instance, preserving scene
geometry when a camera leaves a viewpoint and later returns to
it~\cite{ying2026wbench,ye2026mind}. But retaining the full KV cache causes
memory and per-step attention costs to grow linearly with video
length.
Bounding these costs with a sliding window and attention
sinks~\cite{xiao2024streamingllm,huang2025selfforcing,yang2025longlive,yi2025deepforcing}
discards distant frames, whereas progressively compressed
histories~\cite{zhang2025framepack} or fixed-size recurrent
states~\cite{po2025ssm,chen2025sanavideo,zhu2026sanawm} lose fine spatial
detail.

In this paper, we address these challenges with \emph{causal parallel decoding distillation} (Causal PDD), which trains a few-step block-causal student on its own rollouts while requiring only a single distillation stage, given a causal teacher.
\method jointly optimizes two objectives (\cref{fig:method}): \emph{chunk-wise trajectory matching}, which aligns each chunk's denoising trajectory with the causal teacher conditioned on the student's own history, and \emph{window-wise distribution matching}, which aligns the joint distribution of multiple consecutive chunks in a window with a bidirectional teacher. The former, which builds on parallel decoding distillation (PDD)~\cite{shaul2026pdd}, stabilizes training and mitigates mode collapse, whereas the latter preserves cross-chunk coherence and quality. Unlike classical distribution matching distillation (DMD)~\cite{yin2024dmd,yin2024dmd2}, which matches the distribution of the student's clean predictions, we match that of its intermediate states to the teacher's marginals~\cite{luo2025tdm,fan2025phaseddmd}, so that both objectives act on the same predictions.
To bound the attention cost over long horizons and preserve long-range consistency, we combine \method with learnable KV compression and retrieval~\cite{yuan2025nsa,deepseek2026v4}, which reduce the memory and attention cost of the history (\cref{fig:kvmem}).
During distillation, the student conditions on compressed, selectively retrieved history and receives trajectory targets from a causal teacher that attends to the full uncompressed history.
In summary, our main contributions are:
\begin{itemize}[itemsep=3pt]
  \item \textbf{Causal PDD:}
  We propose a single-stage, self-forced distillation method for few-step causal video generation that jointly optimizes chunk-wise trajectory matching with a causal teacher and window-wise distribution matching with a bidirectional teacher.
  \item \textbf{Learnable compression and retrieval:}
  We introduce learnable KV compression and chunk retrieval with full-history teacher supervision, reducing the cost of storing and attending to the student's history while preserving access to long-range context.
  \item \textbf{State-of-the-art performance in real time:}
  Across text-to-video (T2V), camera-controlled image-to-video (I2V), and depth-conditioned V2V generation, our four-step students achieve state-of-the-art performance and long-horizon consistency in real time (\cref{fig:teaser}).
\end{itemize}

\section{Related work}
\label{sec:related}
\label{sec:background}

\paragraph{Distillation}
Step distillation fine-tunes a multi-step teacher into a few-step student. Trajectory methods learn uniquely defined jumps along the teacher's probability-flow ODE; examples include knowledge distillation (KD)~\cite{luhman2021kd} (regression onto precomputed terminal states of this ODE) as well as Eulerian~\cite{song2023consistency,kim2024ctm,lu2025scm,geng2025meanflow,sabour2025alignyourflow} and Lagrangian flow maps~\cite{boffi2024flowmapmatching,boffi2025howtobuild,zhou2025tvm} (\cref{sec:app:related}).
PDD~\cite{shaul2026pdd} is a simple and scalable variant of the latter, where a single network evaluation predicts multiple velocities along the student's own trajectory, which are regressed onto the teacher's velocities. Distribution matching methods, on the other hand, only enforce a target distribution. DMD and related methods match the student's clean predictions to the teacher distribution~\cite{luo2023diffinstruct,yin2024dmd,yin2024dmd2,zhou2024sid,xu2025fdistill,wang2026pdmd} or, with an adversarial loss, to data~\cite{sauer2024ladd,lin2025apt}. Like TDM~\cite{luo2025tdm} and Phased DMD~\cite{fan2025phaseddmd}, \method instead matches the distribution of the student's intermediate states, so that the distribution matching and PDD losses can be optimized jointly. We propose a simple formulation with adversarial supervision, which requires neither separate experts as in Phased DMD nor importance sampling as in TDM.

\paragraph{AR video generation}
AR video diffusion models~\cite{chen2024diffusionforcing,sandai2025magi1,chen2025skyreels} generate videos chunk by chunk, conditioning each chunk on earlier ones, typically through a KV cache.
\causVid~\cite{yin2025causvid} initializes the few-step causal student with KD and then applies DMD, both with a bidirectional teacher and a history of data noised independently per chunk (diffusion forcing~\cite{chen2024diffusionforcing}).
\selfForcing and related methods~\cite{huang2025selfforcing,liu2025rollingforcing} reduce exposure bias by rolling out the student on its own history instead.
Other works initialize the student with KD from a causal teacher~\cite{zhu2026causalforcing} or with causal flow maps~\cite{lin2025apt2,zhao2026causalforcingpp,zheng2026causalrcm,gu2026anyflow}. Concurrent works initialize it with PDD~\cite{zhang2026worldplay2} or KD onto intermediate states~\cite{li2026tritd}, replace the DMD stage with Lagrangian flow maps~\cite{zhang2026smd}, or require an additional chunk-wise DMD stage~\cite{gao2026rmd}. All of them use ground-truth histories (teacher or diffusion forcing) in the first stage, and few keep a trajectory loss in the DMD stage~\cite{gu2026anyflow,li2026distillalign}. \method instead distills in a single stage, matching the trajectory of the causal teacher on the student's own history and the distribution of the bidirectional teacher on whole windows.
To scale to long videos without the full rollouts that prior methods run in every training iteration~\cite{lin2025apt2,cui2025selfforcingpp}, we carry the generated state across iterations like \longLive~\cite{yang2025longlive}, but we extend this schedule with overlapping windows to supervise temporal continuity across window boundaries, and learned KV compression and retrieval to retain access to distant context while reducing the student’s memory and attention costs.\looseness-1

\paragraph{Memory}
As the KV cache grows, storing and attending to the full history becomes increasingly expensive, motivating compression and selective retrieval of relevant past content.
Retrieval methods select past frames or cached keys and values by camera pose or scene geometry~\cite{xiao2025worldmem,yu2025contextasmemory,li2025vmem,huang2025memoryforcing,sun2026worldplay,wang2026matrixgame3,chen2026reworld}, by attention scores~\cite{ji2025memflow,yi2025deepforcing}, or with trainable sparse attention and routing~\cite{zhang2025vsa,cai2026moc,zhang2026mosaichunk}. Compressed memories tokenize distant frames more coarsely~\cite{zhang2025framepack,gu2025far}, downsample the history tokens~\cite{hong2025relic}, or compress the history latents~\cite{mao2026packforcing,zhang2026worldplay2}, and recurrent memories fold the context into a running state~\cite{po2025ssm,dalal2025ttt,chen2025sanavideo,zhu2026sanawm} (\cref{sec:app:related}).
Inspired by language models~\cite{yuan2025nsa,deepseek2025v32,deepseek2026v4}, we learn both the compression and the retrieval during causal SFT, directly on the cached keys and values: a compressor learns to pool cached keys and values of each history chunk
, and a selector uses the learned summary to retrieve the top-$k$ compressed history chunks with scores trained to match the model's dense attention over chunks.

\section{Preliminaries}
\label{sec:method:prelim}

All networks are conditioned on a text prompt and, depending on the task, on the first frame and a camera trajectory or on a depth video (\cref{sec:app:models}); we omit them from notation.

\paragraph{Flow models}
A pretrained rectified-flow model $\vel_t(\Xgt_t) \approx \E[\eps - \Xgt_0 \mid \Xgt_t]$ predicts the expected velocity of the interpolant $\Xgt_t = \alpha_t \Xgt_0 + \sigma_t\eps$ between data $\Xgt_0$ and noise $\eps \sim \N(\zero, \Id)$ at denoising time $t \in [0, 1]$, with $\alpha_t \coloneqq 1 - t$ and $\sigma_t \coloneqq t$~\cite{lipman2023flowmatching,liu2023rectifiedflow}.
Flow models can be sampled by numerically solving their probability flow ODE $\mathrm{d}\X_t = \vel_t(\X_t)\,\mathrm{d}t$, \eg, using Euler steps $\X_{k-1} = \X_k + (t_{k-1} - t_k)\,\vel_{t_k}(\X_k)$ on a fine grid $0 = t_0 < \dots < t_N = 1$ from noise $\X_N \sim \N(\zero, \Id)$ to a sample $\X_0$.\looseness-1

\paragraph{PDD} To accelerate this inherently iterative sampling process, PDD~\cite{shaul2026pdd} learns a \emph{parallel decoder} that predicts the velocities of a \emph{block} of $L$ consecutive time steps in parallel, using one linear output layer, or \emph{head}, per time step. These velocities define a student trajectory and are regressed onto the teacher velocity in an on-policy fashion during training.

More precisely, PDD groups the $N$ time steps into blocks with starting indices $n \in \{N, N-L, \dots, L\}$. One decoder evaluation at the \emph{block start} $\X_n$ yields velocities $\uth_n(k \mid \X_n)$ for the $L$ time steps $t_k$ ($n-L < k \le n$) of the block, which define a student trajectory via the Euler steps
\begin{equation}
  \X_{k-1} = \X_k + (t_{k-1} - t_k)\,\uth_n(k \mid \X_n).
  \label{eq:intra_block}
\end{equation}
Their step-size-weighted mean, the \emph{block velocity}
\begin{equation}
  \uth_n(\X_n) \coloneqq \sum_{k = n-L+1}^{n} \frac{t_k - t_{k-1}}{t_n - t_{n-L}}\,\uth_n(k \mid \X_n),
  \label{eq:block_velocity}
\end{equation}
advances $\X_n$ to its \emph{block endpoint} in one \emph{block step}
\begin{equation}
  \X_{n-L} = \X_n + (t_{n-L} - t_n)\,\uth_n(\X_n).
  \label{eq:pdd_prelim}
\end{equation}
The decoder is initialized from the teacher, and each of its $N$ heads from the teacher's final linear layer. Since the block velocity in \cref{eq:block_velocity} is a fixed linear combination of the $L$ heads of its block, the heads can be fused into one linear layer that outputs $\uth_n(\X_n)$ directly; at inference, a block step thus costs one network evaluation and a full sample $N / L$ evaluations.
Training is data-free: the block start $\X_n$ comes from the student's own block steps, run without gradients,\footnote{When data are available, PDD can instead draw the block start $\X_n = \Xgt_{t_n}$ by noising data~\cite{shaul2026pdd}; we use the data-free variant throughout.} and the student minimizes the parallel decoding (PD) loss
  $\E\bigl[\|\uth_n(k \mid \X_n) - \vel_{t_k}(\sg(\X_k))\|^2\bigr]$,
where the block $n$ and the time step $k$ of the block are sampled uniformly and $\sg$ is the stop-gradient operator.

\section{Method}
\label{sec:method}
We distill a video flow model into a causal parallel decoder that generates long videos chunk by chunk.
As shown in Fig.~\ref{fig:method}, the causal student receives two supervisions: within each block, PDD trains the student to follow a causal teacher per chunk; at the end of each block, \dmlong\ trains the student to match a bidirectional teacher over the whole window. We present causal distillation (\cref{sec:method:distill}) and KV compression and retrieval (\cref{sec:method:memory}).

\subsection{Causal PDD with distribution matching}
\label{sec:method:distill}
\label{sec:method:causal}
\label{sec:method:supervision}

\begin{figure*}[t]
  \centering
  \includegraphics[width=\textwidth]{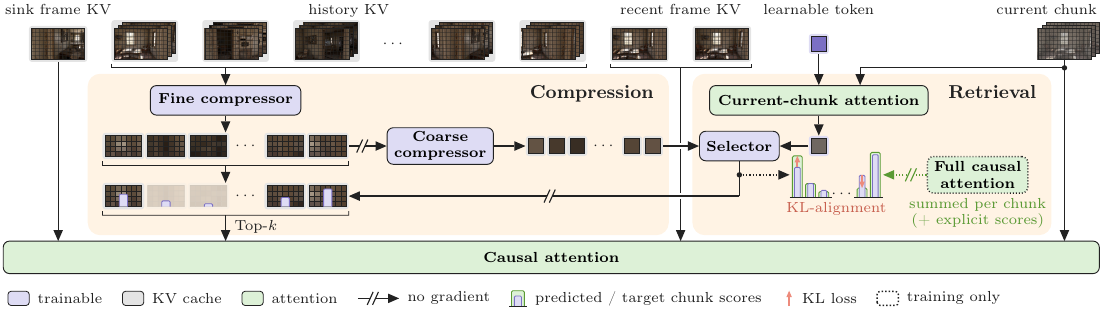}
  \caption{\textbf{KV compression and retrieval} in a self-attention layer.
    The KV tokens of the sink frame and a sliding window of recent frames stay uncompressed, while each history chunk is compressed into fine KV tokens and one coarse summary token used only for retrieval.
    The selector scores the coarse tokens with a learnable token that attends to the current chunk, and the fine tokens of the top-$k$ chunks (others faded) enter the causal attention together with the sink frame, sliding window, and current chunk.
    The selector is trained by a chunk-wise KL alignment of its scores to the full causal attention summed per chunk; camera-controlled models add the camera-frustum overlap with the current chunk as explicit scores.
    }
  \label{fig:kvmem}
\end{figure*}

\paragraph{Causal generation}
We split a video into $C$ chunks $\X=(\X^1, \dots, \X^C)$ of $f$ latent frames each and write
$    \cH_i \coloneqq (\X^1_0, \dots, \X^{i-1}_0)$
for the clean history of chunk $i$.
The \emph{bidirectional teacher} $\vel_t$ is the pretrained base model, which denoises all $C$ chunks jointly.
The \emph{causal teacher} $\vel_t(\cdot \mid \cH_i)$ is obtained from it by causal SFT (\eg, teacher forcing, resampling forcing~\cite{guo2025resamplingforcing}, or diffusion forcing~\cite{chen2024diffusionforcing}; see \cref{sec:app:rf}).
It is a block-causal transformer: chunk $\X^i$ attends to itself and, through a KV cache, to $\cH_i$~\cite{yin2025causvid,huang2025selfforcing}; the cache of chunk $i - 1$ is written by one forward pass on the clean chunk $\X^{i-1}_0$ at $t_0 = 0$.
The \emph{causal student} shares this architecture, is initialized from the causal teacher, and carries the PDD heads: writing $\uth_n(k \mid \X^i_n, \cH_i)$ and $\uth_n(\X^i_n \mid \cH_i)$ for the heads and the block velocity of chunk $i$ given its history, it advances each chunk from noise $\X^i_N \sim \N(\zero, \Id)$ to the clean chunk $\X^i_0$ in $N / L$ block steps of the form \cref{eq:pdd_prelim}.

\paragraph{Training overview}
As in self-forcing~\cite{huang2025selfforcing}, each iteration rolls out a window of $C$ chunks from noise, so that every history $\cH_i$ consists of the student's own detached chunks (\cref{fig:method}a).
One block starting index $n$, shared by all chunks, is selected per iteration; the other blocks run fused without gradients, so the block-start states $\X^i_n$ are detached.
Next, we define the two objectives of the selected block (\cref{fig:method}b). We drop the chunk index to denote the whole window, \eg, $\X_n \coloneqq (\X^i_n)_{i=1}^C$, and take all expectations over the block index $n$ and the student's rollout.

\paragraph{Chunk-wise trajectory matching}
The causal teacher supervises the selected block's heads via
\begin{equation*}
  \cL_{\mathrm{PD}}(\theta)
  \coloneqq \sum_{i=1}^{C} \E\Bigl[\bigl\|\uth_n(k \mid \X^i_n, \cH_i) - \vel^i_k\bigr\|^2\Bigr],
\end{equation*}
where $\vel^i_k \coloneqq \vel_{t_k}\bigl(\sg(\X^i_k) \mid \cH_i\bigr)$ and $\X^i_k$ follows \cref{eq:intra_block} within chunk $i$.
Since the teacher reads history $\cH_i$, the loss needs no ground-truth context.

\paragraph{Window-wise \dmlong}
A pointwise velocity target per chunk does not directly constrain the joint distribution of the chunks in a window, which can lead to visual drift. We therefore match the distribution of the endpoint window $\X_s \coloneqq \X_{n-L}$ at time $s \coloneqq t_{n-L}$ to the corresponding marginal of the pretrained bidirectional\footnote{Starting from a causal teacher alone, one could instead match its marginals, as also proposed in~\cite{bandyopadhyay2026cmd,park2026longtake}, with a causal fake network.} teacher $\vel_t$.
We re-noise the endpoint to a time $t \sim \mathcal{U}(s, t_n]$ inside the block with the forward transition kernel
\begin{equation}
  \Xtil_t = \alpha_{t|s}\,\X_s + \sigma_{t|s}\,\xinoise,
  \label{eq:renoise}
\end{equation}
with $\alpha_{t|s} \coloneqq \alpha_t / \alpha_s$, $\sigma^2_{t|s} \coloneqq \sigma^2_t - \alpha^2_{t|s}\sigma^2_s$, and $\xinoise \sim \N(\zero, \Id)$.
Unlike classical DMD-style distribution matching, which acts on clean predictions (see \cref{sec:app:alternatives} for its shortcomings in our setting), our objective acts on the block velocity, \ie, on the same heads as $\cL_{\mathrm{PD}}$. As in TDM~\cite{luo2025tdm} and Phased DMD~\cite{fan2025phaseddmd}, each block thus learns only the shorter transition between the states at $t_n$ and $s$. A \emph{fake network} $\eps^\phi_t$, initialized from the bidirectional teacher, estimates the score of the re-noised sample distribution in the noise parameterization and is trained by denoising score matching within the block,
\begin{align}
  \cL_{\mathrm{fake}}(\phi) &\coloneqq \E\Bigl[w(s,t)\,\bigl\|\xinoise - \sigma_{t|s}\sigma_t^{-1}\,\eps^\phi_t(\Xtil_t)\bigr\|^2\Bigr],
  \label{eq:fake}
\end{align}
with a variance-matched weight $w(s,t)$ (\cref{sec:app:fake}). As in DMD~\cite{yin2024dmd,yin2024dmd2}, the gradient of the KL divergence between the distribution of the re-noised samples and the teacher distribution can be approximated by the difference between the clean-video predictions of the fake network and the guided bidirectional teacher,
\begin{equation}
  \Dif(\Xtil_t) \coloneqq \alpha_t^{-1}\bigl(\Xtil_t - \sigma_t\,\eps^\phi_t(\Xtil_t)\bigr) - \bigl(\Xtil_t - \sigma_t\,\vel_t(\Xtil_t)\bigr);
  \label{eq:delta}
\end{equation}
see~\cref{sec:app:guidance}. For the block velocities $\uth_n(\X_n) \coloneqq (\uth_n(\X^i_n \mid \cH_i))_{i=1}^C$ of the chunks at the detached block start $\X_n$, we define the marginal variational score distillation (VSD) loss~\cite{wang2023prolificdreamer,yin2024dmd}
\begin{equation}
  \cL_{\mathrm{VSD}}(\theta) \coloneqq -\E\bigl[w(\X_n, \Xtil_t)\,\uth_n(\X_n) \cdot \sg\bigl(\Dif(\Xtil_t)\bigr)\bigr],
  \label{eq:ndm}
\end{equation}
where $w(\X_n, \Xtil_t)$ is a detached weight that includes DMD's normalizer~\cite{yin2024dmd} (\cref{sec:app:vsd}).
As in f-distill~\cite{xu2025fdistill}, a \emph{discriminator head} $\mathcal{D}^\psi$ on intermediate features of the frozen bidirectional teacher is trained to separate the re-noised windows $\Xtil_t$ from real clips $\Xgt_t$ noised to the same $t$, and the student minimizes the non-saturating adversarial loss $\cL_{\mathrm{GAN}}(\theta) \coloneqq \E[\operatorname{softplus}(-\mathcal{D}^\psi(\Xtil_t))]$.
The \dmlong\ (\dm) loss combines both terms,
\begin{equation}
    \cL_{\mathrm{DM}}(\theta) \coloneqq \cL_{\mathrm{VSD}}(\theta) + \lambda_{\mathrm{GAN}}\,\cL_{\mathrm{GAN}}(\theta).
    \label{eq:dm}
\end{equation}
The gradient of $\cL_{\mathrm{DM}}$ reaches every head of the block in every chunk through \cref{eq:block_velocity}.
We alternate $K$ updates of the fake network and the discriminator with one student update on
$\cL_{\mathrm{PD}}(\theta) + \cL_{\mathrm{DM}}(\theta)$,
each on a fresh rollout.

\paragraph{Teacher choice}
One could also use the causal teacher in $\cL_{\mathrm{DM}}$, which would require only a single teacher model and align the target distributions of the PD and \dm\ losses more closely (\cref{sec:app:alternatives}).
However, due to the lack of strong pretrained causal teachers, we use the pretrained bidirectional teacher for $\cL_{\mathrm{DM}}$, which performs better in our ablation (\cref{tab:ablation}).

\subsection{KV compression and retrieval}
\label{sec:method:memory}

During generation with our \method student, the KV-cache memory and per-chunk attention cost grow rapidly with video length. To address this, we learn two-level compression and top-$k$ chunk selection modules in a causal SFT stage (\cref{fig:kvmem}).

\paragraph{Compression}
We organize the historical KV cache into three partitions at each self-attention layer.
The KV tokens of the first latent frame stay uncompressed as an attention sink~\cite{xiao2024streamingllm}, as do those in a sliding window of recent frames; the remaining history is compressed chunk by chunk as it leaves the window.
The \emph{fine compressor} pools non-overlapping spatiotemporal KV patches $P$ of each evicted chunk using a learnable query MLP, \ie,
\begin{equation*}
  [\mathbf{k}^{\mathrm{fine}}_P,\mathbf{v}^{\mathrm{fine}}_P]
  \coloneqq \operatorname{Attn}\bigl(
    \operatorname{MLP}(\bar{\mathbf{K}}_P),
    \mathbf{K}_P,[\mathbf{K}_P,\mathbf{V}_P]\bigr).
\end{equation*}
Here, $\operatorname{Attn}$ denotes unscaled dot-product attention, $\bar{\mathbf{K}}_P$ averages $\mathbf{K}_P$ over $P$, and $\mathbf{K}_P$, $\mathbf{V}_P$ stack the keys and values, where the former are unrotated and rescaled by a learned gate. Rotary encoding is applied afterward to $\mathbf{k}^{\mathrm{fine}}_P$ at the patch centroid (\cref{sec:app:kvmech}).

\paragraph{Retrieval}
The \emph{coarse compressor} applies the same pooling with separate MLP and gate parameters to each chunk's fine tokens, yielding a retrieval-key matrix $\mathbf{K}^{\mathrm{coarse}}$ with one row per chunk. A learnable \emph{selector token} appended to the transformer input attends to the current chunk at each self-attention layer to produce a retrieval query $\mathbf{q}$. For a given chunk, we score the compressed history chunks by
\begin{equation}
  \pi^{\theta,\eta} \coloneqq
  \operatorname{softmax}\bigl(
    \hat{\mathbf{K}}^{\mathrm{coarse}}\hat{\mathbf{q}}\, / \sqrt{D}
  \bigr),
  \label{eq:retrieval_distribution}
\end{equation}
which depends on the parameters $\eta$ of the coarse compressor, selector token, and retrieval projections, as well as the backbone parameters $\theta$.
Here, $\hat{\mathbf{q}}\in\mathbb{R}^{D}$ and $\hat{\mathbf{K}}^{\mathrm{coarse}}$ denote the query and coarse keys after learned projections and rotary encoding (\cref{sec:app:kvmech}). Following learned KV selection methods in language models~\cite{yuan2025nsa,deepseek2026v4}, we retrieve the fine-level KV tokens of the $k$ chunks with largest entries in $\pi^{\theta,\eta}$ for causal attention, alongside the uncompressed sink frame, sliding window, and current chunk.
This bounds the attention cost of the history independently of the video length and retrieves at most $k$ chunks relevant to the current one.

We supervise the selector using chunk-level importance from dense causal attention, augmented with explicit scores derived from conditioning. Let $A^h_{q,k}$ denote the post-softmax attention score in head $h$ from query $q$ in the current chunk to key $k$.
We define the \emph{chunk-wise importance scores} $\alpha$ as
\begin{equation}
  \alpha_j \coloneqq
  \operatorname{mean}_h
  \operatorname{max}_q
  \sum\nolimits_{k\in\mathcal{K}_j} A^h_{q,k},
\end{equation}
where $\mathcal{K}_j$ indexes the uncompressed keys of historical chunk $j$. In our camera-conditioned setting, we combine the normalized importance scores with a softmax-normalized camera-frustum overlap distribution $\gamma$~\cite{liao2026memorizon} to obtain the target $\pi^\star\coloneqq(1-c)\alpha/\|\alpha\|_1+c\,\gamma$, where $c$ is a hyperparameter. We then minimize the chunk-averaged selector loss
\begin{equation}
  \mathcal{L}_{\mathrm{select}}(\theta,\eta)
  \coloneqq \mathbb{E}\bigl[D_{\mathrm{KL}}(\sg(\pi^\star)\|\pi^{\theta,\eta})\bigr],
  \label{eq:selector_loss}
\end{equation}
with $\pi^{\theta,\eta}$ from \cref{eq:retrieval_distribution} (\cref{sec:app:kvmech}).

\paragraph{Training}
We jointly train the backbone, compressors, and the selector in an additional causal SFT stage (memory SFT), before the final causal distillation.
As shown in \cref{fig:kvmem}, the
denoising loss updates the backbone and fine compressor through attention to the
selected history chunks; $\mathcal{L}_{\mathrm{select}}(\theta,\eta)$ also updates
the backbone through the retrieval query and trains the coarse compressor and selector.
We detach the fine-level KV tokens before coarse compression, blocking the gradients
of $\mathcal{L}_{\mathrm{select}}$ into the fine compressor along this path.
We then train Causal PDD with Memory by initializing the student from the memory-augmented causal model obtained after memory SFT, retaining its learned KV compression and retrieval modules.
During distillation, the student attends to the uncompressed KV tokens of the sink frame, sliding window, and current chunk, together with the fine KV tokens of the top-$k$ retrieved chunks. We freeze its pretrained memory modules and update only its causal backbone.
For the frozen causal teacher, we use the model obtained before the memory SFT stage, so that it attends to the full history without compression or selection, via its own KV cache computed from the student's detached clean chunks.

\section{Experiments}
\label{sec:exp}
\begin{table*}[t]
  \captionsetup{singlelinecheck=false}
  \scriptsize
  \begin{minipage}[t]{\columnwidth}
  \centering
  \setlength{\tabcolsep}{2.2pt}
  \caption{\textbf{\vbench and diversity.} Top: 1.3B models; bottom: 14B models; all rows are evaluated by us on 5\,s videos with the protocol of \cref{sec:app:results:t2v}. Div.\@ measures the diversity using mean pairwise L2 distance between V-JEPA~2~\cite{assran2025vjepa2} features over five seeds.}
  \label{tab:vbench}
  \resizebox{\columnwidth}{!}{%
  \begin{tabular}{@{}lcCC@{\benchgap}c@{}}
    \toprule
    Method & Total$\uparrow$ & Quality$\uparrow$ & Semantic$\uparrow$ & Div.$\uparrow$ \\
    \midrule
    \causVid~\cite{yin2025causvid} & 82.97 & 84.01 & 78.79 & 16.18 \\
    \selfForcing~\cite{huang2025selfforcing} & 84.07 & 84.80 & 81.12 & 20.30 \\
    Causal SMD~\cite{zhang2026smd} & 84.22 & 85.27 & 80.02 & 19.80 \\
    \anyFlow{}-FAR (4 steps)~\cite{gu2026anyflow} & 84.45 & 85.35 & 80.83 & \third{21.05} \\
    DistillAlign~\cite{li2026distillalign} & \third{84.50} & 85.51 & 80.45 & \second{23.49} \\
    \causalForcing~\cite{zhu2026causalforcing} & \second{84.88} & 85.86 & 80.96 & 20.82 \\
    \ours & \best{85.01} & 86.18 & 80.31 & \best{24.34} \\
    \midrule
    \krea{}~\cite{krea2025realtime} & 84.39 & 85.08 & 81.61 & 17.09 \\
    \causalWanFV{}~\cite{fastvideo2025causalwan} & 83.25 & 83.77 & 81.16 & \third{19.27} \\
    \causVidLarge{}~\cite{lightx2v2025causvid} & \third{84.77} & 85.66 & 81.23 & 13.97 \\
    \anyFlow{}-FAR (4 steps)~\cite{gu2026anyflow} & \second{84.97} & 85.75 & 81.87 & \second{19.75} \\
    \ours & \best{85.22} & 86.14 & 81.50 & \best{21.80} \\
    \bottomrule
  \end{tabular}%
  }
  \end{minipage}\hfill
  \begin{minipage}[t]{\columnwidth}
  \centering
  \setlength{\tabcolsep}{1.8pt}
  \caption{\textbf{\vbenchLong and diversity.} All rows are evaluated by us on 60\,s videos with the protocol of \cref{sec:app:results:t2v}; scores are means over five seeds. Rank is the average rank over the six \vbenchLong\ metrics among the rows shown; Div.\ (as in \cref{tab:vbench}) does not enter it. \causalForcing uses its long-video checkpoint; \selfForcing, which has none, rolls out its 5\,s checkpoint with a sliding attention window.}
  \label{tab:vbench_long}
  \label{tab:app:long60_reeval}
  \resizebox{\columnwidth}{!}{%
  \begin{tabular}{@{}lcCCCCCCc@{}}
    \toprule
    Method & Rank$\downarrow$ & Subj.$\uparrow$ & Bg.$\uparrow$ & Mot.$\uparrow$ & Dyn.$\uparrow$ & Aes.$\uparrow$ & Img.$\uparrow$ & Div.$\uparrow$ \\
    \midrule
    \selfForcing~\cite{huang2025selfforcing} & 5.67 & 96.56 & 96.13 & 98.12 & 37.83 & 54.75 & 65.87 & \second{19.85} \\
    \causalForcing~\cite{zhu2026causalforcing} & 5.33 & 95.63 & 95.12 & 97.57 & 96.42 & 54.63 & 67.00 & 11.80 \\
    \longLiveTwo~\cite{chen2026longlive2} & 4.33 & 97.22 & 96.63 & 98.75 & 67.18 & 54.35 & 64.33 & \third{19.55} \\
    \rollingForcing~\cite{liu2025rollingforcing} & 4.00 & 97.65 & 96.58 & 98.64 & 34.35 & 58.58 & 69.75 & 18.72 \\
    \causVid~\cite{yin2025causvid} & \third{3.67} & 97.72 & 96.67 & 98.16 & 48.53 & 57.33 & 64.72 & 17.07 \\
    \longLive~\cite{yang2025longlive} & \second{3.50} & 97.59 & 96.61 & 98.74 & 43.29 & 59.43 & 67.86 & 16.41 \\
    \midrule
    \ours & \best{1.50} & 98.08 & 96.94 & 99.04 & 46.56 & 61.79 & 72.55 & \best{23.59} \\
    \bottomrule
  \end{tabular}%
  }

  \end{minipage}
\end{table*}

\begin{table*}[t]
  \centering
  \scriptsize
  \setlength{\tabcolsep}{1.15pt}
  \renewcommand{\benchgapwidth}{\dimexpr 2\tabcolsep + 0.42em\relax}
  \caption{\textbf{I2V comparison.}
\wbench~\cite{ying2026wbench} reports quality, setting, interaction, consistency, and physical scores on its navigation (Navi) split.
\worldMemBench~\cite{zhou2026worldmembenchcomprehensivebenchmarkmemory} reports video quality (Vid.), static memory (Static), dynamic memory (Dyn.), and camera following (Cam); we redefine Cam as one minus the mean of the normalized translation and rotation pose errors, so that it lies in $[0, 1]$ (\cref{sec:app:benchmarks}).
\isekaiReal\ (\cref{sec:app:isekai}) reports LPIPS, DINOv2 similarity, and revisit pose accuracy (RPA@10, the fraction of revisit pairs below an angular pose error threshold, integrated over thresholds up to $10^\circ$) between anchor and return frames at 15\,s.
Avg.\ is the mean of each benchmark's metrics, using $1-\text{LPIPS}$ for \isekaiReal.
Type is camera (C) or action (A) control; for action-controlled models on \isekaiReal, we convert the camera path to actions, which can lead to inaccuracies.
$*$ and $\dagger$ mark baselines we evaluated on \wbench\ and \worldMemBench, respectively; $\ddagger$ marks an unreleased causal checkpoint reported on \wbench only.}
  \label{tab:camera}
  \begin{tabular}{@{}lc@{\benchgap}rRRRRR@{\benchgap}rRRRR@{\benchgap}rRRR@{}}
    \toprule
    & & \multicolumn{6}{@{}c@{\benchgap}}{\wbench\ Navi$\uparrow$} & \multicolumn{5}{@{}c@{\benchgap}}{\worldMemBench{}$\uparrow$} & \multicolumn{4}{@{}c@{}}{\isekaiReal\ 15\,s} \\
    \cmidrule(r{\benchgapwidth}){3-8}\cmidrule(r{\benchgapwidth}){9-13}\cmidrule{14-17}
    Model & Type & Avg. & Qual. & Set. & Int. & Cons. & Phys. & Avg. & Vid. & Static & Dyn. & Cam & Avg.$\uparrow$ & LPIPS$\downarrow$ & DINO$\uparrow$ & RPA$\uparrow$ \\
    \midrule
    \joyAIEcho{}$^{\dagger}$~\cite{duan2026joyai} & A/C & \third{81.0} & 81.1 & 77.5 & 87.9 & 88.3 & 70.1 & 0.558 & 0.619 & 0.574 & 0.790 & 0.250 & 0.257 & 0.752 & 0.465 & 0.059 \\
    \xgenJing{}$^{\ddagger}$~\cite{xgen2026jing} & C & \third{81.0} & 81.3 & 91.6 & 78.7 & 83.7 & 69.8 & -- & -- & -- & -- & -- & -- & -- & -- & -- \\
    \zing{}$^{\dagger}$~\cite{chen2026zing} & A & \third{81.0} & 80.6 & 77.8 & 84.2 & 88.5 & 73.8 & 0.578 & 0.631 & 0.769 & 0.537 & 0.374 & 0.302 & 0.619 & 0.524 & 0.000 \\
    \solarWMHthree{}$^{*\dagger}$~\cite{huang2026solarwm} & C & 80.9 & 79.2 & 76.8 & 88.1 & 87.6 & 72.8 & 0.549 & 0.537 & 0.594 & 0.629 & 0.435 & 0.329 & 0.650 & 0.547 & 0.090 \\
    \helixWorld{}$^{\dagger}$~\cite{ke2026helixworld} & C & 79.9 & 79.2 & 76.5 & 86.4 & 86.4 & 70.9 & 0.430 & 0.551 & 0.399 & 0.490 & 0.280 & 0.249 & 0.744 & 0.474 & 0.017 \\
    \lingBot~\cite{gao2026lingbotworldv2} & C & 79.4 & 81.8 & 76.8 & 82.8 & 86.5 & 69.1 & \third{0.583} & 0.609 & 0.530 & 0.696 & 0.498 & 0.244 & 0.684 & 0.416 & 0.000 \\
    \worldPlayTwo{}$^{*\dagger}$~\cite{zhang2026worldplay2} & A & 78.6 & 81.2 & 76.5 & 79.8 & 87.2 & 68.2 & 0.582 & 0.619 & 0.690 & 0.748 & 0.270 & 0.319 & 0.641 & 0.552 & 0.047 \\
    \hyWorld~\cite{hyworld2025} & C & 78.1 & 78.1 & 72.2 & 86.8 & 86.9 & 66.3 & 0.550 & 0.593 & 0.824 & 0.294 & 0.487 & 0.240 & 0.663 & 0.358 & 0.026 \\
    \lyra{}$^{\dagger}$~\cite{shen2026lyra2} & C & 76.4 & 77.1 & 73.2 & 85.6 & 79.3 & 66.7 & 0.534 & 0.601 & 0.806 & 0.102 & 0.625 & 0.369 & 0.600 & 0.652 & 0.057 \\
    \sanaWM~\cite{zhu2026sanawm} & C & 76.0 & 79.3 & 76.1 & 82.2 & 80.7 & 61.9 & 0.414 & 0.488 & 0.371 & 0.415 & 0.383 & 0.288 & 0.677 & 0.507 & 0.035 \\
    \matrixGame{}$^{*}$~\cite{qian2026matrixgame35} & C & 75.6 & 79.5 & 72.6 & 85.5 & 78.8 & 61.5 & 0.304 & 0.516 & 0.378 & 0.240 & 0.082 & \third{0.545} & 0.525 & 0.775 & 0.386 \\
    \solarWMWanFive{}$^{*\dagger}$~\cite{huang2026solarwm} & C & 75.4 & 79.5 & 72.0 & 82.3 & 80.1 & 63.0 & 0.274 & 0.460 & 0.186 & 0.212 & 0.237 & 0.243 & 0.680 & 0.389 & 0.019 \\
    \dreamX~\cite{dreamx2026world} & C & 75.0 & 77.5 & 80.8 & 78.6 & 74.9 & 63.3 & 0.411 & 0.612 & 0.434 & 0.563 & 0.036 & 0.224 & 0.709 & 0.358 & 0.023 \\
    \aBotWorld{}$^{\dagger}$~\cite{jiang2026abotworld0} & A & 74.7 & 76.8 & 71.4 & 84.0 & 79.5 & 61.7 & 0.234 & 0.505 & 0.205 & 0.198 & 0.027 & 0.247 & 0.644 & 0.339 & 0.045 \\
    \midrule
    \ours & C & \second{81.2} & 81.2 & 76.8 & 87.9 & 88.6 & 71.4 & \best{0.599} & 0.605 & 0.727 & 0.610 & 0.454 & \second{0.691} & 0.415 & 0.906 & 0.583 \\
    \oursMemory & C & \best{81.4} & 81.2 & 75.5 & 89.2 & 88.9 & 72.1 & \second{0.594} & 0.606 & 0.631 & 0.629 & 0.509 & \best{0.744} & 0.357 & 0.886 & 0.705 \\
    \bottomrule
  \end{tabular}
  \par\smallskip{\raggedright\footnotesize\par}
\end{table*}

\begin{table*}[t]
  \centering
  \scriptsize
  \setlength{\tabcolsep}{0.80pt}
  \renewcommand{\benchgapwidth}{\dimexpr 2\tabcolsep + 0.38em\relax}
  \caption{\textbf{V2V generation.} \vaceBenchXL~\cite{jiang2025vace} reports the Gemini~3.1~Pro judge score of PDD~\cite{shaul2026pdd} (Judge; 1--4, the mean of prompt alignment, visual quality, and motion quality, two judgments per clip), motion error (Mot.), depth SI-RMSE (Depth), and cross-seed diversity (Div.; mean pairwise L2 distance of VideoMAE~\cite{tong2022videomae} features over three seeds); \isekaiReal\ evaluates revisits at 15\,s and 60\,s, averaging $1-\text{LPIPS}$, DINOv2 similarity, and RPA@10 (Avg.; metrics as in \cref{tab:camera}). For the baselines, we evaluated the official checkpoints. All models use four sampling steps. See \cref{sec:app:results:v2v} for further results.}
  \label{tab:v2v}
  \begin{tabular}{@{}l@{\benchgap}cccc@{\benchgap}cCCC@{\benchgap}cCCC@{}}
    \toprule
    & \multicolumn{4}{@{}c@{\benchgap}}{\vaceBenchXL} & \multicolumn{4}{@{}c@{\benchgap}}{\isekaiReal\ 15\,s} & \multicolumn{4}{@{}c@{}}{\isekaiReal\ 60\,s} \\
    \cmidrule(r{\benchgapwidth}){2-5}\cmidrule(r{\benchgapwidth}){6-9}\cmidrule{10-13}
    Method & VLM Judge$\uparrow$ & Mot.$\downarrow$ & Depth$\downarrow$ & Div.$\uparrow$ & Avg.$\uparrow$ & LPIPS$\downarrow$ & DINO$\uparrow$ & RPA$\uparrow$ & Avg.$\uparrow$ & LPIPS$\downarrow$ & DINO$\uparrow$ & RPA$\uparrow$ \\
    \midrule
    \scopeVace (\longLive-1.3B)~\cite{fosdick2026streamingvace,yang2025longlive} & 2.64 & 1.18 & 1.30 & 0.673 & 0.438 & 0.572 & 0.618 & 0.268 & 0.413 & 0.594 & 0.591 & 0.242 \\
    \scopeVace (\krea)~\cite{fosdick2026streamingvace,krea2025realtime} & \second{2.71} & \third{1.07} & 1.13 & \third{0.767} & 0.522 & 0.507 & 0.655 & 0.418 & 0.539 & 0.541 & 0.687 & 0.470 \\
    \cosmosSim~\cite{nvidia2026cosmos3simtransfer} & 2.57 & \second{0.78} & \second{0.81} & \second{0.804} & \third{0.681} & 0.473 & 0.729 & 0.786 & \second{0.651} & 0.536 & 0.720 & 0.768 \\
    \solarRenderer~(block-causal)~\cite{fang2026solarrenderer} & \third{2.65} & \third{1.07} & \third{0.97} & 0.732 & \second{0.685} & 0.456 & 0.765 & 0.746 & \third{0.646} & 0.546 & 0.814 & 0.671 \\
    \midrule
    \ours & \best{2.87} & \best{0.73} & \best{0.71} & \best{0.815} & \best{0.837} & 0.246 & 0.905 & 0.852 & \best{0.668} & 0.485 & 0.806 & 0.683 \\
    \bottomrule
  \end{tabular}
\end{table*}

\subsection{Setting}
\label{sec:exp:setting}

\paragraph{Models}
We distill \wanSmall and 14B~\cite{wan2025} for T2V generation, \hthree~\cite{minimax2026h3} for T2VA generation, \wanIV\ for camera-controlled generation, and \wanVace~\cite{jiang2025vace} for V2V generation into 4-step causal students with a chunk size of $3$ latent frames for the Wan-based models (16 fps) and $5$ for the H3-based models (24 fps).

\paragraph{Data}
We train on a curated mixture of real and synthetic videos.
We generate synthetic videos using our teachers for the T2V experiments and we add curated web data for the camera-controlled and V2V experiments, with camera poses and depth annotated by ViPE~\cite{huang2025vipe} where needed (\cref{sec:app:datasets}).
Following prior work~\cite{chen2026reworld,hong2025relic,wu2026infiniteworld,robbyant2026lingbotworld,sun2026worldplay}, we also train on videos with viewpoint revisits to learn long-range memory. Because such revisits are rare in our other data sources, we render videos across diverse 3D scenes using \isekai~\cite{karp2026isekai3dsdgplatformdiverse}, with ground-truth camera trajectories and authored revisits.
We also evaluate revisit capabilities using \isekai; however, for a fair comparison, our benchmark, \isekaiReal, uses held-out environments with unseen camera paths, and we restyle each initial frame photorealistically. Still, such camera paths may be rarer in the training data of some baselines.

\paragraph{Pipeline}
We obtain each causal teacher from the bidirectional base model by causal SFT, starting at the base model's native duration, with an additional stage at the target duration for longer-horizon students.
Camera-controlled I2V follows the same stages after an initial bidirectional SFT stage that adds the camera conditioning to the base model (\cref{sec:app:impl}).
We initialize each student from its causal teacher, optionally with the KV memory of \cref{sec:method:memory} after a further memory SFT stage. Distillation is then a single stage following \cref{sec:method:distill}, and the bidirectional teacher is the base model (the T2V base model for camera control).
To train on videos longer than the base model's time horizon, we extend the streaming training of \longLive~\cite{yang2025longlive} to overlapping windows, on which we apply the \method losses.
We carry the history (and compressed KV memory) across windows and stagger the windows across the batch, so that every iteration covers the entire video range; optionally, we randomly replace the history before a window with ground-truth frames, mixing self-forcing and teacher forcing across windows (\cref{sec:app:streaming}).

\subsection{Results}
\label{sec:exp:results}

\begin{figure}[t]
  \centering
  \includegraphics[width=0.99\columnwidth,trim=0 1.4bp 0 0]{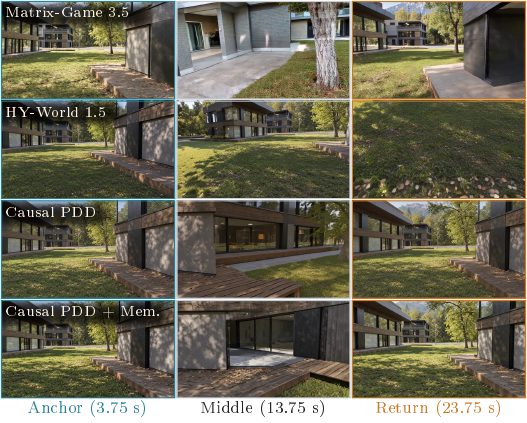}
  \caption{\textbf{Revisiting capabilities.} The camera rotates away from the 3.75\,s view and returns at 23.75\,s. Compared to \matrixGame and \hyWorld, \ours and \method{} + Memory (ours) recover the building view.}
  \label{fig:revisit}
\end{figure}

\begin{figure}[t]
  \centering
  \includegraphics[width=\columnwidth,trim=0 1.8bp 0 0]{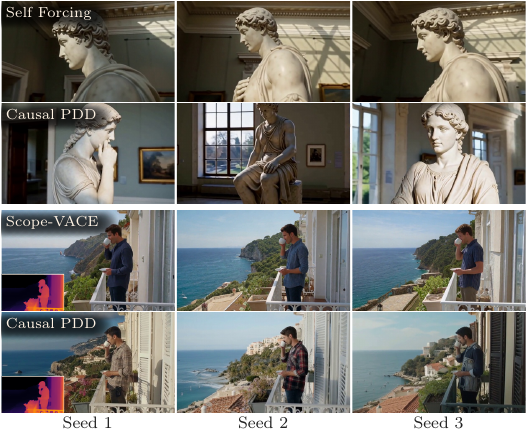}
  \caption{\textbf{Diversity across random seeds.}
    T2V (top pair): \selfForcing~\cite{huang2025selfforcing} and \method on \hthree~\cite{minimax2026h3}, showing the frame at the same timestamp for a fixed prompt.
    V2V (bottom pair): \scopeVace\ (\krea)~\cite{fosdick2026streamingvace,krea2025realtime} and \method, showing frames at 2\,s for a fixed depth sequence (inset) and the prompt ``A man drinking coffee on a balcony by the sea.''}
  \vspace{-1em}
  \label{fig:diversity_main}
\end{figure}

\paragraph{T2V}
\Cref{tab:vbench} shows that our 4-step causal \wanSmall\ and
\wanLarge\ students outperform state-of-the-art baselines of the same size on 5\,s videos in overall VBench score and achieve state-of-the-art diversity. \Cref{fig:diversity_main} further illustrates the improved diversity.
While our pipeline requires causal SFT to train the causal teacher, it uses a single distillation stage and avoids expensive teacher-trajectory pre-computations required for KD initialization in \selfForcing~\cite{huang2025selfforcing}.
\causalForcing~\cite{zhu2026causalforcing} and \krea~\cite{krea2025realtime} require yet another stage before KD initialization. On 60\,s videos (\cref{tab:app:long60_reeval}), our 45\,s-trained \wanSmall\ student also achieves the best average rank and highest diversity on \vbenchLong~\cite{huang2024vbench,huang2024vbenchpp}. \Cref{sec:app:results:t2v} provides protocol details, additional metrics, and visualizations, including \hthree~\cite{minimax2026h3}.

\paragraph{Camera-controlled I2V}
In \cref{tab:camera}, we evaluate the camera-controlled I2V setting on three benchmarks: \wbench~\cite{ying2026wbench} navigation, \worldMemBench~\cite{zhou2026worldmembenchcomprehensivebenchmarkmemory}, and our \isekaiReal revisit benchmark (\cref{sec:app:isekai}).
We evaluate two camera-controlled \wanIV students distilled with streaming \method over a 15\,s horizon.
The base variant uses full, uncompressed KV history and, with probability 0.5, ground-truth history across training windows (\cref{sec:app:streaming}).
The memory variant, \method{} + Memory, adds learnable KV compression and top-10 retrieval (\cref{sec:method:memory}).
Compared with 14 recent camera- and action-controlled world models, \method takes the top place by overall score on all three benchmarks. Our memory variant retains comparable performance while reducing peak eager backbone and KV-cache memory by 58\% at 15\,s and 72\% at 30\,s compared to the full KV cache (\cref{sec:app:results:speed}).
\Cref{fig:revisit} illustrates their revisiting capabilities on \isekaiReal, and \cref{sec:app:results:camera} provides additional examples and comparisons.

\paragraph{V2V}
Finally, we distill \wanVace~\cite{jiang2025vace} for depth-conditioned video generation with streaming \method over a 15\,s horizon.
On \vaceBenchXL, an extended version of \vaceBench~\cite{jiang2025vace} (\cref{sec:app:vacexl}), \cref{tab:v2v} reports the Gemini judge score following prior works~\cite{shaul2026pdd}, two metrics from prior work of how closely the video follows its depth condition, and cross-seed diversity.
Since the depth input fixes the scene layout and motion, seeds can mainly differ in appearance, such as lighting, colors, and textures, to which the semantic V-JEPA~2 features of \cref{tab:vbench} are largely invariant; we therefore measure diversity with VideoMAE features (\cref{sec:app:results:v2v} lists both for completeness).
\method obtains the best judge score, motion error, depth SI-RMSE, and diversity, as well as the best revisit averages on \isekaiReal\ at both durations.
\Cref{sec:app:results:v2v} provides the per-axis judge scores and additional results and comparisons.

\paragraph{Inference speed}
With our streaming engine (CUDA graphs, sequence parallelism, and decoding overlapped with denoising; \cref{sec:app:results:speed}), the camera-controlled \wanIV\ student with KV memory generates 60\,s rollouts in real time on a single NVIDIA GB300 GPU (16\,fps with the Wan decoder, 18\,fps with TAEHV~\cite{bohan2025taehv}) and at 53\,fps on eight GPUs with the Wan decoder. The \wanVace\ student reaches 20\,fps on four GPUs and 27\,fps on eight GPUs for 15\,s rollouts with the Wan decoder (\cref{sec:app:results:speed}).

\subsection{Ablation}

\Cref{tab:ablation} ablates \method on \vbenchLong~\cite{huang2024vbench,huang2024vbenchpp} with our \wanLarge\ student trained on 15\,s videos.
The PD loss alone yields low aesthetic and imaging quality; reusing the causal teacher for the \dm\ loss recovers most of it but barely changes consistency and smoothness.
Without the PD loss, dynamics, aesthetics, and diversity collapse (\cref{fig:app:pd_stability}).
Removing VSD reduces quality, consistency, and smoothness, while removing GAN preserves the latter two but lowers dynamic degree and imaging quality.
Ground-truth history across windows is closest to the full method and best on background consistency, which motivates mixing both histories for our camera-controlled student.
\Cref{sec:app:mem_ablation} ablates the training of the KV memory compressor and selector.
\looseness-1

\begin{table}[t]
  \centering
  \scriptsize
  \setlength{\tabcolsep}{1.6pt}
  \caption{\textbf{Ablations of \method} on \vbenchLong, 15\,s (\wanLarge, trained on 15\,s).
    PD is the loss $\cL_{\mathrm{PD}}$, VSD and GAN are the terms of the \dm\ loss in \cref{eq:dm}, Bi its bidirectional teacher (\xmark: causal teacher), and SF refers to self-forcing (\xmark: ground-truth history across windows).
    Rank is the mean rank over the six \vbenchLong\ metrics; Div.\ follows \cref{tab:vbench}.
    }
  \label{tab:ablation}
  \vspace{-0.1cm}
  \resizebox{\columnwidth}{!}{%
  \begin{tabular}{@{}ccccccCCCCCCc@{}}
    \toprule
    PD & VSD & GAN & Bi & SF & Rank$\downarrow$ & Subj.$\uparrow$ & Bg.$\uparrow$ & Mot.$\uparrow$ & Dyn.$\uparrow$ & Aes.$\uparrow$ & Img.$\uparrow$ & Div.$\uparrow$ \\
    \midrule
    \cmark & \xmark & \xmark & -- & \cmark & 5.75 & 96.17 & 95.73 & 98.04 & \third{60.87} & 53.99 & 59.72 & \second{25.75} \\
    \xmark & \cmark & \cmark & \cmark & \cmark & 5.33 & 96.23 & 94.69 & \best{99.39} & 15.89 & 45.84 & 65.04 & 10.60 \\
    \cmark & \cmark & \cmark & \xmark & \cmark & 4.75 & 96.45 & 95.72 & 98.04 & \best{69.73} & 56.58 & 64.63 & 23.90 \\
    \cmark & \xmark & \cmark & \cmark & \cmark & 3.67 & 96.85 & 95.90 & 98.38 & \second{64.98} & 56.88 & \third{65.17} & \best{25.96} \\
    \cmark & \cmark & \xmark & \cmark & \cmark & \third{3.33} & \best{97.61} & \third{96.24} & \second{98.78} & 50.78 & \second{57.62} & 63.90 & 24.85 \\
    \cmark & \cmark & \cmark & \cmark & \xmark & \second{3.00} & \third{97.43} & \best{96.37} & 98.45 & 57.79 & \third{57.45} & \second{65.36} & \third{25.58} \\
    \midrule
    \cmark & \cmark & \cmark & \cmark & \cmark & \best{2.17} & \second{97.55} & \second{96.26} & \third{98.68} & 59.20 & \best{57.68} & \best{65.71} & 25.38 \\
    \bottomrule
  \end{tabular}%
  }
\end{table}

\section{Conclusion}
\label{sec:conclusion}

We introduced \method, a single-stage distillation method that trains few-step causal video generators on their own rollouts by matching the chunk-wise trajectory of a causal teacher and the window-wise distribution of a bidirectional teacher.
Combined with a learnable KV compressor and selector that bound the attention cost of long histories, our four-step students achieve state-of-the-art quality and long-horizon consistency in real time across T2V, camera-controlled I2V, and depth-conditioned V2V generation.

Our streaming training can scale distillation to even longer horizons, with longer training videos or with extrapolation beyond the teachers' horizon, which we leave to future work.
At such horizons, the compressed KV cache can be evicted or compressed further, as it keeps growing even though the compute per chunk stays nearly fixed.
Finally, as strong pretrained causal video diffusion models become available, \method with only a causal teacher could enable single-stage recipes without additional initialization or causal SFT.

{
    \small
    \bibliographystyle{plainnat}
    \bibliography{main}
}

\clearpage
\appendix
\addtocontents{toc}{\protect\setcounter{tocdepth}{2}}
\renewcommand{\contentsname}{Contents of the appendix}
\tableofcontents

\section{Extended related work}
\label{sec:app:related}

\paragraph{Trajectory matching}
Trajectory methods learn a uniquely defined, but possibly complex, map between points on the teacher's probability-flow ODE.
Knowledge distillation~\cite{luhman2021kd} regresses the student onto precomputed ODE solutions of the teacher, which are expensive to generate; causal video distillation uses it to initialize the student before DMD~\cite{yin2025causvid,huang2025selfforcing}.
Progressive distillation learns large jumps from the composition of smaller ones~\cite{salimans2022progressive,boffi2024flowmapmatching,frans2025shortcut,boffi2025howtobuild,guo2025splitmeanflow,hafner2025dreamer4}, and its errors compound over the composed steps.
Eulerian flow maps~\cite{kim2024ctm,boffi2024flowmapmatching,geng2025meanflow,sabour2025alignyourflow} differentiate the map with respect to its start time, through teacher solver steps in discrete time~\cite{kim2024ctm} or through a Jacobian-vector product that is sensitive to numerical precision~\cite{lu2025scm,zheng2025rcm}.
Consistency models~\cite{song2023consistency,song2024ict,luo2023lcm,lu2025scm} are the special case in which every jump ends at the clean data.
Lagrangian flow maps~\cite{boffi2024flowmapmatching,boffi2025howtobuild,zhou2025tvm,tong2025freeflow} differentiate with respect to the end time and query the teacher at the student's own prediction, which permits training without data~\cite{tong2025freeflow} but still requires a Jacobian-vector product or a finite difference.
PDD~\cite{shaul2026pdd} and $\pi$-Flow~\cite{chen2025piflow} instead obtain the velocities of several steps from a single forward pass and regress them onto the teacher's velocities along the student's own trajectory.
This needs no Jacobian-vector product and can be done without data, at the cost of more output channels.
The concurrent SMD~\cite{zhang2026smd} is a special case of Lagrangian flow maps in which the end time enters only a parametric head without learnable parameters: it keeps a single velocity per step and regresses it onto teacher velocities along the student's own step.
\method\ builds its chunk-wise trajectory matching on PDD, with a causal teacher that reads the student's own history, and thus needs neither Jacobian-vector products nor ground-truth histories (\cref{sec:method:distill}).

\paragraph{Distribution matching}
Distribution matching only requires the student's samples to follow the teacher distribution, which allows simpler, non-unique maps.
Adversarial distillation~\cite{sauer2024add,sauer2024ladd} and post-training~\cite{lin2025apt,lin2025apt2} train a discriminator, often lightweight heads on the features of a pretrained network, to separate student samples from real or teacher-generated data.
They converge quickly but inherit the alternating optimization and mode collapse of GANs, and on real data alone they cannot distill classifier-free guidance.
Variational score distillation~\cite{wang2023prolificdreamer,luo2023diffinstruct,yin2024dmd} instead estimates the gradient of the reverse KL divergence from the difference between the teacher and a fake network trained on the generated distribution.
Variants change the divergence~\cite{xu2025fdistill,zhou2024sid}, add an adversarial loss~\cite{yin2024dmd2}, match intermediate states instead of clean predictions~\cite{luo2025tdm,fan2025phaseddmd}, extend it to several sampling steps by moment matching~\cite{salimans2024momentmatching}, or distill causal students~\cite{yin2025causvid,huang2025selfforcing}.
On its own, variational score distillation needs no data, but the alternating updates of two full networks can be unstable, and the mode-seeking reverse KL tends to reduce diversity.

\paragraph{Combinations}
Trajectory matching stays closer to the teacher but learns a more complex map that is harder to scale, whereas distribution matching converges faster and yields sharper details but is prone to mode collapse.
Several methods therefore combine the two families: flow maps or transition matching with distribution matching~\cite{zheng2025rcm,gu2026anyflow,nie2026tmd,tong2025freeflow}, and knowledge distillation~\cite{yin2024dmd} or causal consistency distillation~\cite{li2026distillalign} with DMD; DMD has also been combined with SFT on long videos~\cite{cai2026mmm}.
\method\ combines them in a single stage (\cref{sec:method:distill}): the chunk-wise trajectory matching above and a \dm\ loss with an adversarial term, which matches the endpoint marginals to those of a bidirectional teacher.

\paragraph{Teachers on the student's rollout}
Context-Matched Distillation~\cite{bandyopadhyay2026cmd} and LongTake~\cite{park2026longtake} evaluate a causal teacher on the student's own history as the score in DMD, the former in place of the bidirectional teacher and the latter in addition to it, for the later chunks of a rollout.
For causal video, SMD~\cite{zhang2026smd} instead regresses the student's velocity onto a causal teacher along the student's rollout, but it starts from a causal ODE initialization and uses no distribution matching.
Its bidirectional teacher only adds a guidance correction.
OPSD-V~\cite{liu2026opsdv} post-trains an already distilled student by regressing its velocities onto an EMA copy of itself that reads real-video history.
Rollout-Marginal Distillation~\cite{gao2026rmd} also supervises self-rollouts chunk-wise and video-wise, but with DMD in two successive stages and a chunk teacher that scores each chunk without its history.
\method\ takes trajectory targets from the causal teacher on the student's history in one stage and keeps the bidirectional teacher for $\cL_{\mathrm{DM}}$ (\cref{sec:method:distill,sec:app:alternatives}).

\paragraph{Training on long rollouts}
Self-Forcing++~\cite{cui2025selfforcingpp} rolls out the full video in every iteration and applies DMD to one random 5\,s window of it, so the cost of an iteration grows with the horizon.
AAPT~\cite{lin2025apt2} also generates the long video within one iteration, in segments on a detached KV cache, and its discriminator scores segments that overlap by 1\,s.
\longLive~\cite{yang2025longlive} instead extends the video by the next 5\,s clip in each iteration, on the stored, detached KV cache, and applies DMD to that clip alone.
Our streaming training builds on this schedule (\cref{sec:app:streaming}).
\rollingForcing~\cite{liu2025rollingforcing} trains on rollouts of at most 27 latent frames and re-encodes the first frame of its DMD window with the VAE, as we do for the clip start (\cref{sec:app:streaming}).

\paragraph{Memory by retrieval}
Parameter-free rules prune or select the KV cache of a causal video model by attention or inner-product scores between queries and cached keys~\cite{yi2025deepforcing,ji2025memflow,lv2026lightforcing,xu2026sparseforcing}, by the distance of the camera poses~\cite{yi2026worldkv,chen2026reworld}, or by the redundancy or ease of denoising of the cached tokens~\cite{yi2026worldkv,xiao2026decoprune}.
None of these rules compresses: a cached token is either attended at full resolution or left out.
\vsa~\cite{zhang2025vsa} and Mixture of Contexts (MoC)~\cite{cai2026moc} retrieve a few tiles or chunks within one long sequence, with scores on mean-pooled keys that are learned end-to-end with the generative model.
For autoregressive models, learned selectors have been trained with signals other than the attention of the model: LongLive-RAG~\cite{hu2026longliverag} trains its latent encoder offline as an autoencoder, and the concurrent MosaiChunk~\cite{zhang2026mosaichunk} trains its router to match the prediction of the frozen generator under an oracle memory.
MemLearner~\cite{yu2026memlearner} reads an uncompressed context through query tokens and is trained by the diffusion loss alone, and StoryMem~\cite{zhang2025storymem} keeps a small bank of keyframes from previous shots.

\paragraph{Compressed and recurrent memory}
Compressed memories patchify distant frames with larger kernels at the input of the model~\cite{zhang2025framepack,gu2025far,yuan2026helios}, downsample the history tokens spatially with a fixed schedule~\cite{hong2025relic}, or encode the history latents with learned encoders~\cite{mao2026packforcing,zhang2026worldplay2,wu2026infiniteworld}; PackForcing~\cite{mao2026packforcing} also selects among its compressed blocks by query--key products.
Recurrent memories fold the context into a running state, such as the hidden state of a state-space model~\cite{po2025ssm,savov2025statespacediffuser}, the weights of test-time-trained layers~\cite{dalal2025ttt}, the state of linear attention~\cite{chen2025sanavideo,zhu2026sanawm,xi2026videodeltanet}, or a recurrently updated context~\cite{wu2025memorypack}; VideoSSM~\cite{yu2025videossm} does so for the keys and values evicted from the cache.

\paragraph{Relation to our memory}
Few-step video models often train their memory during distillation~\cite{hong2025relic,mao2026packforcing} or already in the bidirectional SFT~\cite{wang2026matrixgame3,zhang2026worldplay2}; like ReWorld~\cite{chen2026reworld}, we train ours in a causal SFT stage and freeze it during distillation.
Our contribution is a memory that learns both compression and retrieval on the cached keys and values themselves, as language models do~\cite{yuan2025nsa,deepseek2026v4} (\cref{sec:method:memory,sec:app:kvmech}).
For compression, a learned pooling of the keys and values within each layer replaces the fixed spatial downsampling of RELIC~\cite{hong2025relic} and needs no further pass over latents or pixels.
For retrieval, the selector takes the top-$k$ compressed chunks as in PackForcing, but with learned scores instead of training-free query--key products.
Whereas the routers of MoC and MosaiChunk are trained through the generation loss and by matching the prediction under an oracle memory, these scores are supervised by the attention that the model itself assigns to each chunk of the uncompressed history~\cite{deepseek2025v32}, mixed with the camera overlap for camera control.

\section{Distillation}
\label{sec:app:distill}
\Cref{alg:cpdd} summarizes one training iteration of \cref{sec:method:distill} on a single window.

\begin{algorithm*}[t]
  \caption{\textbf{Single-window training of \method.}}
  \label{alg:cpdd}
  \algrenewcommand\algorithmicrequire{\textbf{Input:}}
  \algrenewcommand{\algorithmiccomment}[1]{\hfill{\color{black!45}\(\triangleright\) #1}}
  \algtext*{EndFor}
  \algtext*{EndIf}
  \footnotesize
  \begin{algorithmic}[1]
    \Require student $\uth$; causal teacher $\vel_t(\cdot \mid \cH)$; bidirectional teacher $\vel_t$; fake network $\eps^\phi_t$; discriminator $\mathcal{D}^\psi$;\newline time steps $t_0 < \dots < t_N$ in blocks of $L$; $C$ chunks per window; $K$ critic updates per student update
    \For{iteration $j = 1, 2, \dots$}
      \State $n \sim \mathcal{U}\{L, 2L, \dots, N\}$; \quad $s \gets t_{n-L}$ \label{alg:cpdd:block} \Comment{selected block; its endpoint is $\X_s \coloneqq \X_{n-L}$}
      \For{chunk $i = 1, \dots, C$} \label{alg:cpdd:rollout}
        \State $\cH_i \gets \sg(\X^1_0, \dots, \X^{i-1}_0)$ \label{alg:cpdd:hist} \Comment{history of chunk $i$}
        \State $\X^i_N \sim \N(\zero, \Id)$
        \For{block $b = N, N - L, \dots, L$}
          \State $\X^i_{b-L} \gets \X^i_b + (t_{b-L} - t_b)\,\sg_{b \neq n}\bigl(\uth_b(\X^i_b \mid \cH_i)\bigr)$ \Comment{\cref{eq:pdd_prelim}; stop-gradient unless $b = n$}
        \EndFor
      \EndFor
      \State $\Xtil_t \gets \alpha_{t|s}\,\X_s + \sigma_{t|s}\,\xinoise$ with $t \sim \mathcal{U}(s, t_n]$, $\xinoise \sim \N(\zero, \Id)$ \label{alg:cpdd:renoise} \Comment{re-noised endpoints, \cref{eq:renoise}}
      \If{$j \bmod (K + 1) = 0$} \label{alg:cpdd:update} \Comment{student update, every $(K + 1)$-th iteration}
        \State $\cL_{\mathrm{PD}} \gets \sum_{i=1}^{C} \bigl\|\uth_n(k \mid \X^i_n, \cH_i) - \vel_{t_k}\bigl(\sg(\X^i_k) \mid \cH_i\bigr)\bigr\|^2$ with $k \sim \mathcal{U}\{n - L + 1, \dots, n\}$ \Comment{causal teacher, \cref{eq:intra_block}}
        \State $\cL_{\mathrm{DM}} \gets \cL_{\mathrm{VSD}} + \lambda_{\mathrm{GAN}}\,\cL_{\mathrm{GAN}}$ from $\vel_t(\Xtil_t)$, $\eps^\phi_t(\Xtil_t)$, $\mathcal{D}^\psi(\Xtil_t)$ \Comment{bidirectional teacher, \cref{eq:ndm,eq:dm}}
        \State Update $\theta$ with $\cL_{\mathrm{PD}} + \cL_{\mathrm{DM}}$
      \Else \Comment{critic update}
        \State $\Xgt_t \gets$ a real clip $\Xgt_0$ noised to $t$ \label{alg:cpdd:real}
        \State $\cL_{\mathrm{disc}} \gets \operatorname{softplus}\bigl(\mathcal{D}^\psi(\Xtil_t)\bigr) + \operatorname{softplus}\bigl(-\mathcal{D}^\psi(\Xgt_t)\bigr)$
        \State Update $\phi$ with $\cL_{\mathrm{fake}}$ of \cref{eq:fake} and $\psi$ with $\cL_{\mathrm{disc}}$ \label{alg:cpdd:last}
      \EndIf
    \EndFor
  \end{algorithmic}
\end{algorithm*}

\subsection{Matching objective and guided teacher}
\label{sec:app:guidance}
Let $\tilde q^\theta_t$ denote the marginal of the re-noised endpoint window $\Xtil_t$ in \cref{eq:renoise} and $p_t$ the distribution whose score the bidirectional teacher provides at time $t$ (the marginal of $\Xgt_t$ for an exact teacher).
The \dm\ objective of a block is $\KL(\tilde q^\theta_t \,\|\, p_t)$ at its \emph{critic times} $t \in (s, t_n]$, which we draw at least $10^{-3}$ above $s$.
Its gradient with respect to $\theta$ is~\cite{yin2024dmd}
\begin{equation*}
  \E\Bigl[\bigl(\partial_\theta \Xtil_t\bigr)^{\!\top}\bigl(\nabla \log \tilde q^\theta_t(\Xtil_t) - \nabla \log p_t(\Xtil_t)\bigr)\Bigr].
\end{equation*}
Writing both scores through clean predictions, with the fake network for the first, gives the score difference $\alpha_t \sigma_t^{-2}\,\Dif(\Xtil_t)$ with $\Dif$ from \cref{eq:delta}; as in DMD, the VSD loss replaces the remaining time-dependent factor by the normalized weight of \cref{sec:app:vsd}.
The update is a semi-gradient with the fake network trained on the current student; it vanishes if $\Dif(\Xtil_t) = 0$ at all critic times of the block, that is, if $\tilde q^\theta_t = p_t$ under an exact fake network.
For an exact teacher, the transition kernel maps $p_s$ to $p_t$ and is injective on distributions; matching the re-noised student distribution to $p_t$ therefore also matches the distribution of the block endpoint to $p_s$, \ie, $\X_s \sim p_s$.

\paragraph{Classifier-free guidance}
As in DMD~\cite{yin2024dmd}, the teacher velocity in \cref{eq:delta} and normalizer $A$ (\cref{sec:app:vsd}) uses classifier-free guidance~\cite{ho2022cfg} at scale $\omega$,
\begin{equation*}
  \vel_t(\Xtil_t) \coloneqq \vel_t(\Xtil_t \mid c) + (\omega - 1)\bigl(\vel_t(\Xtil_t \mid c) - \vel_t(\Xtil_t \mid \varnothing)\bigr),
\end{equation*}
with conditions $c$ and negative prompt $\varnothing$.
It corresponds to the score of the tilted density
\begin{equation*}
  \tilde p_t \propto p_t(\cdot \mid c)^{\omega}\,p_t(\cdot \mid \varnothing)^{1 - \omega},
\end{equation*}
which takes the place of $p_t$ above and is in general not the marginal path of a diffusion process.
The objective thus pulls the re-noised endpoint marginals toward $\tilde p_t$ at every critic time rather than toward the distribution of guided teacher samples; the PD targets, in contrast, follow the guided causal teacher.

\subsection{Fake loss}
\label{sec:app:fake}
The transition kernel in \cref{eq:renoise} has the conditional score $-\xinoise / \sigma_{t|s}$, and denoising score matching regresses the model score $-\eps^\phi_t(\Xtil_t) / \sigma_t$ onto it; scaled by $\sigma_{t|s}$, the residual is the unit-noise residual of \cref{eq:fake}.
The factor $\sigma_{t|s} / \sigma_t$ converts between two noise scales: $\eps^\phi_t$ predicts the total noise of $\Xtil_t$ relative to clean data, of scale $\sigma_t$, whereas only the transition noise $\xinoise$, of scale $\sigma_{t|s}$, is observed.
At the optimum,
\begin{equation*}
  \eps^\phi_t(\Xtil_t) = \frac{\sigma_t}{\sigma_{t|s}}\,\E[\xinoise \mid \Xtil_t] = -\sigma_t\,\nabla \log \tilde q^\theta_t(\Xtil_t).
\end{equation*}

\paragraph{Variance-matched weight}
In clean-data coordinates, the loss in \cref{eq:fake} reads
\begin{align*}
  \cL_{\mathrm{fake}}(\phi) &= \E\Bigl[\bar w\,\bigl\|\Dfake(\Xtil_t) - \xtar\bigr\|^2\Bigr],
  \quad \bar w \coloneqq w\,\frac{\alpha_t^2\,\sigma^2_{t|s}}{\sigma_t^4},
\end{align*}
where $\Dfake(\Xtil_t) \coloneqq (\Xtil_t - \sigma_t\,\eps^\phi_t(\Xtil_t)) / \alpha_t$ is the fake network's clean prediction, the first term of \cref{eq:delta}, and the target is~\cite{fan2025phaseddmd}
\begin{equation*}
  \xtar \coloneqq \frac{1}{\alpha_t}\Bigl(\Xtil_t - \frac{\sigma_t^2}{\sigma_{t|s}}\,\xinoise\Bigr) = \frac{\X_s}{\alpha_s} - \frac{\alpha_t\,\sigma_s^2}{\alpha_s^2\,\sigma_{t|s}}\,\xinoise.
\end{equation*}
Its conditional mean $\E[\xtar \mid \Xtil_t]$ is the clean prediction of the exact score, but its noise diverges as $t \to s$ for $s > 0$.
For Gaussian data with variance $\tau^2$ and $\X_s \sim p_s$, its per-coordinate variance is
\begin{align*}
  \operatorname{Var}[\xtar \mid \Xtil_t] &= \kappa\,\frac{\tau^2 \sigma_t^2}{\alpha_t^2 \tau^2 + \sigma_t^2}, \\
  \kappa &\coloneqq \frac{\sigma_t^2}{\rho\,\sigma^2_{t|s}} \geq 1, \\
  \rho &\coloneqq \frac{\alpha_s^2 \tau^2}{\alpha_s^2 \tau^2 + \sigma_s^2},
\end{align*}
that is, $\kappa$ times the posterior variance of the clean data in ordinary denoising, where $\rho$ is the fraction of the variance of $\X_s$ that stems from the data.
An unweighted clean-data regression ($\bar w = 1$) is thus dominated by short transitions, and we instead set $\bar w = \kappa^{-1/2}$, that is,
\begin{equation}
  \bar w = \sqrt{\rho}\,\frac{\sigma_{t|s}}{\sigma_t}, \qquad
  w(s,t) = \frac{\sigma_t^3\,\sqrt{\rho}}{\alpha_t^2\,\sigma_{t|s}},
  \label{eq:variance_matched}
\end{equation}
with $\tau^2 = 1$ for normalized latents.
The weighted target $\bar w\,\xtar$, and with it the gradient of the loss with respect to the prediction, then has the conditional variance of ordinary denoising for all $s$ and $t$, so the gradient stays bounded for short transitions without clamping.
For the terminal block ($s = 0$), $\sigma_{t|s} = \sigma_t$ and $\rho = 1$, so $\bar w = 1$ and \cref{eq:fake} is the denoising loss $\|\Dfake(\Xtil_t) - \X_0\|^2$ on clean samples, as in DMD~\cite{yin2024dmd}.

\paragraph{Relation to Phased DMD and TDM}
The regression onto the conditional score of the transition kernel is the score matching within subintervals of Phased DMD~\cite{fan2025phaseddmd}, which bounds the loss for $t \to s$ by clamping the weight $1 / \sigma^2_{t|s}$ of the $\sigma_{t|s}$-scaled residual to $[0, 10]$ instead.
TDM~\cite{luo2025tdm} trains its fake network by denoising toward the student's clean prediction of the step, with importance weights that account for sampling $\Xtil_t$ from the transition kernel; \cref{eq:fake} needs neither a clean prediction, which a block does not produce (\cref{sec:app:alternatives}), nor importance weights.

\paragraph{One fake network for all blocks}
\label{sec:app:onefake}
A single fake network that is conditioned only on the critic time requires disjoint critic intervals: if the intervals of two blocks overlapped, the re-noised endpoints of both would reach the fake network at the same time $t$, and it would estimate the score of their mixture instead of the score of $\tilde q^\theta_t$ that either block needs.
With the disjoint intervals $(t_{n-L}, t_n]$, the critic time $t$ identifies the block, so one time-conditioned fake network serves all blocks, as in TDM~\cite{luo2025tdm}.
Phased DMD~\cite{fan2025phaseddmd} can instead draw the critic times of a phase from the nested interval $(s, 1)$, because it trains its phases one after another, each with its own generator expert and a fake network re-initialized from the teacher.
For critic times that all generation steps share, Wu~\etal~\cite{wu2026critic} condition the critic on the generation step, since a step-agnostic critic then estimates the score of a mixture across steps.

\subsection{VSD loss}
\label{sec:app:vsd}
The detached weight in \cref{eq:ndm} is
\begin{align*}
  w(\X_n, \Xtil_t) &\coloneqq \frac{t_n - s}{Cd\,\alpha_s\,A},\\
  A &\coloneqq \frac{1}{Cd}\,\bigl\|\Xbar_0 - \Dteach(\Xtil_t)\bigr\|_1,
\end{align*}
where $d$ is the dimension of a chunk and $A$ is the DMD normalizer~\cite{yin2024dmd}: the mean absolute difference between the block's clean prediction and the guided teacher's clean prediction, the second term of \cref{eq:delta},
\begin{align*}
  \Xbar_0 &\coloneqq \X_n - t_n\,\uth_n(\X_n) = \frac{t_n \X_s - s \X_n}{t_n - s},\\
  \Dteach(\Xtil_t) &\coloneqq \Xtil_t - \sigma_t\,\vel_t(\Xtil_t).
\end{align*}
Since $\X_n$ is detached and $\X_s = \X_n + (s - t_n)\,\uth_n(\X_n)$, \cref{eq:ndm} equals, up to a constant,
\begin{equation*}
  \E\biggl[\frac{1}{Cd}\,\frac{\X_s}{\alpha_s} \cdot \sg\biggl(\frac{\Dif(\Xtil_t)}{A}\biggr)\biggr],
\end{equation*}
which is DMD's update of the endpoint on the clean-data scale $\X_s / \alpha_s$, with gradient
\begin{align*}
  \nabla_\theta \cL_{\mathrm{VSD}}(\theta) &= \E\biggl[\frac{1}{Cd\,\alpha_s}\,\bigl(\partial_\theta \X_s\bigr)^{\!\top}\,\frac{\Dif(\Xtil_t)}{A}\biggr],\\
  \partial_\theta \X_s &= \sum_{k = n-L+1}^{n} (t_{k-1} - t_k)\,\partial_\theta \uth_n(k \mid \X_n).
\end{align*}
Every head of the block thus receives the normalized difference weighted by its step size, in every chunk.
The factor $1 / \alpha_s$ is the chain rule of $\X_s / \alpha_s$, for which \cref{eq:renoise} reads $\alpha_t\,(\X_s / \alpha_s) + \sigma_{t|s}\,\xinoise$, the form of DMD's forward process; it applies the same relative correction in every block, from $\alpha_s \ll 1$ in the first to $\alpha_s = 1$ in the terminal block.
For the terminal block ($s = 0$), \cref{eq:ndm} is the DMD loss on clean samples with critic times in $(0, t_L]$.
In line with the factor $1 / (Cd)$ of the weight, the squared error of $\cL_{\mathrm{PD}}$ is averaged over the $Cd$ coordinates of the window in practice.

\subsection{Rationale for matching endpoint marginals}
\label{sec:app:alternatives}
\paragraph{Clean predictions}
DMD2~\cite{yin2024dmd2} matches the distribution of the clean predictions that every step of its multi-step generator makes.
A block step instead ends at $\X_s$ with $s > 0$, except for the terminal block.
A clean sample would then require heads for all remaining time steps $t_n, \dots, t_1$ in every block, which makes each block a one-step generator whose PD regression spans the whole remaining trajectory, or a rollout of the remaining blocks to $t_0$ with gradients, as in the flow-map backward simulation of \anyFlow~\cite{gu2026anyflow}.
Memory and time of the student update then grow with the number of chained evaluations, which is prohibitive for a 14B model on a window of $C$ chunks.

\paragraph{Intermediate states}
Matching the re-noised endpoint marginals instead reuses the block evaluation of the PD loss: each block learns only its own transition, the \dm\ gradient enters the block velocity $\uth_n(\X_n)$ that its heads compose, and matching at the critic times of the block also matches the endpoint marginal for an exact teacher (\cref{sec:app:guidance}).
TDM~\cite{luo2025tdm} and Phased DMD~\cite{fan2025phaseddmd} likewise match re-noised intermediate states of a few-step student (\cref{sec:app:fake}); unlike both, we train all blocks of one student jointly on causal self-rollouts, together with the chunk-wise PD regression.

\paragraph{Causal teacher}
The \dm\ loss could also use the causal teacher with a causal fake network (\cref{sec:method:distill}), as Context-Matched Distillation~\cite{bandyopadhyay2026cmd} does for each chunk given the student's history and LongTake~\cite{park2026longtake} for the chunks beyond the window of its bidirectional teacher.
At intermediate times $s > 0$, the joint distribution of intermediate states across chunks induced by the causal teacher (and thus the PD loss) does not, in general, coincide with that of the bidirectional teacher.
Using a causal teacher and fake network in $\cL_{\mathrm{DM}}$ aligns the unguided intermediate joint distributions of the PD and \dm\ losses; even then, as in standard DMD, classifier-free guidance (CFG) introduces an additional mismatch, since the guided scores correspond to tilted marginals that generally cannot be achieved by re-noising student generations (\cref{sec:app:guidance}).
Empirically, however, the pretrained bidirectional teacher (with suitable CFG) achieves better results in \cref{tab:ablation}, likely because the fine-tuned causal teacher has a higher score-approximation error.

\begin{algorithm*}[t]
  \caption{\textbf{Streaming training of \method.}}
  \label{alg:streaming}
  \algrenewcommand\algorithmicrequire{\textbf{Input:}}
  \algrenewcommand{\algorithmiccomment}[1]{\hfill{\color{black!45}\(\triangleright\) #1}}
  \algtext*{EndFor}
  \algtext*{EndIf}
  \footnotesize
  \begin{algorithmic}[1]
    \Require inputs of \cref{alg:cpdd}; horizon $H$, window $W$ ($C$ chunks), and overlap $o$ in latent frames; real-video-history probability $p_{\mathrm{real}}$; rank $r \in \{0, \dots, R - 1\}$
    \State $S \gets 1 + (H - W) / (W - o)$ \Comment{windows per stream, one per iteration}
    \For{iteration $j = 1, 2, \dots$}
      \State $m \gets (r + j - 1) \bmod S$; \quad $a \gets m(W - o)$ \Comment{rank $r$ trains window $m$ of its stream: frames $[a, a + W)$}
      \State $n \gets N - \bigl((r + j - 1) \bmod (N / L)\bigr)\,L$; \quad $s \gets t_{n-L}$ \Comment{staggered block if $\gcd(S, N / L) = 1$, replaces line~\ref{alg:cpdd:block} of \cref{alg:cpdd}}
      \If{$m = 0$ or $j = 1$} \Comment{new stream}
        \State Draw a real video $\Xgt_0$ of $H$ frames with its conditions and $g \sim \operatorname{Bernoulli}(p_{\mathrm{real}})$
        \State $\cH \gets$ frames $[0, a)$ generated by $\uth$ without gradients \Comment{warm-up of rank $r$; empty for $m = 0$}
      \EndIf
      \If{$g = 1$}
        \State $\cH \gets \Xgt_0[0, a)$ \Comment{real-video history, with a fresh KV cache}
      \EndIf
      \State Run lines~\ref{alg:cpdd:rollout}--\ref{alg:cpdd:last} of \cref{alg:cpdd} with $\cH_i \gets \bigl(\cH, \sg(\X^1_0, \dots, \X^{i-1}_0)\bigr)$ in line~\ref{alg:cpdd:hist}, real clip $\Xgt_0[a, a + W)$ in line~\ref{alg:cpdd:real},\newline\hspace*{\algorithmicindent}and, if $o > 0$ and $m \geq 1$, the VAE round trip of \cref{eq:roundtrip} in lines~\ref{alg:cpdd:renoise} and~\ref{alg:cpdd:real}
      \State $\cH \gets \bigl(\cH, \sg(\X_0)[0, W - o)\bigr)$ \Comment{commit $\X_0 \coloneqq (\X^i_0)_{i=1}^{C}$ without its overlap, keeping its KV cache}
    \EndFor
  \end{algorithmic}
\end{algorithm*}

\subsection{Streaming training}
\label{sec:app:streaming}
\begin{figure*}[t]
  \centering
  \includegraphics[width=\textwidth]{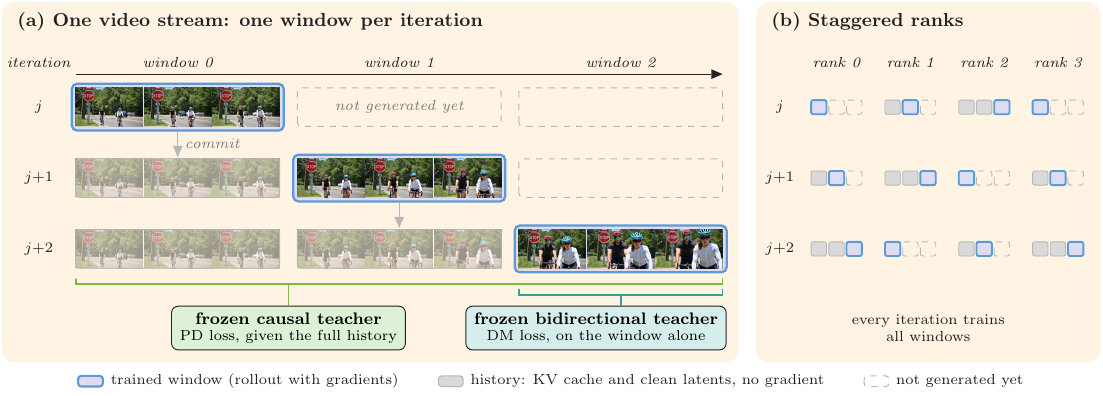}
  \caption{\textbf{Streaming training.} (a) One video stream over consecutive
  iterations (rows) and the windows of its horizon (columns, $S = 3$). Every
  iteration rolls out one window (blue; with gradients in student updates) on
  top of the stream's history (dimmed), which is its detached KV cache and its
  committed clean latents, and then commits the window to the history; after the
  last window, the stream restarts with a new video. The causal teacher provides
  the PD targets given the full history, whereas the bidirectional teacher,
  the fake network, and the discriminator of the \dm\ loss see the window
  alone. (b) The data-parallel ranks are staggered over the windows, so that every iteration trains all windows.
  For simplicity, the overlap of consecutive windows and the VAE round trip are not
  shown.}
  \label{fig:streaming}
\end{figure*}

Rolling out and scoring a long video in every iteration is too expensive, since compute and memory grow with the horizon.
Building on the streaming long tuning of \longLive~\cite{yang2025longlive}, we instead cover a horizon of $H$ latent frames with one window of $W < H$ latent frames per iteration and carry the generated state across iterations (\cref{fig:streaming,alg:streaming}): every video stream keeps its detached KV cache and its committed clean chunks, each iteration generates the next window on top of them with the rollout of \cref{sec:method:distill}, and the PD and \dm\ losses apply to that window alone.
The KV cache of earlier windows is not recomputed, so the history is read with the weights it was written with.
Windows of 5\,s also allow supervision from a 5\,s bidirectional teacher.
The 15\,s horizon is covered by three windows, with $W = 21$ and $H = 57$ latent frames for \wan\ and $W = 35$ and $H = 105$ for \hthree, and the 45\,s horizon of the \wanSmall\ student by ten windows.
Unlike \longLive, which applies DMD to disjoint clips behind a sink and a short attention window, \textbf{i)} the student and the causal teacher condition on the complete history (optionally compressed for the student, \cref{sec:method:memory,sec:app:kv}); \textbf{ii)} for the Wan VAE, consecutive windows overlap by one chunk, and a VAE round trip turns the overlap into a valid clip start (see below for details);
and \textbf{iii)} the data-parallel ranks are staggered over the windows, so that every iteration trains all windows of the horizon (\cref{sec:app:related} describes prior long-video training).

\paragraph{VAE round trip}
The Wan VAE encodes the first latent frame of a clip from a single pixel frame and every later one from four, so a window that starts mid-stream is not a valid clip for the bidirectional teacher, the fake network, and the discriminator, which see only the window.
For the streaming \wan\ students, consecutive windows therefore overlap by one chunk ($o = f$ latent frames, with the chunk size $f$): a window commits only its first $W - o$ latent frames to the history $\cH$, and the next window ($m \geq 1$ in \cref{alg:streaming}) regenerates the overlap chunk from noise.

We then decode the detached clean first chunk $\sg(\X^1_0)$ of the window after $\cH$, re-encode its last $4(o - 1) + 1$ pixel frames as a clip start, and noise the result to the critic time $t$,
\begin{equation}
  \Xtil^1_t = \alpha_t\,\operatorname{Enc}\bigl(\operatorname{Dec}(\sg(\X^1_0) \mid \cH)\bigr) + \sigma_t\,\xinoise^1,
  \label{eq:roundtrip}
\end{equation}
which replaces the first chunk of the re-noised window of \cref{eq:renoise}.
Since $\Xtil^1_t$ does not stem from the block endpoint $\X^1_s$, $\cL_{\mathrm{VSD}}$ and $\cL_{\mathrm{fake}}$ are evaluated only on the chunks $2, \dots, C$; the adversarial losses score the whole window, and the real clips of the discriminator can undergo the same round trip.
The \hthree\ VAE encodes every chunk of frames on its own, so the \hthree\ student needs neither the overlap nor the round trip and trains on disjoint windows ($o = 0$).

\paragraph{Rank schedule}
Each stream spans $S = 1 + (H - W) / (W - o)$ windows over the horizon $H$.
We stagger the $R \geq S$ ranks (\cref{fig:streaming}b and \cref{alg:streaming}): at iteration $j$, rank $r \in \{0, \dots, R - 1\}$ trains window $m = (r + j - 1) \bmod S$ of its own stream.
The selected denoising block $n$ is drawn independently of the window or, if $S$ and the number of blocks $N / L$ are coprime, cycled across ranks by the same offset (\cref{alg:streaming}); in both cases, every window is trained with every block.
When $R$ is not divisible by $S$, the $S$ windows do not get the same number of ranks; scaling the loss on each rank assigned to window $m$ by $R / (S\,n_m)$, where $n_m$ is the number of ranks currently on window $m$, ensures that all windows contribute equally to the gradient average across ranks.

\paragraph{Real-video history}
With probability $p_{\mathrm{real}}$, drawn once per video, the history before each window is the real video instead of the student's earlier windows (called ground-truth history in the main text): the KV cache is rebuilt from the real frames $[0, a)$ with $a = m(W - o)$, which the causal teacher reads as well, while every chunk inside the window still continues the student's own previous chunks.
We use $p_{\mathrm{real}} = 0.5$ for the camera-controlled student without KV memory and the \hthree\ student, and $0$ otherwise.

\section{KV compression and retrieval}
\label{sec:app:kv}
\label{sec:app:kvmech}
This section complements \cref{sec:method:memory} with the details of the compressors (\cref{sec:app:kv:compression}), of the selector and its supervision target (\cref{sec:app:kv:retrieval}), and of their training (\cref{sec:app:kv:training}).
\Cref{alg:kvmem} summarizes the KV cache updates and retrieval operations at each self-attention layer during generation; every layer has its own cache, compressors, and retrieval projections and retrieves its own history chunks.
The cache keeps the KV tokens of the first latent frame as an attention sink~\cite{xiao2024streamingllm,yang2025longlive} and those of the two most recent latent frames as a sliding window.
As new chunks are generated, frames evicted from the sliding window are grouped into historical chunks and compressed.
The token grids, retrieval scores, and the selection of three chunks in \cref{fig:kvmem} are illustrative; our models retrieve the top-$k$ historical chunks with $k=10$.

\begin{algorithm*}[t]
  \caption{\textbf{KV compression and retrieval} in one self-attention layer during generation.}
  \label{alg:kvmem}
  \algrenewcommand\algorithmicrequire{\textbf{Input:}}
  \algrenewcommand{\algorithmiccomment}[1]{\hfill{\color{black!45}\(\triangleright\) #1}}
  \algtext*{EndFor}
  \algtext*{EndIf}
  \footnotesize
  \begin{algorithmic}[1]
    \Require fine and coarse compressor; selector; number $k$ of retrieved history chunks
    \State $\mathcal{S}, \mathcal{W}, \cJ \gets \emptyset$ \Comment{KV tokens of the sink frame and of the sliding window; history chunks}
    \For{chunk $i = 1, 2, \dots$}
      \For{every network evaluation of chunk $i$} \Comment{block steps of \cref{eq:pdd_prelim}, then the cache write on $\X^i_0$ at $t_0 = 0$}
        \State $\mathbf{q} \gets$ attention of the selector token to the tokens of chunk $i$ \Comment{retrieval query, \cref{eq:retrieval_query}}
        \State $\pi^{\theta,\eta} \gets \operatorname{softmax}\bigl((\hat{\mathbf{q}}^\top \hat{\mathbf{k}}^{\mathrm{coarse}}_j / \sqrt{D})_{j \in \cJ}\bigr)$ \Comment{scores of the history chunks, \cref{eq:retrieval_distribution,eq:retrieval_projection}}
        \State $\mathcal{R} \gets$ the $k$ history chunks $j \in \cJ$ with the largest scores \Comment{all of them if $|\cJ| \leq k$}
        \State Attend from chunk $i$ to $\mathcal{S}$, the fine tokens of the history chunks in $\mathcal{R}$, $\mathcal{W}$, and chunk $i$ \Comment{causal attention}
      \EndFor
      \State Add the KV tokens of the cache write to $\mathcal{W}$, those of the first latent frame of the video to $\mathcal{S}$ instead
      \If{$\mathcal{W}$ holds more than two latent frames}
        \State Move all but the two most recent latent frames from $\mathcal{W}$ to a new history chunk $j$ \Comment{eviction}
        \State $[\mathbf{k}^{\mathrm{fine}}_P, \mathbf{v}^{\mathrm{fine}}_P] \gets \sum_{p \in P} a_p\,[\tilde{\mathbf{k}}_p, \mathbf{v}_p]$ for every patch $P$ of history chunk $j$ \Comment{fine compressor, \cref{eq:fine_pool}}
        \State $\mathbf{k}^{\mathrm{coarse}}_j \gets$ coarse compressor on the detached fine tokens of history chunk $j$ \Comment{key for retrieval only}
        \State $\cJ \gets \cJ \cup \{j\}$
      \EndIf
    \EndFor
  \end{algorithmic}
\end{algorithm*}

\subsection{Compression}
\label{sec:app:kv:compression}
The fine compressor partitions the tokens of a history chunk into non-overlapping patches $P$ of $3 \times 2 \times 2$ tokens (frames $\times$ height $\times$ width) and pools each patch into one token, which reduces the number of history tokens by a factor of 12.
Let $\mathbf{k}_p$ and $\mathbf{v}_p$ denote the key, without rotary encoding, and the value of a token $p$, with the attention heads concatenated.
The rows of $\mathbf{K}_P$ in \cref{sec:method:memory} are the gated keys
\begin{equation*}
  \tilde{\mathbf{k}}_p \coloneqq \bigl[\mathbf{k}^{(1)}_p,\, \sigma(\mathbf{g}) \odot \mathbf{k}^{(2)}_p\bigr],
\end{equation*}
where $\mathbf{k}^{(1)}_p$ and $\mathbf{k}^{(2)}_p$ collect the first and the second half of the channels of every head, $\sigma$ is the sigmoid function, and the learned vector $\mathbf{g}$ is shared by all heads and tokens.
The fine compressor computes a merge query $\mathbf{m}_P$ from the mean gated key, pooling weights $a_p$, and the pooled token of the patch as
\begin{align}
  \mathbf{m}_P &\coloneqq \operatorname{MLP}\Bigl(\frac{1}{|P|}\sum_{p \in P} \tilde{\mathbf{k}}_p\Bigr), \notag\\
  a_p &\coloneqq \frac{\exp(\mathbf{m}_P^\top \tilde{\mathbf{k}}_p)}{\sum_{p' \in P} \exp(\mathbf{m}_P^\top \tilde{\mathbf{k}}_{p'})}, \notag\\
  \bigl[\mathbf{k}^{\mathrm{fine}}_P, \mathbf{v}^{\mathrm{fine}}_P\bigr] &= \sum_{p \in P} a_p\,\bigl[\tilde{\mathbf{k}}_p, \mathbf{v}_p\bigr],
  \label{eq:fine_pool}
\end{align}
so that the weights $a_p$ are shared by all heads and by keys and values.
The MLP has one hidden layer with a GELU activation.
Its output layer is initialized to zero and $\mathbf{g}$ to 6, so that training starts from average pooling with almost ungated keys.
The pooled token takes the mean rotary position of the tokens in $P$.

The coarse compressor pools the fine tokens of a history chunk in the same way, with patches of $1 \times 26 \times 26$ fine tokens.
At our resolution of $832 \times 480$, a history chunk has $15 \times 26$ fine tokens, so the coarse compressor outputs a single key $\mathbf{k}^{\mathrm{coarse}}_j$ per history chunk $j$. The corresponding pooled value is discarded, as the coarse representation is used only for retrieval.

\subsection{Retrieval}
\label{sec:app:kv:retrieval}
\paragraph{Query and scores}
The selector token is a single learnable token that is appended to the tokens of the current chunk and processed by all transformer blocks.
In each self-attention layer, it attends only to the tokens of the current chunk, which yields the retrieval query
\begin{equation}
  \mathbf{q} \coloneqq \operatorname{Attn}\Bigl(\tfrac{1}{\sqrt{d_{\mathrm{head}}}}\,\mathbf{W}_Q \mathbf{z}_{\mathrm{sel}},\, \mathbf{W}_K \mathbf{Z},\, \mathbf{W}_V \mathbf{Z}\Bigr),
  \label{eq:retrieval_query}
\end{equation}
where $\mathbf{z}_{\mathrm{sel}}$ and $\mathbf{Z}$ are the inputs of the layer for the selector token and for the tokens of the current chunk, and $\mathbf{W}_Q$, $\mathbf{W}_K$, and $\mathbf{W}_V$ are the query, key, and value projections of the layer.
The attention is evaluated for every head of dimension $d_{\mathrm{head}}$, with the rotary encoding of the layer and the selector token at the centroid position $\bar{\mathbf{r}}$ of the chunk, and $\mathbf{q}$ concatenates the heads.
Let $\cJ$ index the current chunk's history chunks and $\bar{\mathbf{r}}_j$ denote the centroid position of chunk $j$.
The query and coarse keys in \cref{eq:retrieval_distribution} are
\begin{equation}
  \begin{aligned}
    \hat{\mathbf{q}} &\coloneqq \operatorname{RoPE}_{\bar{\mathbf{r}}}(\mathbf{W}_q \mathbf{q} + \mathbf{b}_q),\\
    \hat{\mathbf{k}}^{\mathrm{coarse}}_j &\coloneqq \operatorname{RoPE}_{\bar{\mathbf{r}}_j}(\mathbf{W}_k \mathbf{k}^{\mathrm{coarse}}_j + \mathbf{b}_k), \quad j \in \cJ,
  \end{aligned}
  \label{eq:retrieval_projection}
\end{equation}
where the learned affine maps output 12 attention heads of dimension 128 ($D = 1536$) and $\operatorname{RoPE}_{\mathbf{r}}$ applies the rotary encoding of position $\mathbf{r}$ to every head.
The layer attends to the fine-level KV tokens of the top-$k$ historical chunks with the highest retrieval scores $\pi^{\theta,\eta}$ defined in \cref{eq:retrieval_distribution} (\cref{alg:kvmem}).
At inference, the block steps of a chunk can reuse the selection of its first block step (within-chunk selection reuse, \cref{sec:app:results:speed}).

\paragraph{Target and loss}
The memory SFT stage trains with clean copies of the chunks, as in teacher forcing (\cref{sec:app:rf}): the clean copy of every chunk attends to the uncompressed keys of all earlier chunks and of itself, and the attention scores $A^h_{q,k}$ in \cref{sec:method:memory} are those of the clean copy of the current chunk.
Since the sink frame, the sliding window, and the current chunk also receive attention, the importance scores $\alpha_j$ are normalized over the history chunks only, and the target of \cref{sec:method:memory} reads
\begin{align}
  \gamma_j &\coloneqq \frac{\exp(g_j / \tau)}{\sum_{j' \in \cJ} \exp(g_{j'} / \tau)}, \notag\\
  \pi^\star_j &= (1 - c)\,\frac{\alpha_j}{\sum_{j' \in \cJ} \alpha_{j'}} + c\,\gamma_j, \qquad j \in \cJ.
  \label{eq:selector_target}
\end{align}
Here, $g_j$ is the largest pose-based score of Memorizon~\cite{liao2026memorizon} between a frame of the current chunk and a frame of history chunk $j$: the fraction of points sampled in the view frustum of the current frame that fall inside the frustum of the history frame, minus a penalty on the distance and the relative rotation of the two cameras.
We use the temperature $\tau = 1$ and the weight $c = 0.5$ in \cref{eq:selector_target}, and $c = 0$ if all history chunks have the same score $g_j$ or if the videos have no camera poses.
The selector loss in \cref{eq:selector_loss} averages over the chunks of a video that have history chunks and is summed over the self-attention layers.

\subsection{Training}
\label{sec:app:kv:training}
\paragraph{Memory SFT}
The memory SFT stage continues the causal SFT of the teacher, with teacher forcing and optionally resampling forcing (\cref{sec:app:rf}); the compressors, the selector token, and the retrieval projections are new parameters.
Following prior work~\cite{chen2026reworld,hong2025relic,wu2026infiniteworld,robbyant2026lingbotworld,sun2026worldplay}, the training data include videos with camera revisits (\cref{sec:app:datasets}), so that the memory is trained on recurring scene content.
The stage minimizes
\begin{equation*}
  \mathcal{L}_{\mathrm{denoise}} + \lambda_{\mathrm{select}}\,\mathcal{L}_{\mathrm{select}}
\end{equation*}
with the denoising loss $\mathcal{L}_{\mathrm{denoise}}$ of the causal SFT, the selector loss of \cref{eq:selector_loss}, the weight $\lambda_{\mathrm{select}} = 5 \cdot 10^{-3}$, and the gradient paths of \cref{sec:method:memory}.
The learning rates are $5 \cdot 10^{-6}$ for the backbone, $10^{-4}$ for the fine compressor, and $2 \cdot 10^{-5}$ for the parameters $\eta$ of the coarse compressor, the selector token, and the retrieval projections.

\paragraph{Distillation}
The student is distilled as described in \cref{sec:method:memory}, with frozen memory modules and without the selector loss.
In \cref{tab:ablation_memory}, we additionally evaluate students that are updated with a replay in the style of Self Gradient Forcing (SGF)~\cite{zhuang2026sgf}: the student update recomputes the keys and values of its detached clean chunks in one forward pass together with the window, instead of reading them from the cache, so that the losses of a chunk can also be backpropagated into the keys and values of its history.
With KV memory, the recomputed keys and values are compressed as in \cref{alg:kvmem}.
The variant with trainable memory modules backpropagates through the compressed history, which trains the compressors, and trains the selector with \cref{eq:selector_loss} on the attention scores of the replay; the variant with frozen memory modules detaches the history, so that the replay only recomputes it with the current weights.
As shown in \cref{tab:ablation_memory}, freezing the memory modules without SGF-style replay achieves the best overall trade-off between performance and training cost among the evaluated KV memory variants. We therefore adopt this configuration for Causal PDD with Memory.

\section{Training setup}
\label{sec:app:impl}
\begin{figure*}[t]
  \centering
  \includegraphics[width=\textwidth]{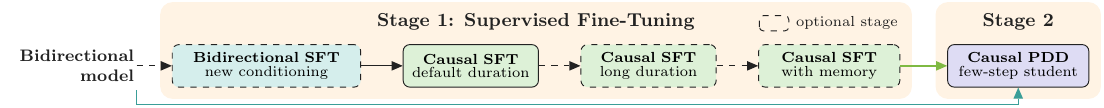}
  \caption{\textbf{Training pipeline.} Stage~1 optionally adds task-specific conditioning (camera control in our case, \cref{sec:app:camera}) through bidirectional SFT, then applies causal SFT (\cref{sec:app:rf}) at the default duration, with further SFT at longer durations and with memory (\cref{sec:app:kv:training}) when applicable.
    Stage~2 applies \method\ (\cref{sec:method}), with streaming at longer durations (\cref{sec:app:streaming}): the causal teacher initializes the student and provides the chunk-wise PD targets (green; with memory, the PD targets come from the stage before the memory SFT, \cref{sec:method:memory}), while the frozen bidirectional model or a larger T2V model serves as the \dm\ teacher (teal).
    When a pretrained causal teacher is available, training can start directly at Stage~2 and can also use it as the \dm\ teacher.
    \Cref{sec:app:hparams} summarizes the training hyperparameters.
  }
  \label{fig:pipeline}
\end{figure*}

\Cref{fig:pipeline} summarizes our pipeline; we detail the models (\cref{sec:app:models}), datasets (\cref{sec:app:datasets}), causal teachers (\cref{sec:app:rf}), and hyperparameters (\cref{sec:app:hparams}).

\subsection{Models}
\label{sec:app:models}
We distill causal versions of \wanSmall\ and \wanLarge~\cite{wan2025} for T2V, \wanIV\ for camera-controlled I2V, \wanVace~\cite{jiang2025vace} for V2V, and \hthree~\cite{minimax2026h3} (33B) for T2VA generation.
The causal \hthree\ teacher and student are trained on video and audio (\cref{sec:app:datasets}).
The bidirectional teacher of the \dm\ loss is the base model of the student (\cref{sec:method:distill}) or a larger T2V model; a T2V teacher scores the re-noised windows of the camera-controlled student given the text alone.
The V2V models are conditioned on a depth video of the source clip, given as per-clip normalized disparity from the metric depth of \cref{sec:app:datasets}.

\paragraph{Camera conditioning}
\label{sec:app:camera}
The camera-controlled models receive the first frame through the image conditioning of \wanIV\ and the camera trajectory as per-pixel Pl\"ucker rays
\begin{equation*}
  (\mathbf{o} \times \mathbf{d},\, \mathbf{d}) \in \mathbb{R}^6,
\end{equation*}
where $\mathbf{o}$ is the camera center and $\mathbf{d}$ the unit direction of the ray through the pixel, both in the coordinates of the first camera.
In every transformer block, a linear layer projects the rays of the $16 \times 16$ pixel patch of each latent token to the token dimension, and the result is added to the input of the self-attention layer.
These projections are new parameters, so the camera-controlled models start with the bidirectional SFT stage of \cref{fig:pipeline}, which learns the projections and adapts the backbone to them.

\subsection{Datasets}
\label{sec:app:datasets}
The T2V and T2VA models are trained on generated videos, with curated web data in the 45\,s stage of the \wanSmall\ teacher, and the camera-controlled and V2V models on a mixture of generated videos, curated web data, and \isekai.

\paragraph{Generated videos}
We generate synthetic training videos and audio-video clips using our pretrained teachers on curated text prompts.

\paragraph{Curated web data}
For the camera-controlled and V2V models, we add curated single-shot web videos, with camera trajectories estimated by ViPE~\cite{huang2025vipe} where needed.
Clips whose camera trajectories show excessive pose jitter are removed.
For camera training, the captions of the training videos are rewritten without camera motion, so that the camera follows the trajectory rather than the text.
The 45\,s stage of the \wanSmall\ teacher (\cref{sec:app:rf}) is trained on single-shot clips of this curated web data that are at least 45\,s long.

\paragraph{\isekai\ and \isekaiReal}
Using \isekai~\cite{karp2026isekai3dsdgplatformdiverse}, we render 60\,s explorations of 3D environments with the camera poses and intrinsics of the simulator.
For \isekaiReal, we edit the initial images of the 45 evaluation cases toward a photographic look while preserving the viewpoint and the scene geometry; the camera trajectories, captions, and evaluated frame pairs are unchanged (\cref{sec:app:isekai}).

\paragraph{Camera and depth annotations}
For videos without camera annotations, we use ViPE to estimate per-frame camera-to-world poses and intrinsics (up to approximate metric scale).
For V2V training, we reuse the same video pool and estimate depth with ViPE using Depth Anything~3~\cite{lin2025depthanything3} as its depth backend.
We discard clips with failed reconstructions, unusable depth, or excessive pose jitter; the remaining ones supply the V2V teacher and student with training videos, depth conditions, and real discriminator samples.

\paragraph{Preprocessing}
For the \wan\ models, all videos are resampled to 16\,fps by frame selection, resized, and center-cropped to $832 \times 480$; the camera poses use the same frame indices, and the intrinsics follow the resize and the crop.
Clips that are shorter than the training window or have an aspect ratio below 1.3 are dropped.
In training on 15\,s videos, half of the \isekai\ windows contain a revisit, in which the camera turns or moves away and returns to within 1\,m and $20^\circ$ of an earlier pose.
Clips that are held out for evaluation are excluded from training.

\subsection{Causal teachers}
\label{sec:app:rf}
The causal SFT stages of \cref{fig:pipeline} use diffusion forcing~\cite{chen2024diffusionforcing}, teacher forcing, or resampling forcing~\cite{guo2025resamplingforcing}.
For capabilities that require long-range memory, such as camera revisits, and for long T2V generation, both the causal teacher and the student are trained on longer videos (15\,s, or 45\,s for the \wanSmall\ student of \cref{tab:app:long60_reeval}).

\paragraph{Guidance fitting}
Since the released \hthree\ model is guidance-distilled, the SFT loss of its causal teacher is applied to the fitted velocity
\begin{equation*}
  \frac{1}{\omega}\Bigl(\vel_t(\Xgt_t \mid c) + (\omega - 1)\,\sg\bigl(\vel_t(\Xgt_t \mid \varnothing)\bigr)\Bigr)
\end{equation*}
with guidance scale $\omega = 3$ and the notation of \cref{sec:app:guidance}, so the conditional prediction is already guided and PD targets need no classifier-free guidance.

\paragraph{Resampling forcing}
Teacher forcing conditions every chunk on its clean ground-truth history, whereas at inference the model reads its own output, so that its errors compound along the video.
Resampling forcing~\cite{guo2025resamplingforcing} closes this gap on the input side: every training step first re-samples the history with the current weights, without gradients, and then applies the flow-matching loss with ground-truth targets, conditioned on the re-sampled history.
As in~\cite{guo2025resamplingforcing}, we draw one noise level $t_{\mathrm{r}}$ per clip from a logit-normal distribution that is shifted toward low noise ($\gamma_{\mathrm{shift}} = 0.6$), noise every ground-truth chunk $\Xgt^i_0$ to $\Xgt^i_{t_{\mathrm{r}}}$ with independent noise, and re-sample it with one Euler step to $t = 0$.
Whereas~\cite{guo2025resamplingforcing} re-samples the chunks one after another, each given the re-sampled earlier chunks, we approximate this recursion by $J$ Jacobi sweeps of the teacher-forcing forward pass, which update all chunks $i$ in parallel:
\begin{align*}
  \mathbf{y}^i_0 &= \Xgt^i_0,\\
  \mathbf{y}^i_j &= \Xgt^i_{t_{\mathrm{r}}} - t_{\mathrm{r}}\,\vel_{t_{\mathrm{r}}}\bigl(\Xgt^i_{t_{\mathrm{r}}} \mid \mathbf{y}^1_{j-1}, \dots, \mathbf{y}^{i-1}_{j-1}\bigr)
\end{align*}
for $j = 1, \dots, J$, where $\vel_t(\cdot \mid \cdot)$ is the causal model under training.
The training step then reads $\mathbf{y}^1_J, \dots, \mathbf{y}^{i-1}_J$ in place of the ground truth as the clean history of chunk $i$; a stage can also apply this to each clip only with a given probability and keep the ground-truth history otherwise.
After $J$ sweeps, the first $J$ chunks equal their sequential re-sampling, and the history of every later chunk has accumulated errors over at most $J - 1$ re-samplings rather than over all earlier chunks; each sweep costs one forward pass without gradients.
With as many sweeps as chunks, this is the sequential variant.
We use $J = 3$ sweeps, and $J = 7$ for the \wanSmall\ teachers, which is one per chunk at 5\,s.
In the memory SFT stage, the sweeps read the history through the compressed memory and its chunk selection, as at inference.

\subsection{Hyperparameters}
\label{sec:app:hparams}
\paragraph{Time grid and targets}
All students use $N = 256$ time steps
in blocks of $L = 64$; the time shift is 3 for the \wan\ T2V students of \cref{tab:vbench,tab:app:long60_reeval} and 5 for all other students.
The causal teacher provides Euler PD targets at one time step $k$ per block for \wanSmall\ and at two for all other models.
It is guided with scale 2 for the \wan\ T2V students, 5 for the camera-controlled student, and 3 for \wanVace, and the \hthree\ teacher is guidance-fitted (\cref{sec:app:rf}); the bidirectional teacher uses scale 5 for the \wan\ students.
For the \wan\ T2V students, the unconditional branch of the causal teacher skips one transformer block, as does that of the bidirectional teacher for the students of \cref{tab:vbench,tab:app:long60_reeval}.
The discriminator has one multi-scale convolutional head on each of three intermediate blocks of the bidirectional teacher.

\paragraph{Optimization}
We use $\lambda_{\mathrm{GAN}} = 0.03$ and $K = 4$ critic updates per student update.
All networks are trained with AdamW, gradient clipping at 1, and a learning rate of $2 \cdot 10^{-6}$, with $\beta = (0.9, 0.99)$ for the student and the fake network.
The \wan\ T2V students of \cref{tab:vbench,tab:app:long60_reeval} weight $\cL_{\mathrm{DM}}$ by 2 and use a learning rate of $10^{-5}$ for the discriminator.
Every fifth iteration of \cref{alg:cpdd} updates the student.
We train the 5\,s students (\cref{tab:vbench}) for up to 250 iterations with up to 64 videos per iteration, and the 15\,s and 45\,s streaming students for up to 3,000 iterations with up to 32 videos per iteration.
For the 15\,s and 45\,s students, we also maintain an EMA of the student weights.
Component-specific settings appear where introduced: critic times in \cref{sec:app:guidance}, streaming windows and real-video history in \cref{sec:app:streaming}, memory SFT in \cref{sec:app:kv:training}, and guidance fitting and resampling forcing in \cref{sec:app:rf}.

\section{Evaluation setup}
\label{sec:app:eval}

\subsection{Benchmarks}
\label{sec:app:benchmarks}

\paragraph{Public benchmarks}
We use the official evaluation code of \wbench~\cite{ying2026wbench} and \worldMemBench~\cite{zhou2026worldmembenchcomprehensivebenchmarkmemory}.
\worldMemBench\ reports 16 metrics separately, which we summarize per group: the mean of imaging and aesthetic quality (Vid.), the mean of the seven static-memory metrics (Static), its overall dynamic-memory score (Dyn.), and
\begin{equation*}
  \mathrm{Cam} \coloneqq 1 - \frac{\min(e_{\mathrm{trans}}, 1) + \min(e_{\mathrm{rot}}, 1)}{2},
\end{equation*}
where $e_{\mathrm{trans}}$ and $e_{\mathrm{rot}}$ are its translation and rotation errors, normalized by the commanded camera path and averaged over the cases; the cap keeps Cam in $[0, 1]$, and Avg.\ is the mean of the four scores.
In our own \wbench\ evaluations, each of the 158 navigation cases is one 15\,s rollout.

\paragraph{\vaceBenchXL}
\label{sec:app:vacexl}
The depth-conditioned task of \vaceBench~\cite{jiang2025vace} has only 20 clips, which we find to be too few to reliably tell the models apart.
We therefore introduce \vaceBenchXL, a 16x larger benchmark set of real clips to use for evaluation.
Each clip is a 5\,s window of a video from OpenVidHD-0.4M, the 1080p subset of OpenVid-1M~\cite{nan2025openvid}, processed to be in the input format of \wanVace\ (81 frames at 16\,fps, resized and center-cropped to $832 \times 480$); 122 clips are subject-centric and 197 have a moving camera.
The captions follow the prompt style of \vaceBench\ and are written by Qwen2.5-VL-7B~\cite{bai2025qwen25vl}.
To select the clips, we combine automatic filters, which use the captioning model for content, text, and layout labels, with visual checks: we keep single-shot real footage with visible motion, discard clips with overlaid text, borders, or talking heads, and remove near-duplicates. Additionally, we filter clips whose DINOv2 ViT-B~\cite{oquab2024dinov2} features are too close to ones in our training data (cosine similarity of at least 0.85).
Every clip comes with two depth videos, the MiDaS depth of the VACE annotator and the depth of our training data (\cref{sec:app:models}), and we run every model with both and report the better performing one in \cref{tab:app:v2v_full}.

\paragraph{\isekaiReal}
\label{sec:app:isekai}
\isekaiReal\ tests whether a model reproduces a view that it generated earlier once the camera returns to it.
It has 30 cases of 15\,s and 15 cases of 60\,s in five environments held out from our camera and V2V training data; \cref{tab:camera} reports the former and \cref{tab:v2v} both.
Each case specifies an anchor frame and a return frame, at which the camera is back near the anchor pose after the anchor view has left its field of view; the anchor lies in the first 5\,s (10\,s) and the return 9.5--14.75\,s (20--51.5\,s) later in the 15\,s (60\,s) cases.
Camera- and action-controlled models receive the edited initial image (\cref{sec:app:datasets}), the caption, and the camera trajectory, V2V models the depth video and the caption.
We compare the generated anchor and return frames by LPIPS~\cite{zhang2018lpips}, the cosine similarity of their DINOv2~\cite{oquab2024dinov2} features, and the revisit pose accuracy RPA@10 (\cref{tab:camera}), which is the pose AUC of LightGlue~\cite{lindenberger2023lightglue} at $10^\circ$.
The pose error of a case is the angle between the commanded relative rotation of the two frames and its estimate from LightGlue matches or, for commanded translations of at least 10\,cm, the larger of this angle and the angle between the translation directions; pairs without an estimate count as $180^\circ$.
Since these scores compare only two frames, we also check the frames in between: frames 2--3 apart differ by an LPIPS of 0.25--0.51 for all models with scores in \cref{tab:camera} (0.42 and 0.44 for our students with and without KV memory), so no video is static, and revisit pairs have a lower LPIPS than 20 control pairs per video with the same temporal distance by 0.16 and 0.11 for our students, 0.12 for \matrixGame, and at most 0.04 for the other baselines.
Camera and depth following are measured by the Cam score of \worldMemBench\ (\cref{tab:camera}) and the motion and depth errors (\cref{tab:v2v}), and \cref{fig:app:isekai_examples,fig:app:isekai_examples_early} show a frame between anchor and return.

\subsection{Baselines}
\label{sec:app:baselines}
\Cref{tab:app:baselines} lists the default inference settings of the released models.
The \scopeVace\ baselines add the pretrained VACE blocks to the causal \longLive\ and \krea\ models with the training-free streaming adaptation of Fosdick~\cite{fosdick2026streamingvace} in the Scope runtime~\cite{daydream2025scope}.
For \cref{tab:v2v,tab:app:v2v_full}, we generate with both at $832 \times 480$ and the four default steps of their respective pipelines, and with \cosmosSim\ at $832 \times 480$ and 16\,fps, also with four steps and without guidance, for clips of 81 frames.
For \isekaiReal, we run every baseline of \cref{tab:camera} except \xgenJing, whose causal checkpoint is not released, with the few-step sampler of its release at the listed resolution and generate one frame per frame of the 16\,fps camera trajectory.
For \solarRenderer, which renders at 24\,fps and a higher resolution (\cref{tab:app:baselines}), we keep the rendered frames closest to the frames of the 16\,fps depth input and resize them to $832 \times 480$, the size and frame rate at which the outputs of all V2V models are evaluated.

\newcommand{\bbTint}{35}
\definecolor{bbWanLarge}{HTML}{D9D9D9}
\definecolor{bbHthree}{HTML}{DCE9F7}
\definecolor{bbSana}{HTML}{FBE4CE}
\definecolor{bbLtx}{HTML}{DDF0DB}
\definecolor{bbWanTwoLarge}{HTML}{D3CBF2}
\definecolor{bbHunyuan}{HTML}{FADCDE}
\definecolor{bbWanTwoSmall}{HTML}{D5EFEF}
\definecolor{bbCosmos}{HTML}{FAF0C5}
\definecolor{bbWanSmall}{HTML}{F3D6EE}
\begin{table*}[t]
  \centering
  \fontsize{6.5}{7.8}\selectfont
  \setlength{\tabcolsep}{1.45pt}
  \renewcommand{\arraystretch}{1.15}
  \caption{\textbf{Settings of the compared models.} Default inference settings of the official releases, from the papers, code, and model cards, for the models of \cref{tab:camera,tab:v2v,tab:app:v2v_full}. Rows of one color build on the same pretrained model or on a variant of it. Backbone names this model, with its size where the name does not state it (for \ltx, the size of its video stream; for \wanTwo-I2V-A14B, how many of its two experts the model uses; totals include the VACE blocks; layers that the students add are not counted). Resolution is width $\times$ height; for the \scopeVace\ rows, resolution and frame rate are those of the base models. Latent compression is the VAE's temporal $\times$ spatial downsampling, with the transformer's patch size as a further factor in parentheses where it is not 1; Channels is the number of latent channels. Chunk size is in latent frames. $^\ddagger$: the causal checkpoint is not released; backbone and chunk size are from the paper, the other settings from the released bidirectional model.}
  \label{tab:app:baselines}
  \begin{tabular}{@{}llccccc@{}}
    \toprule
    Model & Backbone & Resolution & fps & Latent comp. & Channels & Chunk size \\
    \midrule
    \multicolumn{7}{@{}l}{\textbf{Camera- and action-controlled I2V (\cref{tab:camera})}} \\
    \rowcolor{bbHthree!\bbTint} \xgenJing{}$^{\ddagger}$~\cite{xgen2026jing} & \hthree~\cite{minimax2026h3} Ref2VA, 33B & $960 \times 544$ & 24 & $4 \times (16 \times 2)$ & 24 & 5 \\
    \rowcolor{bbHthree!\bbTint} \solarWMHthree~\cite{huang2026solarwm} & \hthree~\cite{minimax2026h3} FL2VA, 33B (video only) & $1344 \times 768$ & 24 & $4 \times (16 \times 2)$ & 24 & 5 \\
    \rowcolor{bbSana!\bbTint} \sanaWM~\cite{zhu2026sanawm} & \sanaVideo~\cite{chen2025sanavideo}, 2.6B (+13B refiner) & $1280 \times 704$ & 16 & $8 \times 32$ & 128 & 3 \\
    \rowcolor{bbLtx!\bbTint} \helixWorld~\cite{ke2026helixworld} & \ltx~\cite{hacohen2026ltx2}, 14.7B (video) & $768 \times 512$ & 24 & $8 \times 32$ & 128 & 4 \\
    \rowcolor{bbLtx!\bbTint} \joyAIEcho~\cite{duan2026joyai} & as above & $1280 \times 704$ & 24 & $8 \times 32$ & 128 & 3 \\
    \rowcolor{bbWanLarge!\bbTint} \lyra~\cite{shen2026lyra2} & \wanIV~\cite{wan2025} & $832 \times 480$ & 16 & $4 \times (8 \times 2)$ & 16 & 20 \\
    \rowcolor{bbWanTwoLarge!\bbTint} \lingBot~\cite{gao2026lingbotworldv2} & \wanTwo-I2V-A14B~\cite{wan2025} (1 expert) & $832 \times 464$ & 16 & $4 \times (8 \times 2)$ & 16 & 4 \\
    \rowcolor{bbWanTwoLarge!\bbTint} \worldPlayTwo~\cite{zhang2026worldplay2} & \wanTwo-I2V-A14B~\cite{wan2025} (2 experts) & $832 \times 448$ & 16 & $4 \times (8 \times 2)$ & 16 & 4 \\
    \rowcolor{bbWanLarge!\bbTint} \method~(camera) & \wanIV~\cite{wan2025} & $832 \times 480$ & 16 & $4 \times (8 \times 2)$ & 16 & 3 \\
    \rowcolor{bbHunyuan!\bbTint} \hyWorld~\cite{hyworld2025} & \hunyuanVideo~\cite{wu2025hunyuanvideo15} I2V, 8.3B & $848 \times 480$ & 24 & $4 \times 16$ & 32 & 4 \\
    \rowcolor{bbWanTwoSmall!\bbTint} \dreamX~\cite{dreamx2026world} & \wanTwoTIV-5B~\cite{wan2025} & $1280 \times 704$ & 16 & $4 \times (16 \times 2)$ & 48 & 3 \\
    \rowcolor{bbWanTwoSmall!\bbTint} \matrixGame~\cite{qian2026matrixgame35} & as above & $1280 \times 704$ & 16 & $4 \times (16 \times 2)$ & 48 & 3 \\
    \rowcolor{bbWanTwoSmall!\bbTint} \solarWMWanFive~\cite{huang2026solarwm} & as above & $864 \times 480$ & 16 & $4 \times (16 \times 2)$ & 48 & 3 \\
    \rowcolor{bbWanTwoSmall!\bbTint} \zing~\cite{chen2026zing} & as above & $832 \times 480$ & 24 & $4 \times (16 \times 2)$ & 48 & 4 \\
    \rowcolor{bbWanTwoSmall!\bbTint} \aBotWorld~\cite{jiang2026abotworld0} & as above & $1280 \times 704$ & 12 & $4 \times (16 \times 2)$ & 48 & 3 \\
    \midrule
    \multicolumn{7}{@{}l}{\textbf{V2V (\cref{tab:v2v,tab:app:v2v_full})}} \\
    \rowcolor{bbHthree!\bbTint} \solarRenderer~(block-causal)~\cite{fang2026solarrenderer} & \hthree~\cite{minimax2026h3} Ref2VA, 33B (video only) & $1344 \times 768$ & 24 & $4 \times (16 \times 2)$ & 24 & 5 \\
    \rowcolor{bbWanLarge!\bbTint} \method~(V2V) & \wanVace~\cite{jiang2025vace} (17.3B total) & $832 \times 480$ & 16 & $4 \times (8 \times 2)$ & 16 & 3 \\
    \rowcolor{bbWanLarge!\bbTint} \scopeVace\ (\krea)~\cite{fosdick2026streamingvace,krea2025realtime} & \wanLarge~\cite{wan2025} + VACE~\cite{jiang2025vace} (17.3B total) & $832 \times 480$ & 16 & $4 \times (8 \times 2)$ & 16 & 3 \\
    \rowcolor{bbCosmos!\bbTint} \cosmosSim~\cite{nvidia2026cosmos3simtransfer} & \cosmosNano~\cite{nvidia2026cosmos3} (MoT), 8.2B + 7.0B & $832 \times 480$ & 30 & $4 \times (16 \times 2)$ & 48 & 1 \\
    \rowcolor{bbWanSmall!\bbTint} \scopeVace\ (\longLive-1.3B)~\cite{fosdick2026streamingvace,yang2025longlive} & \wanSmall~\cite{wan2025} + VACE~\cite{jiang2025vace} (2.2B total) & $832 \times 480$ & 16 & $4 \times (8 \times 2)$ & 16 & 3 \\
    \bottomrule
  \end{tabular}
\end{table*}

\subsection{Long-video extrapolation}
\label{sec:app:extrapolation}
The \wan\ students of streaming training (\cref{sec:app:streaming}) generate videos beyond their horizon $H$ (\cref{sec:app:hparams}) without further training.
For the 60\,s evaluations of the \wanSmall\ student (\cref{tab:app:long60_reeval}) and of the \wanVace\ student (\isekaiReal, \cref{tab:v2v}), the KV cache holds at most a fixed number of latent frames, chosen at inference independently of the horizon: the first latent frames as an attention sink and the most recent ones as a sliding window~\cite{yang2025longlive,zhuang2026sgf}, with the position handling of Infinity-RoPE~\cite{yesiltepe2026infinityrope} and of \rollingForcing~\cite{liu2025rollingforcing}, respectively.
The camera-controlled students instead keep their full KV cache or their KV memory beyond the horizon.

\section{Additional results}
\label{sec:app:results}

\subsection{T2V generation}
\label{sec:app:results:t2v}
\paragraph{5\,s generation}
For \cref{tab:vbench}, we follow \selfForcing~\cite{huang2025selfforcing} and evaluate \vbench~\cite{huang2024vbench} on its augmented prompts, sampling every baseline with its official code, environment, and released checkpoint.

\paragraph{60\,s generation}
For \cref{tab:app:long60_reeval} (\cref{sec:app:extrapolation}), following \longLiveTwo~\cite{chen2026longlive2}, we sample each baseline with its official code and released checkpoint at its own resolution and frame rate on the first 128 prompts of Movie Gen Video Bench~\cite{polyak2024moviegen} in the refined form released with LongLive-RAG~\cite{hu2026longliverag}.

\begin{figure*}[p]
  \centering
  \includegraphics[width=\textwidth]{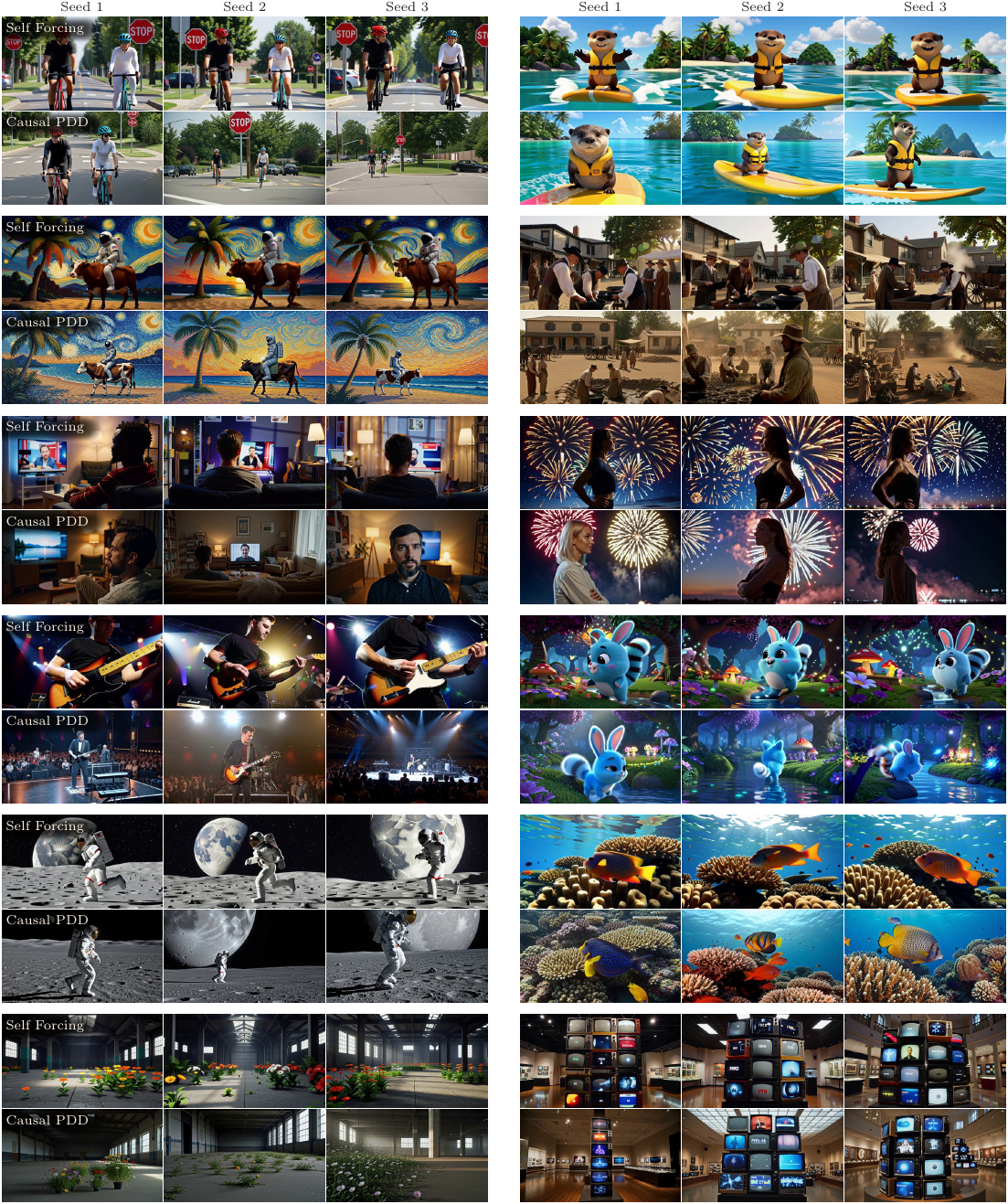}
  \caption{\textbf{Diversity across random seeds on \wanLarge.}
    Each block shows one prompt with three random seeds (columns) of \selfForcing~\cite{huang2025selfforcing} (top) and \method (bottom); all frames of a block are taken at the same timestamp in the video.
    \method varies the scene layout, the shot scale, and the appearance of the subjects, whereas \selfForcing largely repeats them.
    }
  \label{fig:diversity}
\end{figure*}

\paragraph{Diversity across seeds}
Following PDD~\cite{shaul2026pdd}, we measure model diversity by the L2 distance between the features of videos differing only in seed,
\begin{equation}
  \mathrm{Div} \coloneqq \frac{1}{|\mathcal{P}|} \sum_{p \in \mathcal{P}} \binom{M}{2}^{-1} \sum_{m < m'} \bigl\|\boldsymbol{\phi}_{p,m} - \boldsymbol{\phi}_{p,m'}\bigr\|_2,
  \label{eq:diversity}
\end{equation}
where $\boldsymbol{\phi}_{p,1}, \dots, \boldsymbol{\phi}_{p,M}$ are the V-JEPA~2~\cite{assran2025vjepa2} or VideoMAE~\cite{tong2022videomae} features of the videos generated with $M$ seeds for the prompt or, in V2V generation, the depth video $p \in \mathcal{P}$.
\Cref{tab:app:diversity} reports both features: \method\ achieves state-of-the-art diversity at both model sizes.
\Cref{fig:diversity} compares a \method\ student with a \selfForcing~\cite{huang2025selfforcing} student of \wanLarge\ across 12 prompts and three random seeds.
Consistent with the quantitative gains in \cref{tab:app:diversity}, \selfForcing\ suffers from strong mode collapse, repeating nearly identical framing, camera viewpoints, and subject poses across seeds (for instance, the side-by-side cyclists, the centered surfing otter, the torso-cropped guitarist, and the stacked television tower).
In contrast, \method\ preserves broad sample diversity by combining trajectory matching with distribution matching: across seeds it varies camera distance and viewpoint (close-ups versus wide scenes for the cyclists, guitarist, and museum gallery), subject pose and orientation (the surfing otter, television viewer, and forest creature), and lighting and subject appearance (the fireworks portrait, tropical fish, and warehouse flowers), while remaining faithful to the prompt.

\begin{table}[t]
  \centering
  \scriptsize
  \setlength{\tabcolsep}{3.5pt}
  \caption{\textbf{Diversity across seeds} (\cref{eq:diversity}, $M = 5$) of the models of \cref{tab:vbench} on their \vbench\ videos (top: 1.3B; bottom: 14B).}
  \label{tab:app:diversity}
  \begin{tabular}{@{}lcc@{}}
    \toprule
    Method & V-JEPA~2$\uparrow$ & VideoMAE$\uparrow$ \\
    \midrule
    \causVid~\cite{yin2025causvid} & 16.18 & 1.564 \\
    \selfForcing~\cite{huang2025selfforcing} & 20.30 & 1.953 \\
    Causal SMD~\cite{zhang2026smd} & 19.80 & 2.147 \\
    \anyFlow{}-FAR (4 steps)~\cite{gu2026anyflow} & \third{21.05} & 1.914 \\
    DistillAlign~\cite{li2026distillalign} & \second{23.49} & \third{2.345} \\
    \causalForcing~\cite{zhu2026causalforcing} & 20.82 & \second{2.362} \\
    \ours & \best{24.34} & \best{2.391} \\
    \midrule
    \krea{}~\cite{krea2025realtime} & 17.09 & \third{1.769} \\
    \causalWanFV{}~\cite{fastvideo2025causalwan} & \third{19.27} & 1.521 \\
    \causVidLarge{}~\cite{lightx2v2025causvid} & 13.97 & 1.347 \\
    \anyFlow{}-FAR (4 steps)~\cite{gu2026anyflow} & \second{19.75} & \second{1.855} \\
    \ours & \best{21.80} & \best{2.192} \\
    \bottomrule
  \end{tabular}
\end{table}

\begin{figure*}[p]
  \centering
  \includegraphics[width=\textwidth]{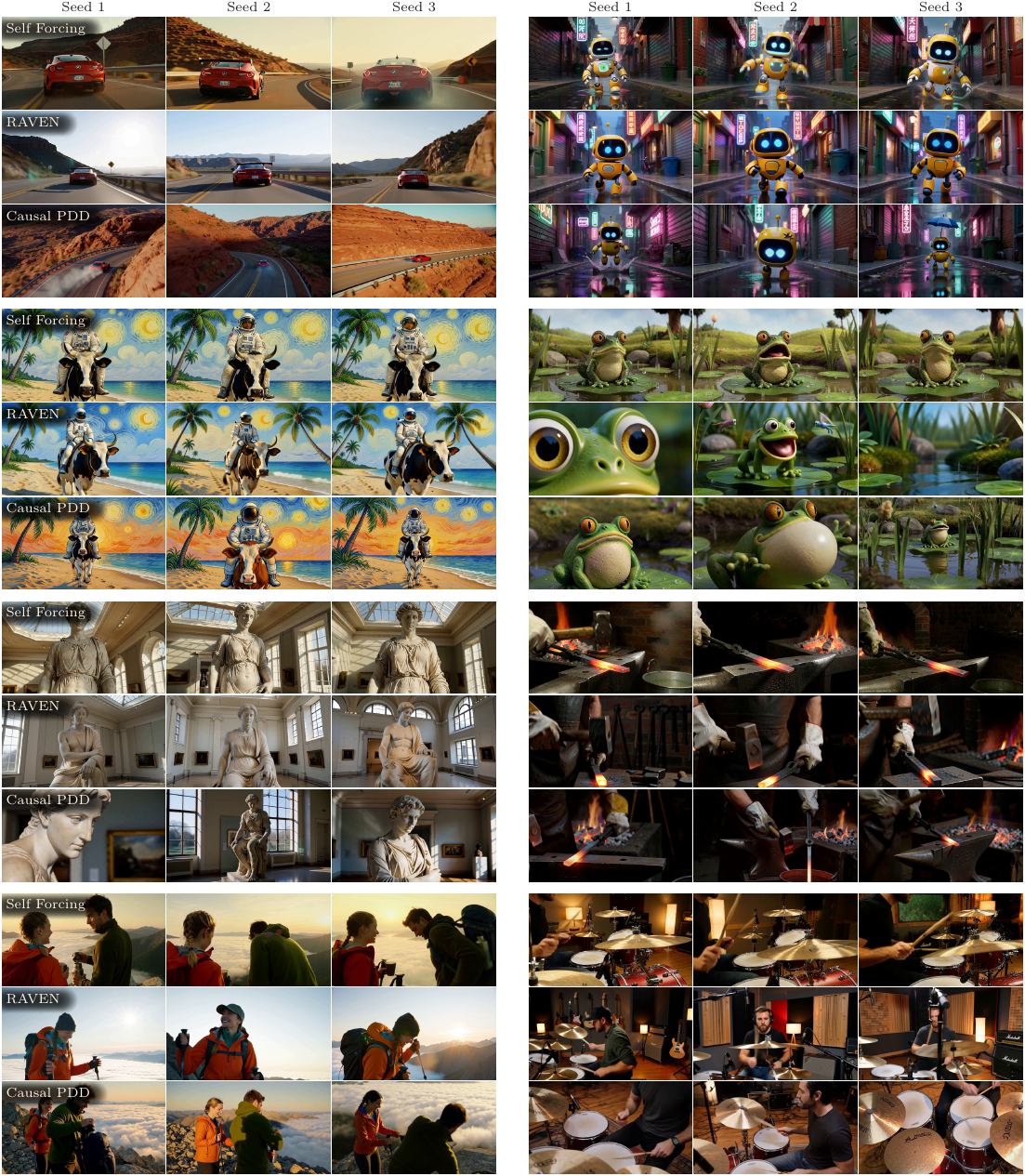}
  \caption{\textbf{Diversity across random seeds on \hthree.}
    Each block shows one prompt with three random seeds (columns) of \selfForcing~\cite{huang2025selfforcing} (top), \raven~\cite{lu2026raven} (middle), and \method (bottom) at the same timestamp in the video.
    \method produces more diverse viewpoints, shot scales, scene layouts, and subject appearances across seeds while preserving prompt alignment and visual quality.
    }
  \label{fig:diversity_h3}
\end{figure*}

\paragraph{\hthree}
\Cref{tab:app:h3_judge} compares the \method\ student of \hthree\ with a \selfForcing\ student of \hthree\ that we trained and with the released \raven\ checkpoint for \hthree~\cite{lu2026raven}.
All three sample with four steps on the 128 prompts of \cref{tab:app:long60_reeval}, rewritten in the caption style of \hthree, with five seeds; we sample the \raven\ checkpoint with its released code.
A Gemini~3.8~Flash judge sees the three videos of a prompt and seed together, without their source, and scores each from 1 to 5 on ten criteria, twice per prompt and seed.
\method\ has the highest overall judge score and the highest diversity with both features at both durations.
\Cref{fig:diversity_h3} shows qualitative comparisons across three seeds for eight audio-video prompts.
Here too, both \selfForcing\ and \raven\ largely repeat the same camera angle and composition across seeds (such as the rear chase view of the sports car, the centered robot, the astronaut on the cow, the museum statue, and the blacksmith), whereas \method\ explores substantially more varied viewpoints, shot scales, lighting, and scene layouts (e.g., wide canyon angles of the sports car, varied robot scales and details, and distinct close-up and wide framings of the statue, blacksmith, and drummer).
These visual differences mirror \cref{tab:app:h3_judge}: \method\ achieves higher diversity without sacrificing visual quality or prompt adherence - for example, consistently depicting both hikers on the summit where \raven\ omits the second hiker.

\begin{table*}[t]
  \centering
  \scriptsize
  \setlength{\tabcolsep}{1.60pt}
  \newcommand{\msep}{0.65em}
  \newcommand{\gsep}{0.35em}
  \caption{\textbf{VLM judge scores and diversity on \hthree} for the three models of
  \cref{sec:app:results:t2v}: the released \raven\ checkpoint~\cite{lu2026raven}
  (at $1376 \times 768$), our \selfForcing\ student, and \method\ (both at $1024 \times 576$).
  Top: 8\,s videos, the release length of the \raven\ checkpoint; for the two students, the first 8\,s of their
  15\,s videos. Bottom: 15\,s videos, which \raven\ ($\dagger$) generates by extrapolating beyond its
  8\,s release length. The judge
  criteria are framing stability (Frame), temporal stability
  (Flick.), texture (Tex.), and motion retention (Mot.) for quality; structure
  (Struct.), object permanence (Perm.), and motion naturalness (Nat.) for
  semantics; content (Cont.), shot scale and camera (Cam.), and motion extent
  (Ext.) for alignment with the prompt. Avg.\ is the mean of a group's criteria,
  and Overall is the mean of the three averages. The last two columns report
  the diversity of \cref{eq:diversity} across the five seeds of a prompt, with
  the V-JEPA~2 and VideoMAE features of \cref{tab:app:diversity}.
  }
  \label{tab:app:h3_judge}
  \begin{tabular}{@{}l!{\hspace{\msep}}c!{\hspace{\gsep}}cCCCC!{\hspace{\gsep}}cCCC!{\hspace{\gsep}}cCCC!{\hspace{\msep}}cc@{}}
    \toprule
    & \multicolumn{14}{c!{\hspace{\msep}}}{VLM Judge (1--5)$\uparrow$} & \multicolumn{2}{c@{}}{Diversity$\uparrow$} \\
    \cmidrule(r{\msep}){2-15}\cmidrule{16-17}
    & & \multicolumn{5}{c!{\hspace{\gsep}}}{Quality} & \multicolumn{4}{c!{\hspace{\gsep}}}{Semantics} & \multicolumn{4}{c!{\hspace{\msep}}}{Alignment} & & \\
    \cmidrule(r{\gsep}){3-7}\cmidrule(r{\gsep}){8-11}\cmidrule(r{\msep}){12-15}
    Method & Overall & Avg. & Frame & Flick. & Tex. & Mot. & Avg. & Struct. & Perm. & Nat. & Avg. & Cont. & Cam. & Ext. & V-JEPA~2 & VideoMAE \\
    \midrule
    \multicolumn{17}{@{}l}{\textbf{8\,s videos}} \\
    \selfForcing~\cite{huang2025selfforcing} & \second{3.29} & \third{3.37} & 3.31 & 3.56 & 3.43 & 3.17 & \third{3.23} & 3.36 & 3.29 & 3.05 & \second{3.28} & 3.37 & 3.27 & 3.18 & \third{13.40} & \third{1.534} \\
    \raven~\cite{lu2026raven} & \third{3.23} & \second{3.44} & 3.18 & 3.76 & 3.77 & 3.06 & \second{3.33} & 3.54 & 3.39 & 3.08 & \third{2.92} & 2.96 & 2.88 & 2.93 & \second{15.81} & \second{1.865} \\
    \ours & \best{3.56} & \best{3.60} & 3.67 & 3.71 & 3.64 & 3.40 & \best{3.47} & 3.58 & 3.55 & 3.29 & \best{3.59} & 3.72 & 3.64 & 3.42 & \best{18.67} & \best{2.120} \\
    \midrule
    \multicolumn{17}{@{}l}{\textbf{15\,s videos}} \\
    \selfForcing~\cite{huang2025selfforcing} & \second{3.14} & \third{3.22} & 3.05 & 3.48 & 3.37 & 2.98 & \third{3.09} & 3.26 & 3.11 & 2.90 & \second{3.11} & 3.25 & 3.01 & 3.09 & \third{14.47} & \third{1.821} \\
    \raven~\cite{lu2026raven}$^\dagger$ & \third{3.13} & \second{3.34} & 2.93 & 3.72 & 3.75 & 2.98 & \second{3.24} & 3.45 & 3.24 & 3.01 & \third{2.82} & 2.87 & 2.68 & 2.92 & \second{15.78} & \second{2.049} \\
    \ours & \best{3.57} & \best{3.61} & 3.61 & 3.75 & 3.70 & 3.38 & \best{3.48} & 3.60 & 3.51 & 3.33 & \best{3.62} & 3.76 & 3.60 & 3.49 & \best{19.03} & \best{2.357} \\
    \bottomrule
  \end{tabular}
\end{table*}

\begin{figure*}[t]
  \centering
  \includegraphics[width=\textwidth]{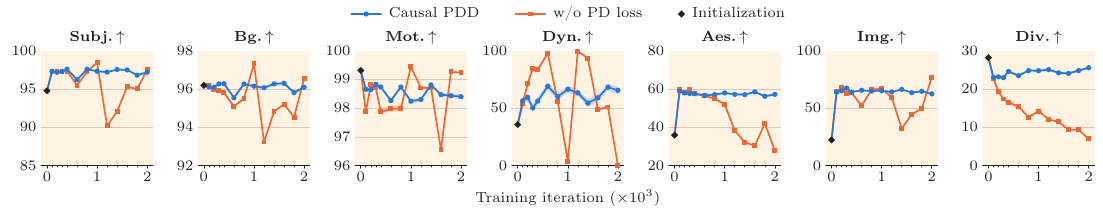}
  \caption{\textbf{Training with and without the PD loss.}
    The six \vbenchLong\ metrics and the diversity of \cref{tab:ablation} for \method\ (blue circles) and the variant without $\cL_{\mathrm{PD}}$ (orange squares) over the training iterations, with the raw student weights; the black diamond is the shared initialization.
    Bands show one standard error over the 128 prompts; each panel has its own vertical range.
    }
  \label{fig:app:pd_stability}
\end{figure*}

\paragraph{Training without the PD loss}
\Cref{fig:app:pd_stability} follows the full method and the variant without the PD loss of \cref{tab:ablation} over training, with the prompts, seeds, and metrics of that table but with the raw student weights instead of their exponential moving average (EMA).
Both students start from the causal teacher, whose four-step samples are blurry (imaging quality 22), and are close after 100 iterations.
With the PD loss, the student stays near these values until the end of training (dynamic degree 50--69, diversity 22.9--25.5).
Without it, the diversity falls to 16.5 within 400 iterations and to 7.0 at the end, and the dynamic degree swings from 4 at iteration 1,000 to 99 at iteration 1,200.
\Cref{tab:ablation} in the main part shows the EMA weights of both runs.

\subsection{Camera-controlled I2V generation}
\label{sec:app:results:camera}
\paragraph{Causal teacher}
\Cref{tab:app:wbench_stages} compares the two students of \cref{tab:camera} on \wbench\ with the 15\,s causal teacher that provides their PD targets, under the protocol of \cref{sec:app:benchmarks}.
With four steps and no guidance, both students exceed the average of the teacher, which is sampled with 50 steps and classifier-free guidance, by 1.5 and 1.7 points.

\begin{table}[t]
  \centering
  \scriptsize
  \setlength{\tabcolsep}{1.8pt}
  \caption{\textbf{\wbench\ scores of the 15\,s causal camera teacher and its two students} (\cref{sec:app:results:camera}).}
  \label{tab:app:wbench_stages}
  \resizebox{\columnwidth}{!}{%
  \begin{tabular}{@{}lcrRRRRR@{}}
    \toprule
    Model & Steps & Avg.$\uparrow$ & Qual.$\uparrow$ & Set.$\uparrow$ & Int.$\uparrow$ & Cons.$\uparrow$ & Phys.$\uparrow$ \\
    \midrule
    \oursSFT & 50 & 79.7 & 80.5 & 76.2 & 87.2 & 86.8 & 67.9 \\
    \ours & 4 & 81.2 & 81.2 & 76.8 & 87.9 & 88.6 & 71.4 \\
    \oursMemory & 4 & 81.4 & 81.2 & 75.5 & 89.2 & 88.9 & 72.1 \\
    \bottomrule
  \end{tabular}%
  }
\end{table}

\begin{figure*}[p]
  \centering
  \includegraphics[width=\textwidth]{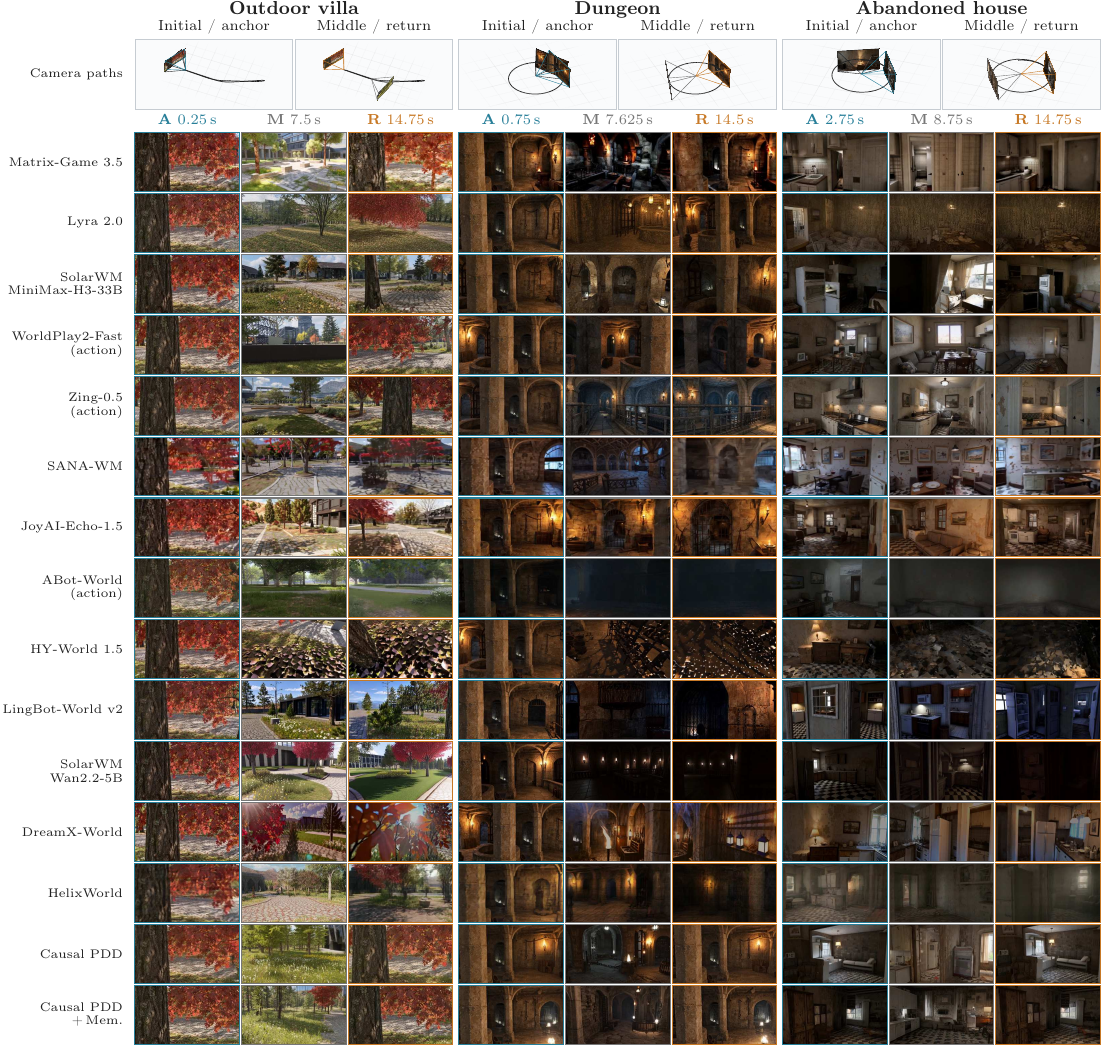}
  \caption{\textbf{\isekaiReal\ revisits.} Anchor (A, teal), middle (M, gray), and return (R, orange) frames of three 15\,s cases for 13 baselines (action-controlled ones are marked), \ours, and \oursMemory. The panels above the frames show the commanded camera path with the initial image and the A, M, and R frames of \ours: the camera position for the villa, and the viewing direction for the dungeon and the house, where the camera rotates in place. The return pose differs from the anchor pose by 5.45\,cm and $1.57^\circ$ (villa), $0.12^\circ$ (dungeon), and $0.80^\circ$ (house).}
  \label{fig:app:isekai_examples}
\end{figure*}

\begin{figure*}[p]
  \centering
  \includegraphics[width=\textwidth]{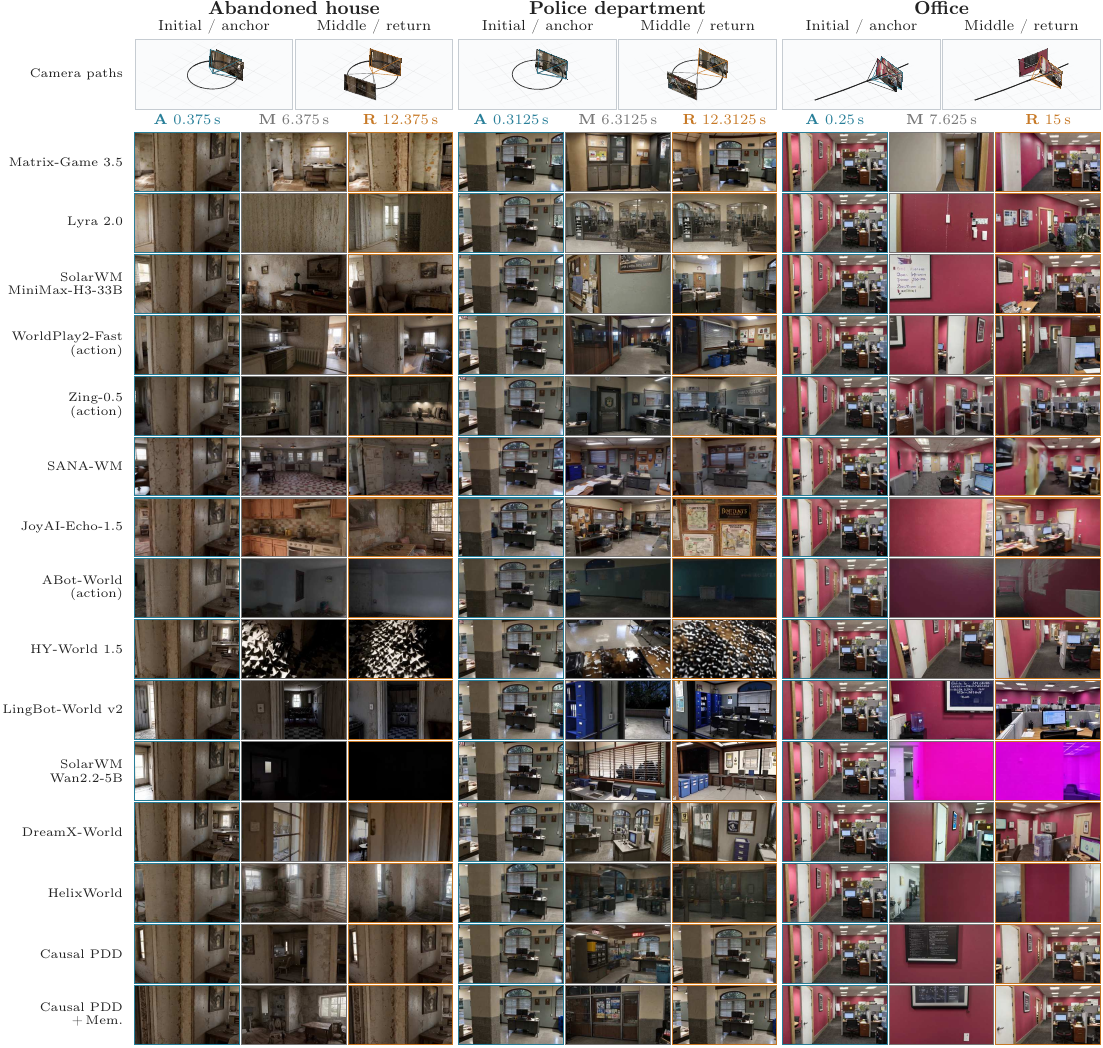}
  \caption{\textbf{Additional \isekaiReal\ revisits.} As \cref{fig:app:isekai_examples}, for pairs with anchors at 0.375\,s (house), 0.3125\,s (police department), and 0.25\,s (office) and returns 12\,s (house, police department) and 14.75\,s (office) later. The house and police cameras rotate in place and return to within $2.6^\circ$ of the anchor view; the office camera walks 8.63\,m between anchor and return and comes back within 3.40\,cm and $1.53^\circ$.}
  \label{fig:app:isekai_examples_early}
\end{figure*}

\begin{figure*}[p]
  \centering
  \includegraphics[width=\textwidth]{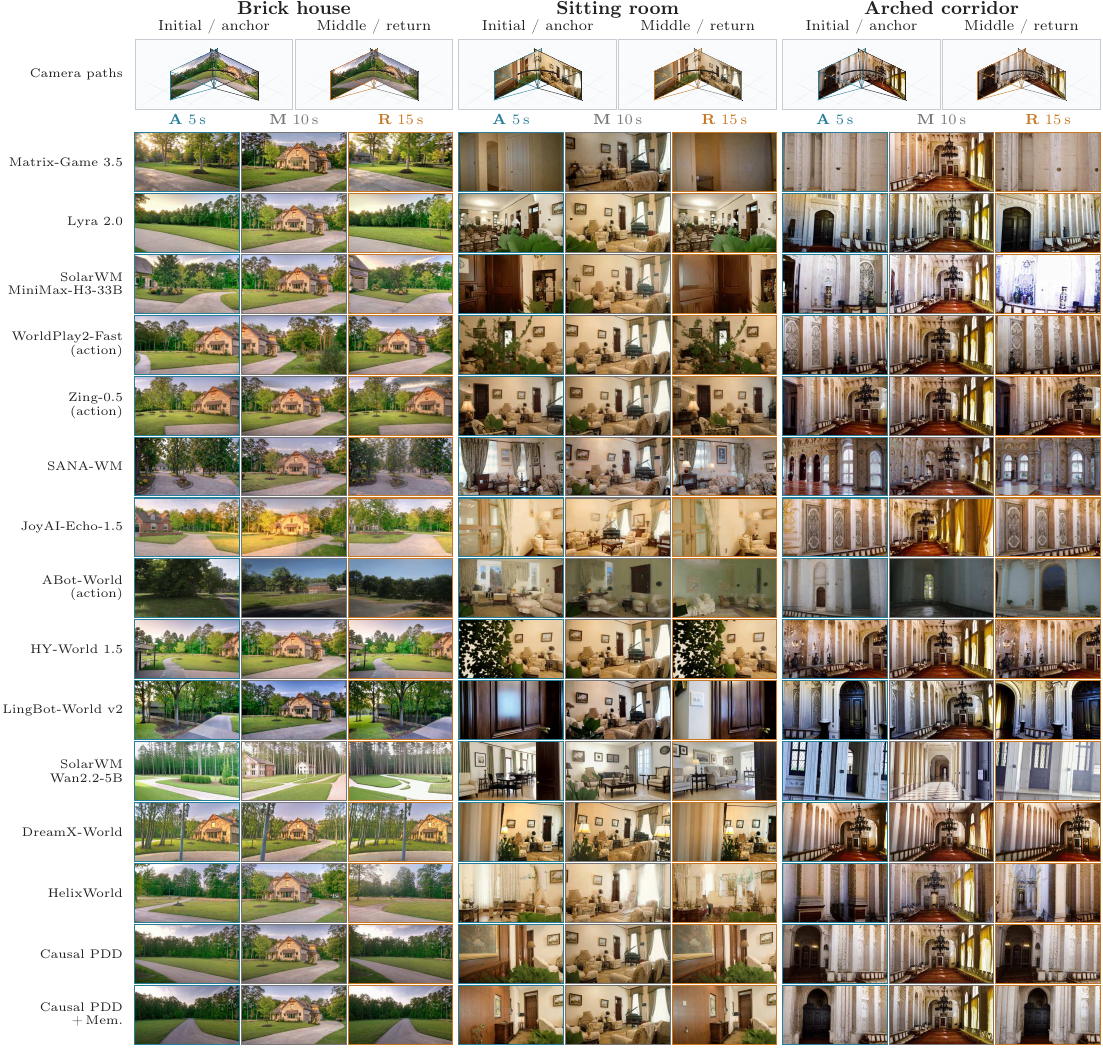}
  \caption{\textbf{\worldMemBench\ revisits.} The camera rotates in place at $1^\circ$ per frame: $80^\circ$ to the left until the anchor (5\,s), back to the initial view until the middle frame (10\,s), and to the anchor view again until the return (15\,s), whose commanded pose equals the anchor pose.}
  \label{fig:app:worldmembench_examples}
\end{figure*}

\paragraph{Qualitative comparison}
\Cref{fig:app:isekai_examples,fig:app:isekai_examples_early} compare our two students with the 13 baselines of \cref{tab:camera} on revisits in held-out environments of \isekaiReal, and \cref{fig:app:worldmembench_examples} on \worldMemBench: each case shows the anchor frame, a frame after the camera has moved or turned away, and the return frame (\cref{sec:app:isekai}).
In line with \cref{tab:camera}, both students reproduce the layout and the appearance of the anchor view when the camera returns to it, whereas many baselines return to a view with changed content or degraded quality.

\subsection{KV memory ablations}
\label{sec:app:mem_ablation}
\Cref{tab:ablation_memory} ablates the two training options of \cref{sec:app:kv:training} for the camera-controlled student on \wbench\ and \isekaiReal: the SGF-style replay, and memory modules that are trained during distillation instead of frozen. We also ablate an inference-time retrieval option, comparing per-step selection with reusing the selection across denoising steps within each chunk.
Among the three trained students with KV memory and per-step selection, the one with frozen modules and without the replay has the best \isekaiReal\ scores and the best interaction and spatial revisit scores on \wbench, while the remaining scores differ by at most 0.7 points.
It is also the cheapest to train, since the replay recomputes the history in every student update, and we therefore use it as \oursMemory.
Without KV memory, the replay improves all scores except Qual.\ and Geo.
All rows are trained on their own history only and use EMA weights, unlike \ours\ in \cref{tab:camera}; the row of \oursMemory\ repeats its scores of \cref{tab:camera}.
We additionally evaluate within-chunk selection reuse using the same frozen-memory checkpoint, comparing per-step selection (\cmark in \cref{tab:ablation_memory}) with reusing the selection from the first block step throughout the chunk (\xmark). For our four-step student, this reduces the number of selection operations from four to one per chunk. The per-chunk variant performs on par with per-step selection on both \wbench\ and \isekaiReal: it is equal or better on seven of the nine metrics.

\begin{table*}[t]
  \centering
  \scriptsize
  \setlength{\tabcolsep}{0.85pt}
  \renewcommand{\benchgapwidth}{\dimexpr 2\tabcolsep + 0.30em\relax}
  \caption{\textbf{KV memory and SGF ablation} (\cref{sec:app:mem_ablation}). SGF: replay in the style of Self Gradient Forcing~\cite{zhuang2026sgf}; comp.\ \& sel.: the compressors and the selector (\cref{sec:app:kv:training}); Per-step: the selector's selection is reused from the first block step of each chunk (\xmark, \cref{sec:app:kv:retrieval}). Qual., Int., and the \isekaiReal\ columns are those of \cref{tab:camera}; Spatial and Gated are the revisit consistency scores of \wbench, and Geo.\ and Photo.\ its 3D consistency scores. Cell shading highlights the top-performing configurations within the compressed-memory group for each metric.}
  \label{tab:ablation_memory}
  \begin{tabular}{@{}l@{\benchgap}ccc@{\benchgap}cccc@{\benchgap}cc@{\benchgap}ccc@{}}
    \toprule
    & & & & & & \multicolumn{2}{c}{Revisit$\uparrow$} & \multicolumn{2}{c@{\benchgap}}{3D consistency$\uparrow$} & \multicolumn{3}{@{}c@{}}{\isekaiReal\ 15\,s} \\
    \cmidrule(lr){7-8}\cmidrule(lr{\benchgapwidth}){9-10}\cmidrule{11-13}
    Method & SGF & Comp.\ \& sel. & Per-step & Qual.$\uparrow$ & Int.$\uparrow$ & Spatial & Gated & \makebox[2.55em]{Geo.} & \makebox[2.55em]{Photo.} & LPIPS$\downarrow$ & DINO$\uparrow$ & RPA$\uparrow$ \\
    \midrule
    \multicolumn{13}{@{}l}{\textbf{Full history (uncompressed)}} \\
    Base & \xmark & -- & -- & 81.3 & 85.6 & 85.1 & 80.5 & 91.6 & 82.8 & 0.370 & 0.905 & 0.623 \\
    Base + SGF & \cmark & -- & -- & 81.1 & 88.8 & 87.9 & 81.6 & 91.6 & 83.0 & 0.353 & 0.918 & 0.658 \\
    \midrule
    \multicolumn{13}{@{}l}{\textbf{Compressed + selected history}} \\
    Base + frozen comp.\ \& sel. & \xmark & Frozen & \cmark & \second{81.2} & \best{89.2} & \second{87.4} & 80.0 & \third{92.4} & \second{82.9} & \second{0.357} & \best{0.886} & \second{0.705} \\
    Base + frozen comp.\ \& sel.\ (per-chunk) & \xmark & Frozen & \xmark & \second{81.2} & \second{88.6} & \best{87.7} & \third{80.2} & \best{92.8} & \second{82.9} & \best{0.353} & \third{0.880} & \best{0.718} \\
    Base + SGF + frozen comp.\ \& sel. & \cmark & Frozen & \cmark & \third{81.0} & 86.3 & 87.0 & \best{80.5} & \second{92.7} & \best{83.1} & 0.377 & \second{0.882} & 0.643 \\
    Base + SGF + trainable comp.\ \& sel. & \cmark & Trainable & \cmark & \best{81.3} & \third{87.4} & \third{87.3} & \second{80.3} & 92.0 & \third{82.7} & \third{0.376} & 0.875 & \third{0.682} \\
    \bottomrule
  \end{tabular}
\end{table*}

\subsection{KV memory on \loopcraft}
\label{sec:app:memory}
We compare our KV memory with other memory mechanisms in one causal model on \loopcraft~\cite{chandratreya2026millividb}: 200K videos of Minecraft gameplay with 1,024 frames at $256 \times 256$, camera poses, and actions, in which the agent frequently returns to areas that it has seen.

\paragraph{Evaluation protocol}
As in \milliVid~\cite{chandratreya2026millividb}, a model continues the first frames of 1,000 test videos, and its frames are compared with the ground truth over a short, a medium, and a long horizon: the frames 1--64, 65--256, and 257--768 after the first 256 frames.
We report SSIM~\cite{wang2004ssim}, the cosine similarity of DINOv2 features~\cite{oquab2024dinov2}, and the number of LightGlue matches~\cite{lindenberger2023lightglue} for consistency and FID~\cite{heusel2017fid} and FVD~\cite{unterthiner2019fvd} for quality.
Our setting differs in two points: the models follow the camera poses of the ground truth instead of its actions, and the given frames end at a chunk boundary, after 63 latent frames (249 frames), so that the long horizon ends at frame 761.

\paragraph{Models}
The reference with full history is a causal \wanSmall: we fine-tune the base model on \loopcraft\ with the camera conditioning of \cref{sec:app:camera} and continue it as a causal model with teacher forcing and chunks of three latent frames.
Every memory mechanism starts from this model and is fine-tuned on the same data for 3,000 iterations, with a backbone learning rate of $5 \cdot 10^{-6}$ unless stated otherwise.
A latent frame has 256 tokens here, and each mechanism attends to about 4,096 tokens per chunk; for our memory with $k = 10$ retrieved history chunks,
\begin{equation*}
  \underbrace{768}_{\text{chunk}} + \underbrace{256}_{\text{sink}} + \underbrace{512}_{\text{window}} + \underbrace{10 \cdot 256}_{\text{history}} = 4{,}096.
\end{equation*}
\Cref{sec:app:related} covers the baselines; their setups follow.

\paragraph{KV memory (ours)}
We use the memory of \cref{sec:method:memory,sec:app:kv} with the weight $c = 0.7$ in \cref{eq:selector_target} and train it with teacher forcing.
The fine compressor pools the three frames of a history chunk into the 256 tokens of one frame, and the coarse compressor pools these into one key; the projected query and keys of \cref{eq:retrieval_projection} are normalized.

\paragraph{\vsa}
This trainable sparse attention for bidirectional models~\cite{zhang2025vsa} is applied to the causal attention here: every cube of $1 \times 8 \times 8$ query tokens attends to the 64 cubes of keys with the highest coarse attention between mean-pooled cubes, that is, to 4,096 tokens, and the coarse attention over all pooled tokens is added through a zero-initialized gate.

\paragraph{\framePack}
As in~\cite{zhang2025framepack}, we pack 251 history frames: the first frame and the two most recent frames with the kernel of the model, 56 frames with a kernel of $2 \times 4 \times 4$ latent pixels, and 192 frames with a kernel of $4 \times 8 \times 8$, which gives, with the current chunk, the following number of tokens:
\begin{equation*}
  256 + 2 \cdot 256 + \frac{56}{2} \cdot 64 + \frac{192}{4} \cdot 16 + 768 = 4{,}096
\end{equation*}

\paragraph{\memLearner}
Noise-initialized query tokens, as many as the tokens of the current chunk, read the uncompressed history~\cite{yu2026memlearner}: in the first five of the 30 transformer blocks, they attend to the history and to the current chunk, which attends to itself and to them, and the other blocks process only the query tokens and the current chunk.
The method thus has no token budget; we train it with the diffusion loss at a learning rate of $10^{-4}$.

\paragraph{\mosaiChunk}
The generator stays frozen, and a trained router retrieves sections of the uncompressed KV cache~\cite{zhang2026mosaichunk}: balanced $k$-means on the keys without rotary encoding splits every chunk into eight sections of 96 tokens, and learned descriptors rank the sections of the history by their similarity to the sections of the most recent chunk.
A chunk attends to the first chunk, the most recent chunk, the 19 highest-ranked sections, and itself,
\begin{equation*}
  3 \cdot 768 + 19 \cdot 96 = 4{,}128
\end{equation*}
tokens.
Instead of the oracle memory of~\cite{zhang2026mosaichunk}, the target of the router is the prediction of the reference with full history; its learning rate is $10^{-5}$.

\paragraph{\packForcing}
With the compressor and the selection of the method~\cite{mao2026packforcing}, we keep the first frame and the two most recent frames uncompressed, compress each history chunk to 256 tokens, and select 10 chunks in every layer, which gives the 4,096 tokens of our memory; we train with the diffusion loss instead of its score distillation.

\begin{table*}[t]
  \centering
  \scriptsize
  \setlength{\tabcolsep}{3.0pt}

  \caption{\textbf{Memory mechanisms on \loopcraft} with the protocol and models of \cref{sec:app:memory}. DINO is the DINOv2 similarity, and Matches the number of LightGlue matches. Shading ranks the memory mechanisms; the reference with full history is not ranked.
    }
  \label{tab:app:loopcraft}
  \begin{tabular}{@{}lrrrrrrrrrrrrrrr@{}}
    \toprule
    & \multicolumn{3}{c}{SSIM$\uparrow$} & \multicolumn{3}{c}{DINO$\uparrow$} & \multicolumn{3}{c}{Matches$\uparrow$}
      & \multicolumn{3}{c}{FVD$\downarrow$} & \multicolumn{3}{c}{FID$\downarrow$} \\
    \cmidrule(lr){2-4}\cmidrule(lr){5-7}\cmidrule(lr){8-10}\cmidrule(lr){11-13}\cmidrule(lr){14-16}
    Method & Short & Med. & Long & Short & Med. & Long & Short & Med. & Long
      & Short & Med. & Long & Short & Med. & Long \\
    \midrule
    \multicolumn{16}{@{}l}{\textbf{Full history (uncompressed)}} \\
    Causal SFT (full history)
      & 0.631 & 0.600 & 0.573
      & 0.867 & 0.856 & 0.839
      & 92.9 & 72.1 & 57.3
      & 43.2 & 60.5 & 107.0
      & 85.64 & 91.78 & 100.02 \\
    \midrule
    \multicolumn{16}{@{}l}{\textbf{Memory mechanisms}} \\
    \vsa~\cite{zhang2025vsa}, top-64 cubes
      & \second{0.616} & 0.577 & 0.533
      & \third{0.856} & \third{0.840} & 0.812
      & \best{81.9} & \second{60.3} & \second{41.8}
      & \third{59.0} & 83.8 & 152.1
      & \second{91.81} & \third{98.41} & 107.49 \\
    \framePack~\cite{zhang2025framepack}
      & \third{0.611} & \third{0.579} & \third{0.556}
      & 0.850 & 0.837 & \third{0.825}
      & \third{62.6} & 41.6 & \third{30.5}
      & 66.2 & \third{79.7} & \best{101.2}
      & 95.46 & 101.20 & \second{103.76} \\
    \memLearner~\cite{yu2026memlearner}
      & 0.541 & 0.493 & 0.476
      & 0.794 & 0.771 & 0.758
      & 24.0 & 11.3 & 7.7
      & 144.0 & 168.7 & 232.7
      & 111.65 & 113.58 & 116.23 \\
    \mosaiChunk~\cite{zhang2026mosaichunk}
      & 0.580 & 0.538 & 0.512
      & 0.845 & 0.821 & 0.790
      & 56.9 & 33.3 & 19.3
      & 60.8 & 83.7 & 147.3
      & \third{92.27} & 99.28 & 108.52 \\
    \packForcing~\cite{mao2026packforcing}
      & \best{0.622} & \second{0.585} & \second{0.557}
      & \second{0.858} & \second{0.845} & \second{0.831}
      & \second{77.3} & \third{55.4} & \second{41.8}
      & \second{57.4} & \second{78.5} & \third{112.2}
      & 92.34 & \second{98.27} & \third{104.36} \\
    KV memory (ours)
      & \best{0.622} & \best{0.587} & \best{0.559}
      & \best{0.863} & \best{0.851} & \best{0.837}
      & \best{81.9} & \best{61.1} & \best{46.7}
      & \best{50.5} & \best{71.4} & \second{110.5}
      & \best{89.18} & \best{95.19} & \best{101.88} \\
    \bottomrule
  \end{tabular}
\end{table*}

\paragraph{Results}
In \cref{tab:app:loopcraft}, our memory is the best or tied best memory mechanism in 14 of the 15 columns, all but the FVD at the long horizon, and comes closest to the reference with full history: its DINOv2 similarity is within 0.005 and its SSIM within 0.014 of the reference at every horizon, with 3,328 instead of up to 64,512 history tokens per chunk.
\packForcing, which also combines compression with selection, is the best baseline, followed by \vsa\ and \framePack.

\subsection{V2V generation}
\label{sec:app:results:v2v}
\Cref{tab:app:v2v_full} complements the \vaceBenchXL\ columns of \cref{tab:v2v} with the 20 clips of \vaceBench~\cite{jiang2025vace} and further metrics.
We also distill a \wanVace\ student with the KV memory of \cref{sec:app:kv}, with frozen memory modules as for camera control (\cref{sec:app:kv:training}); see \oursMemory in \cref{tab:app:v2v_full} and \cref{tab:app:v2v_memory}.
The scored videos are generated from the depth of our training data (\cref{sec:app:vacexl}), except for the \vbench\ columns of \scopeVace\ (\longLive-1.3B) and \solarRenderer\ on \vaceBench\ and of \scopeVace\ (\krea) on \vaceBenchXL, for which the MiDaS depth gives the higher average; the real-video rows score the source videos of the clips.

\begin{table*}[t]
  \centering
  \scriptsize
  \setlength{\tabcolsep}{1.2pt}
  \newcommand{\msep}{0.50em}
  \caption{\textbf{V2V generation on \vaceBench~\cite{jiang2025vace} and \vaceBenchXL.} Models and metrics as in \cref{tab:v2v}; \cref{sec:app:results:v2v} defines the metrics. The table adds the axes of the judge score, prompt alignment (PA), visual quality (VQ), and motion quality (MQ); the diversity with V-JEPA~2 features, for completeness (VideoMAE suits this setting better, \cref{sec:exp:results}); and the normalized average (Avg.) of \vbench\ with its dimensions: aesthetic quality (Aes.), background consistency (Bg.), dynamic degree (Dyn.), imaging quality (Img.), motion smoothness (Smooth.), overall consistency (Cons.), subject consistency (Subj.), and temporal flickering (Flick.).}
  \label{tab:app:v2v_full}
  \resizebox{\textwidth}{!}{%
  \begin{tabular}{@{}l!{\hspace{\msep}}cCCC!{\hspace{\msep}}cc!{\hspace{\msep}}cc!{\hspace{\msep}}cCCCCCCCC@{}}
    \toprule
    & \multicolumn{4}{c!{\hspace{\msep}}}{VLM Judge (1--4)$\uparrow$} & \multicolumn{2}{c!{\hspace{\msep}}}{Error$\downarrow$} & \multicolumn{2}{c!{\hspace{\msep}}}{Diversity$\uparrow$} & \multicolumn{9}{c@{}}{\vbench{}$\uparrow$} \\
    \cmidrule(r{\msep}){2-5}\cmidrule(r{\msep}){6-7}\cmidrule(r{\msep}){8-9}\cmidrule{10-18}
    Method & Avg. & PA & VQ & MQ & Mot. & Depth & V-JEPA~2 & VideoMAE & Avg. & Aes. & Bg. & Dyn. & Img. & Smooth. & Cons. & Subj. & Flick. \\
    \midrule
    \multicolumn{18}{@{}l}{\textbf{\vaceBench\ (20 clips)}} \\
    Real video & 2.90 & 3.30 & 3.25 & 2.15 & 1.16 & -- & -- & -- & 76.21 & 62.48 & 95.96 & 65.00 & 70.40 & 98.65 & 24.95 & 93.33 & 97.35 \\
    \midrule
    \scopeVace (\longLive-1.3B)~\cite{fosdick2026streamingvace,yang2025longlive} & 2.50 & 3.23 & 2.38 & 1.90 & 1.32 & 1.62 & 7.80 & 0.771 & \best{76.75} & 61.17 & 95.73 & 68.33 & 71.98 & 98.50 & 25.74 & 94.54 & 97.19 \\
    \scopeVace (\krea)~\cite{fosdick2026streamingvace,krea2025realtime} & 2.64 & 3.33 & 2.65 & 1.95 & 1.25 & 1.46 & \second{8.85} & \third{0.929} & \second{76.65} & 60.70 & 95.49 & 65.00 & 72.37 & 98.82 & 25.85 & 94.04 & 97.38 \\
    \cosmosSim~\cite{nvidia2026cosmos3simtransfer} & 2.53 & 3.13 & 2.48 & 2.00 & \best{0.92} & \best{0.88} & \third{8.64} & 0.885 & 75.25 & 58.79 & 94.85 & 65.00 & 67.85 & 98.49 & 25.51 & 92.55 & 97.32 \\
    \solarRenderer~(block-causal)~\cite{fang2026solarrenderer} & \best{2.69} & 3.25 & 2.65 & 2.18 & 1.13 & 1.32 & 6.30 & 0.784 & 75.83 & 58.76 & 95.79 & 65.00 & 68.56 & 98.83 & 24.91 & 94.08 & 97.83 \\
    \ours & \second{2.68} & 3.38 & 2.73 & 1.93 & \third{1.03} & \second{0.97} & \best{8.98} & \best{1.002} & 76.23 & 60.67 & 96.19 & 65.00 & 70.89 & 98.52 & 25.40 & 93.77 & 97.28 \\
    \oursMemory & \third{2.66} & 3.18 & 2.85 & 1.95 & \second{1.01} & \third{1.01} & 8.13 & \second{0.974} & \third{76.27} & 60.39 & 96.06 & 65.00 & 70.74 & 98.58 & 25.54 & 93.97 & 97.33 \\
    \midrule
    \multicolumn{18}{@{}l}{\textbf{\vaceBenchXL (319 clips)}} \\
    Real video & 2.96 & 3.00 & 3.23 & 2.65 & 0.72 & -- & -- & -- & 76.01 & 62.12 & 96.40 & 56.43 & 73.26 & 98.81 & 23.43 & 96.19 & 97.29 \\
    \midrule
    \scopeVace (\longLive-1.3B)~\cite{fosdick2026streamingvace,yang2025longlive} & 2.64 & 3.03 & 2.74 & 2.14 & 1.18 & 1.30 & 7.90 & 0.673 & 76.06 & 63.50 & 95.97 & 53.61 & 74.92 & 98.59 & 23.62 & 96.14 & 97.15 \\
    \scopeVace (\krea)~\cite{fosdick2026streamingvace,krea2025realtime} & \third{2.71} & 3.12 & 2.76 & 2.24 & 1.07 & 1.13 & \best{8.74} & 0.767 & \best{76.88} & 62.65 & 95.84 & 64.05 & 73.75 & 99.04 & 24.14 & 95.86 & 97.48 \\
    \cosmosSim~\cite{nvidia2026cosmos3simtransfer} & 2.57 & 2.92 & 2.61 & 2.18 & \third{0.78} & \third{0.81} & \third{8.24} & \second{0.804} & 75.65 & 61.40 & 95.92 & 57.26 & 71.58 & 98.70 & 23.52 & 95.74 & 97.44 \\
    \solarRenderer~(block-causal)~\cite{fang2026solarrenderer} & 2.65 & 2.92 & 2.77 & 2.25 & 1.07 & 0.97 & 6.68 & 0.732 & 76.26 & 61.01 & 96.13 & 61.13 & 73.69 & 98.86 & 23.31 & 96.10 & 97.66 \\
    \ours & \best{2.87} & 3.06 & 3.04 & 2.51 & \second{0.73} & \best{0.71} & \second{8.31} & \best{0.815} & \second{76.56} & 62.91 & 96.78 & 56.32 & 74.65 & 98.72 & 24.04 & 96.50 & 97.30 \\
    \oursMemory & \second{2.78} & 3.00 & 2.92 & 2.43 & \best{0.72} & \second{0.72} & 8.10 & \third{0.796} & \third{76.50} & 62.71 & 96.74 & 55.90 & 74.74 & 98.72 & 24.01 & 96.52 & 97.28 \\
    \bottomrule
  \end{tabular}%
  }
\end{table*}

\paragraph{Metrics}
The judge score (\cref{tab:v2v}) uses the rubric of PDD~\cite{shaul2026pdd} without its audio axis.
Mot.\ is the motion error of the \solarRenderer\ benchmark~\cite{fang2026solarrenderer}: the mean distance between the CoTracker3~\cite{karaev2024cotracker3} point tracks of the generated video and of its depth video, in percent of the frame diagonal.
Depth is the scale-invariant RMSE of \paiBenchC~\cite{zhou2025paibench} between the depths that its estimator predicts for the generated and for the source video.
The \vbench\ columns are the eight dimensions of VACE~\cite{jiang2025vace}, with scores $x_k$, and its normalized average
\begin{equation*}
  \frac{100}{8} \sum_{k=1}^{8} w_k\,\frac{x_k - a_k}{b_k - a_k},
\end{equation*}
where $[a_k, b_k]$ is the normalization range of dimension $k$ in \vbench\ and $w_k = 1/2$ for the dynamic degree and $w_k = 1$ otherwise.
Mot., Depth, and \vbench\ scores average three seeds, across which the normalized average has standard deviation $< 0.3$.

\begin{figure*}[p]
  \centering
  \includegraphics[width=\textwidth]{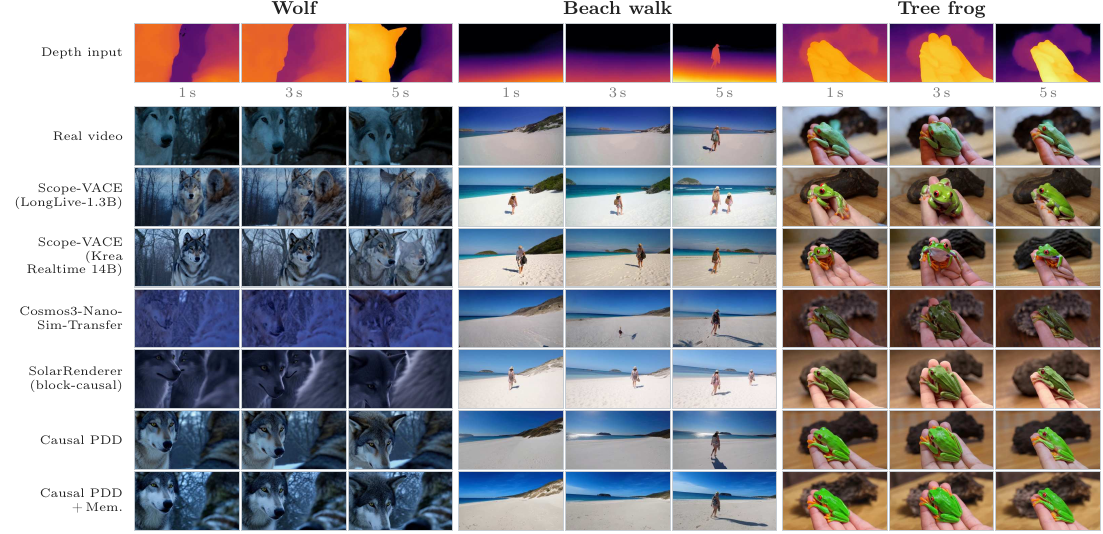}
  \caption{\textbf{\vaceBenchXL examples.} Frames at 1, 3, and 5\,s of the depth input, the real video, the causal baselines of \cref{tab:v2v}, and \method\ without and with KV memory (\cref{tab:app:v2v_full}).}
  \label{fig:app:v2v_xl}
\end{figure*}

\begin{figure*}[p]
  \centering
  \includegraphics[width=\textwidth]{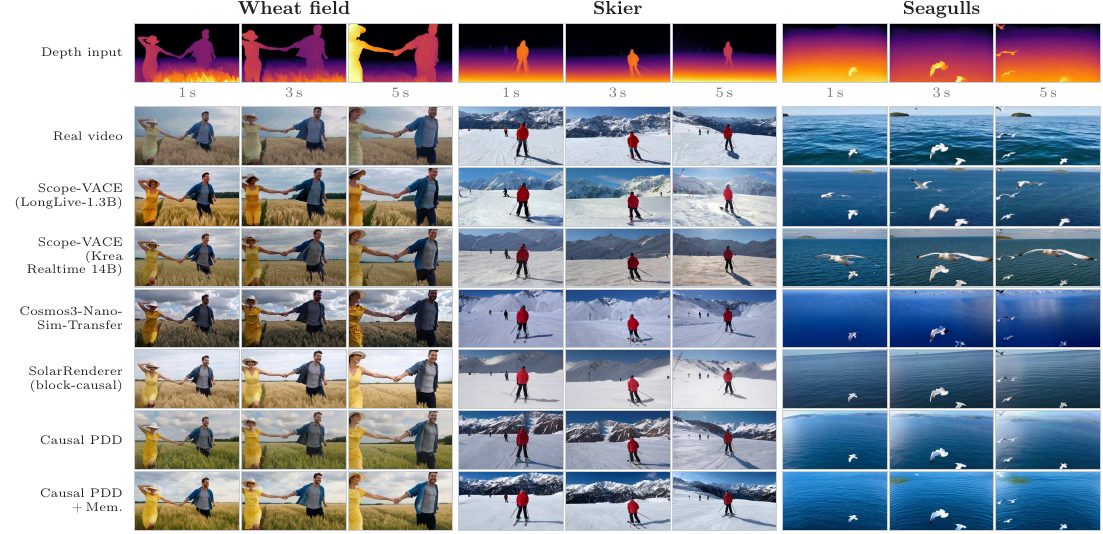}
  \caption{\textbf{\vaceBench\ examples.} Frames at 1, 3, and 5\,s of the depth input, the real video, the causal baselines of \cref{tab:v2v}, and \method\ without and with KV memory, for three of the 20 clips of \cref{tab:app:v2v_full}.}
  \label{fig:app:v2v_vb}
\end{figure*}

\begin{figure*}[p]
  \centering
  \includegraphics[width=\textwidth]{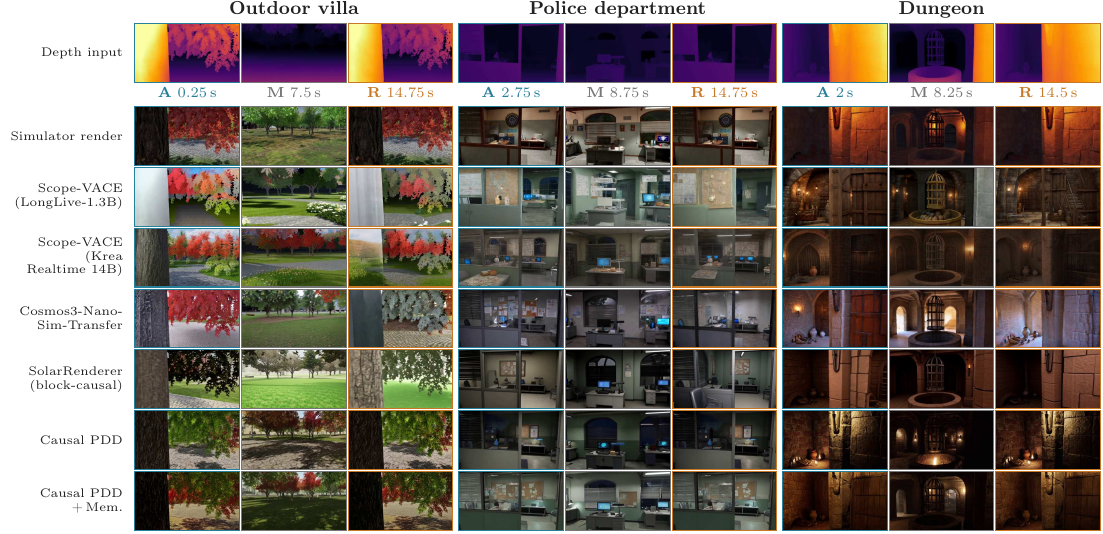}
  \caption{\textbf{\isekaiReal\ revisits in V2V generation.} Anchor (A), middle (M), and return (R) frames of three 15\,s cases for the depth input, the simulator render, the causal baselines of \cref{tab:v2v}, and \method\ without and with KV memory (\cref{tab:app:v2v_memory}); the villa case and its frames are those of \cref{fig:app:isekai_examples}.}
  \label{fig:app:v2v_isekai}
\end{figure*}

\paragraph{Results}
On the 20 clips of \vaceBench, \method\ is among the best models in the judge score, the motion error, and the depth error, with and without KV memory.
However, with so few clips the scores are noisy, which makes it hard to draw conclusions: for example, \cosmosSim\ has a lower motion error than the real videos themselves, and the three best judge scores differ by only 0.03.
We therefore use the larger \vaceBenchXL\ for the comparison, where \method\ ranks first or second in almost every column, with and without KV memory.
On both benchmarks, the \vbench\ average places the real videos below most of the models, and in our visual inspection it does not match with human perceived quality (\cref{fig:app:v2v_xl,fig:app:v2v_vb}).
We therefore rely on the judge score for quality and report \vbench\ for completeness.
\Cref{fig:app:v2v_vb,fig:app:v2v_xl} show three clips of \vaceBench\ and of \vaceBenchXL, and \cref{fig:app:v2v_isekai} three 15\,s cases of \isekaiReal, generated from the depth video and the caption alone (\cref{sec:app:isekai}).

\begin{table*}[t]
  \centering
  \scriptsize
  \setlength{\tabcolsep}{3.0pt}
  \addtocounter{table}{-1}
  \renewcommand{\thetable}{\arabic{table}b}
  \renewcommand{\theHtable}{\arabic{table}b}
  \caption{\textbf{Recall in V2V generation with KV memory.} The \isekaiReal\ revisits of \cref{tab:v2v} with our KV-memory student added (\oursMemory). Metrics as in \cref{tab:v2v}.}
  \label{tab:app:v2v_memory}
  \begin{tabular}{@{}l@{\benchgap}cCCC@{\benchgap}cCCC@{}}
    \toprule
    & \multicolumn{4}{@{}c@{\benchgap}}{\isekaiReal\ 15\,s} & \multicolumn{4}{@{}c@{}}{\isekaiReal\ 60\,s} \\
    \cmidrule(r{\benchgapwidth}){2-5}\cmidrule{6-9}
    Method & Avg.$\uparrow$ & LPIPS$\downarrow$ & DINO$\uparrow$ & RPA$\uparrow$ & Avg.$\uparrow$ & LPIPS$\downarrow$ & DINO$\uparrow$ & RPA$\uparrow$ \\
    \midrule
    \scopeVace (\longLive-1.3B)~\cite{fosdick2026streamingvace,yang2025longlive} & 0.438 & 0.572 & 0.618 & 0.268 & 0.413 & 0.594 & 0.591 & 0.242 \\
    \scopeVace (\krea)~\cite{fosdick2026streamingvace,krea2025realtime} & 0.522 & 0.507 & 0.655 & 0.418 & 0.539 & 0.541 & 0.687 & 0.470 \\
    \cosmosSim~\cite{nvidia2026cosmos3simtransfer} & 0.681 & 0.473 & 0.729 & 0.786 & \third{0.651} & 0.536 & 0.720 & 0.768 \\
    \solarRenderer~(block-causal)~\cite{fang2026solarrenderer} & \third{0.685} & 0.456 & 0.765 & 0.746 & 0.646 & 0.546 & 0.814 & 0.671 \\
    \midrule
    \ours & \best{0.837} & 0.246 & 0.905 & 0.852 & \best{0.668} & 0.485 & 0.806 & 0.683 \\
    \oursMemory & \second{0.828} & 0.256 & 0.897 & 0.844 & \second{0.662} & 0.472 & 0.812 & 0.645 \\
    \bottomrule
  \end{tabular}
\end{table*}

\subsection{Inference speed and memory}
\label{sec:app:results:speed}
\label{sec:app:inference}
\Cref{tab:runtime,tab:app:vace_runtime} report the throughput of the camera-controlled \wanIV\ student and of the \wanVace\ student on NVIDIA GB300 GPUs in frames per second (fps), computed as the median over five warm rollouts.
The time runs from the initial noise to the last decoded frame; it includes the VAE encoding of the depth video for V2V, but excludes compiling the models as well as encoding the text and the initial image.

\paragraph{Engine}
The streaming engine compiles the backbone and the decoders, replays them as CUDA graphs on a preallocated KV cache, splits the tokens over the GPUs with sequence parallelism~\cite{jacobs2023ulysses}, and decodes each chunk while the next one is denoised.
With several GPUs, the Wan decoder decodes one horizontal band of the frames per GPU and blends the bands, whereas TAEHV~\cite{bohan2025taehv}, a lightweight decoder for the same latents, runs on one GPU.
With KV memory, a chunk can select its historical chunks at every network evaluation (per step) or reuse the selection from its first block step throughout the chunk (per chunk; \cref{sec:app:kv:retrieval}). We use per-step selection for quality evaluations and additionally compare both strategies using the same frozen-memory checkpoint in \cref{tab:ablation_memory}, where per-chunk selection performs on par with per-step selection. The throughputs quoted in \cref{sec:exp:results} for the camera-controlled student are those of the 60\,s rollouts with per-chunk selection.\looseness-1

\begin{table*}[t]
  \captionsetup{singlelinecheck=false}
  \scriptsize
  \setlength{\tabcolsep}{1.2pt}
  \begin{minipage}[t]{\columnwidth}
  \centering
  \caption{\textbf{Inference throughput of the camera-controlled \method\ student on GB300 GPUs}, in fps as defined in \cref{sec:app:results:speed}, on 1, 2, 4, and 8 GPUs for rollouts of 15, 30, and 60\,s (237, 477, and 957 frames at $832\times480$).
    Top-10 denotes the KV memory, with selection per step or per chunk.}
  \label{tab:runtime}
  \label{tab:app:gb300}
  \label{tab:app:gb300_warm}
  \label{tab:app:gb300_warm_scaling}
  \begin{tabular}{@{}rllrrrr@{}}
  \toprule
  & & & \multicolumn{4}{c@{}}{fps$\uparrow$} \\
  \cmidrule(l){4-7}
  Clip (s) & KV memory / selection & Decoder & 1 & 2 & 4 & 8 \\
  \midrule
  15 & Full KV & Wan & 10.93 & 19.14 & 31.86 & \second{54.43} \\
   &  & TAEHV & 11.74 & 20.40 & \best{35.54} & \best{60.15} \\
   & Top-10, per step & Wan & 16.03 & 22.42 & 30.31 & 39.03 \\
   &  & TAEHV & \second{17.86} & \second{24.53} & \third{32.00} & 41.69 \\
   & Top-10, per chunk & Wan & \third{16.51} & \third{23.31} & 31.51 & 41.64 \\
   &  & TAEHV & \best{18.45} & \best{25.62} & \second{33.23} & \third{44.19} \\
  \midrule
  30 & Full KV & Wan & 7.32 & 13.23 & 22.29 & 39.54 \\
   &  & TAEHV & 7.69 & 13.70 & 24.19 & 42.34 \\
   & Top-10, per step & Wan & 15.87 & 23.51 & 33.73 & 45.86 \\
   &  & TAEHV & \second{17.66} & \second{25.67} & \second{36.41} & \second{48.98} \\
   & Top-10, per chunk & Wan & \third{16.33} & \third{24.70} & \third{35.14} & \third{48.42} \\
   &  & TAEHV & \best{18.22} & \best{27.09} & \best{38.16} & \best{53.21} \\
  \midrule
  60 & Full KV & Wan & OOM & 8.11 & 13.79 & 25.31 \\
   &  & TAEHV & OOM & 8.24 & 14.66 & 26.39 \\
   & Top-10, per step & Wan & 15.77 & 24.22 & 35.72 & 49.97 \\
   &  & TAEHV & \second{17.52} & \second{26.58} & \second{39.10} & \second{55.16} \\
   & Top-10, per chunk & Wan & \third{16.24} & \third{25.40} & \third{37.45} & \third{53.35} \\
   &  & TAEHV & \best{18.09} & \best{27.93} & \best{41.02} & \best{58.93} \\
  \bottomrule
\end{tabular}

  \end{minipage}\hfill
  \begin{minipage}[t]{\columnwidth}
  \centering
  \caption{\textbf{Inference throughput and time to the first frame of the depth-conditioned \method\ student on GB300 GPUs}, as in \cref{tab:runtime} with the full KV cache. First frame is the time from the start of the rollout until the first chunk of nine frames is decoded.\looseness-1}
  \label{tab:app:vace_runtime}
  \begin{tabular}{@{}rlrrrr@{\benchgap}rrrr@{}}
  \toprule
  & & \multicolumn{4}{c@{\benchgap}}{fps$\uparrow$} & \multicolumn{4}{@{}c@{}}{First frame (s)$\downarrow$} \\
  \cmidrule(lr{\benchgapwidth}){3-6}\cmidrule{7-10}
  Clip (s) & Decoder & 1 & 2 & 4 & 8 & 1 & 2 & 4 & 8 \\
  \midrule
  15 & Wan & \second{8.45} & \second{13.45} & \second{19.77} & \second{27.30} & \best{0.91} & \second{0.59} & \second{0.46} & \second{0.40} \\
   & TAEHV & \best{9.13} & \best{15.27} & \best{24.00} & \best{36.10} & \second{0.93} & \best{0.56} & \best{0.42} & \best{0.35} \\
  \midrule
  30 & Wan & \second{5.85} & \second{9.78} & \second{15.02} & \second{22.30} & \best{0.94} & \second{0.60} & \second{0.46} & \second{0.39} \\
   & TAEHV & \best{6.17} & \best{10.73} & \best{17.34} & \best{27.88} & \second{0.96} & \best{0.57} & \best{0.43} & \best{0.35} \\
  \bottomrule
\end{tabular}

  \end{minipage}
\end{table*}

\paragraph{Memory}
The memory reductions in \cref{sec:exp:results} refer to the peak allocated memory for backbone, KV cache, sampler states, and cached conditions (without the VAE and the encoders) during inference
on one GB300 GPU.
With the full KV cache, the peak is 107.19\,GiB for 15\,s and 182.27\,GiB for 30\,s, and a 60\,s rollout runs out of memory.
With KV memory, it is 45.47, 51.52, and 63.62\,GiB for 15, 30, and 60\,s, that is, 58\% and 72\% lower at 15\,s and 30\,s.

\paragraph{V2V}
\Cref{tab:app:vace_runtime} times the \wanVace\ student with the full KV cache, whose growth lowers the throughput at 30\,s; the engine treats the VACE blocks like the backbone.
The first chunk of nine frames is decoded 0.35 to 0.96\,s after the start of the rollout, depending on the number of GPUs.

\section{Ethical considerations}
\label{sec:app:ethics}
Reducing the cost and latency of video and audio-video generation can support creative applications, but also lower barriers to deceptive media, impersonation, and non-consensual depictions.
Our models may inherit biases from pretrained backbones and training data, affecting represented individuals and groups.
Responsible deployment should identify synthetic content, respect consent and privacy, and include safeguards against misuse.
We evaluate generation quality and efficiency, not deployment safety.

\clearpage

\end{document}